\documentclass{article}
\PassOptionsToPackage{numbers, compress}{natbib}
\usepackage[final,main]{neurips_2026}

\usepackage[utf8]{inputenc}
\usepackage[T1]{fontenc}
\usepackage{hyperref}
\usepackage{url}
\usepackage{array}
\usepackage{booktabs}
\usepackage{amsfonts}
\usepackage{nicefrac}
\usepackage{microtype}
\usepackage{xcolor}
\usepackage{wrapfig}

\usepackage{amsmath, amssymb, amsthm, mathtools}
\usepackage{bm}
\usepackage{cases}
\usepackage{float}
\usepackage{graphicx}
\usepackage{multirow}
\usepackage{subcaption} 
\usepackage{thmtools}
\usepackage{thm-restate}
\usepackage{cleveref}  
\usepackage[font=small]{caption}

\theoremstyle{plain}
\newtheorem{theorem}{Theorem}[section]
\newtheorem{proposition}[theorem]{Proposition}

\newtheorem{lemma}[theorem]{Lemma}
\newtheorem{corollary}[theorem]{Corollary}
\newtheorem{assumption}[theorem]{Assumption}

\theoremstyle{definition}
\newtheorem{definition}[theorem]{Definition}

\newtheorem{remark}[theorem]{Remark}

\usepackage{hyperref}
\hypersetup{
    colorlinks=true,
    linkcolor=blue,
    filecolor=magenta,      
    urlcolor=cyan,
    citecolor=black
}

\newcommand{\R}{\mathbb{R}}
\newcommand{\diag}{\operatorname{diag}}
\newcommand{\tr}{\operatorname{tr}}
\newcommand{\spec}{\operatorname{spec}}
\newcommand{\softmax}{\operatorname{softmax}}
\newcommand{\defeq}{\coloneqq}

\newcommand{\ones}{\mathbf{1}}

\definecolor{reviewgreen}{RGB}{0,128,0}

\usepackage[normalem]{ulem}
\newcommand\tsout{\bgroup\markoverwith{\textcolor{magenta}{\rule[0.5ex]{2pt}{0.8pt}}}\ULon}

\usepackage{enumitem}

\usepackage{pgfplots}
\usepackage{soul}
\usepackage[subtle]{savetrees}
\usepackage[normalem]{ulem}
\usepackage{makecell}
\usepackage{titlesec}
\titlespacing\section{0pt}{0pt plus 0pt minus 2pt}{0pt plus 0pt minus 2pt}
\titlespacing\subsection{0pt}{0pt plus 0pt minus 2pt}{0pt plus 0pt minus 2pt}
\titlespacing\subsubsection{0pt}{0pt plus 0pt minus 2pt}{0pt plus 0pt minus 2pt}

\AtBeginDocument{%
  \addtolength\abovedisplayskip{-0.2\baselineskip}%
  \addtolength\belowdisplayskip{-0.2\baselineskip}%
 \addtolength\abovedisplayshortskip{-0.2\baselineskip}%
 \addtolength\belowdisplayshortskip{-0.2\baselineskip}%
}

\usepackage{titletoc}

\newcommand\DoToC{%
  \startcontents
  \printcontents{}{1}{\textbf{Table of Contents}\vskip3pt\hrule\vskip5pt}
  \vskip3pt\hrule\vskip5pt
}

\title{Understanding the Effects of Hyper-Connections
\\ on Self-Attention Dynamics: A Bifurcation Analysis}

\author{Nhi Y. Pham   \\
Center for AI Research \\
VinUniversity, Hanoi, Vietnam\hspace{0.9em} \\
\texttt{nhi.py2@vinuni.edu.vn}
\And
Dung V. Nguyen \\
Department of Mathematics \\
National University of Singapore \\
\texttt{dungnv@u.nus.edu}
\AND
Trinh T. Nguyen \\
School of Mathematical Sciences \\
Shanghai Jiao Tong University\\
\texttt{q0004349@sjtu.edu.cn}
\And
Thieu N. Vo$^{\dagger}$ \\
Department of  Computer Science \\
University of Bath \\
\texttt{ntv22@bath.ac.uk}
\And
Tan M. Nguyen$^{\dagger}$ \\
Department of Mathematics \\
National University of Singapore \\
\texttt{tanmn@nus.edu.sg}
}

\newcommand{\adj}{\operatorname{adj}}
\newcommand{\rank}{\operatorname{rank}}
\newcommand{\sm}{\operatorname{softmax}}

\newcommand{\Hdiag}{H_{\mathrm{diag}}}
\newcommand{\supp}{\operatorname{supp}}
\newcommand{\range}{\operatorname{range}}

\DeclareMathOperator*{\argmin}{arg\,min}
\theoremstyle{plain}

\begin{document}

\maketitle

{\renewcommand\thefootnote{$\dagger$}\footnotetext{Co-last authors.}}

\makeatletter
{\def\@makefnmark{}
\footnotetext{Please correspond to: \texttt{nhi.py2@vinuni.edu.vn} and \texttt{tanmn@nus.edu.sg}.}}
\makeatother

\begin{abstract}

A central challenge in understanding deep sequence models is characterizing how token representations evolve across layers: whether they collapse, diverge, or converge to nontrivial structures. We study this question for Transformers with hyper-connections, whose learnable cross-layer coupling makes the stability of representation collapse analytically tractable. In contrast to standard residual connections, hyper-connections introduce additional parameters that directly control the hyperbolicity of the zero fixed point, where hyperbolicity allows the Jacobian to determine local stability, thereby enabling a rigorous and precise bifurcation analysis of the dynamical system underlying the model. In particular, we derive a continuous-depth ODE limit of self-attention with hyper-connections and use bifurcation theory to characterize its token dynamics. For the 1-stream case, we obtain a closed-form critical threshold {and give conditions under which crossing this threshold produces a pitchfork
bifurcation}, separating representation local collapse from escape or convergence to nontrivial stable states. {For the 2-stream case, the richer coupling structure yields two distinct types of stability boundaries: one where a real eigenvalue of the Jacobian reaches zero (static type), and another where a complex-conjugate pair reaches the imaginary axis at $\pm i\omega$, with $\omega>0$ (oscillatory type)}. Experiments on pretrained hyper-connected language models provide qualitative comparisons with the ODE regimes. 



\end{abstract}

\section{Introduction}
\label{sec:intro}
A central question in understanding modern deep sequence models, spanning architectures from self-attention in transformers~\cite{vaswani2017attention,radford2019languagegpt2,hatamizadeh2023global,liu2024deepseek,nielsen2024elliptical,abdullaev2025transformer,xie2025mhc} to state-space formulations~\cite{dao2024transformers, gu2024mamba, jafari2025mambalrp, ma2024semi, yang2025qwen3, transformerxl,nguyen2026muonssm}, is a precise characterization of how token representations evolve across depth. Recent dynamical analyses \cite{chen2018neural,geshkovski2024emergence,nguyen2024pidformer,pham2026dynamical, vo2025demystifying, lu2019understanding, noci2022signal,abdullaev2025twicing} reveal that these token dynamics organize into distinct regimes--collapse, clustering, controlled divergence, and metastability--whose qualitative structure directly governs model expressivity and downstream performance~\cite{touvron2021training, abdullaev2025transformer, yang2021focal, zimerman2023converting, yang2024vivim, liang2025pointmamba, nguyen2022s4nd, saon2023diagonal,pham2026dynamical}.
A powerful technique for analyzing these phenomena is to formulate deep sequence models as continuous-depth dynamical systems, in which the layer index plays the role of time, and token representations interact and update one another as they propagate through the network \cite{haber2018stable,chen2018neural,xia2021heavy,nguyen2022improving}. This viewpoint has yielded concrete insights into the asymptotic behavior of Transformers~\cite{li2022deep,pham2026dynamical, geshkovski2023mathematical, nguyen2023mitigating} and selective state-space models such as Mamba~\cite{vo2025demystifying, jafari2025mambalrp, cirone2025theoretical, liu2024from}.

However, existing token dynamics analyses focus on standard residual architectures, where the strength of interaction between layers, i.e., the layer-to-layer coupling, is essentially fixed. As a result, there is no explicit parameter that controls whether representations collapse to a trivial state, remain stable, or become unstable, thereby precluding a precise bifurcation-theoretic characterization of when and how representations collapse. Recently, hyper-connections (HC) have replaced residual connections (RC) with a richer family of learnable couplings that control representation evolution~\cite{zhu2025hyperconnections, xie2025mhc, deepseekai2026deepseekv4}. 

\subsection{Residual Connection vs.\ Hyper-Connection}
{\bf Residual Connection.} The classical Transformer \cite{vaswani2017attention} updates each layer $k$ with an RC:
\begin{equation}\label{eq:disc1}
  x^{(\ell)}(k+1)=   x^{(\ell)}(k) + \operatorname{Layer}\!\bigl(x^{(\ell)}(k),
    \{x^{(i)}(k)\}_{i=1}^{L}\bigr).
\end{equation}
Here, the superscript $\ell = 1,\dots, L$ indexes the tokens, $\operatorname{Layer}$ denotes any layer-level computation, such as self-attention and feed-forward layers, and the addition of the identity term $x^{(\ell)}(k)$ implements the residual connection. A key issue with residual connections is that they predefine the strength of connections between the output and input within a layer, thereby preventing the network from achieving optimal trade-offs between vanishing gradients and representation collapse.

{\bf Hyper-Connection.} HC expands RC to $N$ parallel streams per token and learns the
optimal strength of connections to improve performance.  The $N$-stream update in HC is given by:
\begin{equation}\label{eq:disc3}
  x_i^{(\ell)}(k+1)
  = \sum_{j=1}^{N} h_{ij}^{(\ell)}\,x_j^{(\ell)}(k)
    + \beta_i^{(\ell)}\,\operatorname{Layer}\!\!\left(
        \sum_{j=1}^N \alpha_j^{(\ell)} x_j^{(\ell)}(k),\,
        \Bigl\{\sum_{j=1}^N \alpha_j^{(l)} x_j^{(l)}(k)\Bigr\}_{l=1}^{L}
      \right),
\end{equation}
where $i=1,\dots,N$ indexes the streams and $\ell=1,\dots,L$ indexes the tokens. Here, $H^{(\ell)}=(h_{ij}^{(\ell)})\in\R^{N\times N}$ is a learnable intra-token connection matrix that replaces the fixed identity term in residual connections by combining information across streams. The coefficients $\alpha_j^{(\ell)}$ are input-scaling weights that aggregate the streams to form the input to the layer, and $\beta_i^{(\ell)}$ are output-scaling weights that distribute the layer output back across the streams. There are two HC variants: \emph{Static HC} (SHC), where $H^{(\ell)}, \alpha^{(\ell)}=[\alpha^{(\ell)}_1,\dots,\alpha^{(\ell)}_N]^{\top}, \beta^{(\ell)}=[\beta^{(\ell)}_1,\dots,\beta^{(\ell)}_N]^{\top}$ are fixed learned parameters, and \emph{Dynamic HC} (DHC), where they are additionally conditioned on the input via tanh-gated projections. 


HC recovers RC, including both Pre-Norm and Post-Norm variants, as special cases with fixed, non-trainable parameters~\cite{zhu2025hyperconnections}. More importantly, they introduce additional learned parameters that render the hyperbolicity of the zero fixed point analytically tunable. A fixed point is hyperbolic when the Jacobian has no purely imaginary eigenvalues, under which linearisation fully determines local stability. For $L>1$, our unmasked residual ODE has zero eigenvalues at the origin due to uniform token averaging. HC parameters shift the Jacobian spectrum, making
hyperbolicity tunable and permitting simple stability crossings under the stated conditions. Despite this advantage, the dynamical effects of hyper-connections remain largely unexplored, motivating a systematic bifurcation analysis of deep sequence models such as self-attention under hyper-connected coupling.


\subsection{Contribution} 
\label{sec:contribution}
In this paper, we take a first-principles approach to understanding token dynamics in Transformers with HC. We formulate the forward pass as a continuous-depth dynamical system, thereby revealing the role of HC-induced architectural coupling in shaping the evolution of representations. This perspective shows that representation collapse is not merely an empirical phenomenon, but a question of the stability of a distinguished equilibrium. Building on this insight, we develop a bifurcation-theoretic framework that reveals how changes in coupling parameters lead to qualitatively distinct dynamical regimes. Our contribution is three-fold:

\begin{enumerate}[leftmargin=25pt]
\item We derive continuous-depth ODE limits of self-attention with both 1-stream and 2-stream hyper-connections, and use these limits to characterize the local phase portrait around the collapsed (zero) state.


\item {For the 1-stream case (SHC-1), we characterize the stability region of the collapsed state and establish sufficient conditions for a pitchfork bifurcation as a hyper-connection parameter passes through an explicitly determined critical value}. This bifurcation separates regimes of collapse, convergence to nontrivial stable states, and local escape, with its precise nature determined by the spectrum of the value matrix.


\item For the 2-stream case (SHC-2), we show that the richer coupling structure introduces static and oscillatory stability boundaries; the oscillatory boundary has no analog in the 1-stream  model under our assumptions. This demonstrates that adding parallel streams fundamentally reshapes the dynamical behavior, rather than merely increasing model capacity.
\end{enumerate}

We compare the ODE predictions with pretrained hyper-connected language-model trajectories and perplexities. These comparisons are qualitative: the implementation and regime-label limitations in Appendix~\ref{app:training-details} prevent interpreting them as a direct validation of every ODE stability condition.


{\bf Scope of Our Work:} We focus exclusively on SHC, since the time-independent parameters yield an \emph{autonomous} ODE amenable to bifurcation analysis.  In contrast, state-dependent weights in DHC change the nonlinear vector field; explicit depth dependence makes it non-autonomous, which falls outside the scope of our framework and requires fundamentally different techniques; we leave this direction for future work.

Within SHC, we study two cases: 

(1) \textbf{SHC-1} ($N=1$): the 1-stream case, where $H^{(\ell)}$ degenerates to a learnable scalar $h^{(\ell)}$ and the pre/post mappings to scalars $\alpha^{(\ell)}, \beta^{(\ell)}$:
\begin{equation}\label{eq:disc2}
  x^{(\ell)}(k+1)
  = h^{(\ell)}\,x^{(\ell)}(k)
    + \beta^{(\ell)}\,\operatorname{Layer}\!\bigl(
      \alpha^{(\ell)} x^{(\ell)}(k),
      \{\alpha^{(i)} x^{(i)}(k)\}_{i=1}^{L}\bigr).
\end{equation}
When $h^{(\ell)}=1$ and $\alpha^{(\ell)}=\beta^{(\ell)}=1$, \eqref{eq:disc2} recovers \eqref{eq:disc1}.  

(2) \textbf{SHC-2} ($N=2$, shared parameters): the simplest multi-stream case, analysed under the tractability assumption that $H^{(\ell)}=H\in\R^{2\times 2}$, $\alpha^{(\ell)}=\alpha\in\R^2$, and $\beta^{(\ell)}=\beta\in\R^2$ are shared across token positions.  Substituting $N=2$ into \eqref{eq:disc3} gives
\begin{equation}\label{eq:disc2stream}
  x_i^{(\ell)}(k+1)
  = \sum_{j=1}^{2} h_{ij}\,x_j^{(\ell)}(k)
    + \beta_i\,\operatorname{Layer}\!\!\left(
        \sum_{j=1}^2 \alpha_j\, x_j^{(\ell)}(k),\,
        \Bigl\{\sum_{j=1}^2 \alpha_j\, x_j^{(l)}(k)\Bigr\}_{l=1}^{L}
      \right), \quad i=1,2.
\end{equation}
We adopt token-wise hyperparameters for SHC-1 and shared ones for SHC-2 as complementary frameworks to isolate distinct architectural phenomena. A detailed justification is provided in Remark~\ref{app_remark_shared-parameter-shc-1}.



\section{Dynamics of Self-Attention with Hyper-Connections}
\label{sec:hc-attn-dynamics}

We derive the continuous-depth limit of self-attention with hyper-connections. Following the setting in~\cite{pham2026dynamical}, we consider the case where $\operatorname{Layer}(\cdot)$ in \eqref{eq:disc1} and \eqref{eq:disc3} consists of \textbf{self-attention only} without a feed-forward sublayer, with weight matrices shared across all layers, i.e., the attention matrix $W\in\R^{d\times d}$ and the value matrix $V\in\R^{d\times d}$ are time-independent. We denote $Z^{(\ell)}(t)\in\R^d$ the representation of token $\ell$ at continuous depth $t$ for the 1-stream case, and 
$Z_i^{(\ell)}(t)\in\R^d$ for the $N$-stream case (stream $i$).

The self-attention output for a query token $u$ against context
$\{v^{(i)}\}_{i=1}^L$ is given by:
\begin{equation}
\label{eq:attn}
  \operatorname{Attn}(u;\{v^{(i)}\}) \defeq V^\top
  \sum_{i=1}^{L}\softmax\!\bigl(u^\top W v^{(i)}\bigr)\,v^{(i)},
\end{equation}
where $\softmax(u^\top W v^{(i)})=e^{u^\top W v^{(i)}}/\sum_j e^{u^\top W v^{(j)}}$. Our ODE analysis considers unmasked self-attention: each token attends to all token positions. Hereafter, residual self-attention refers to this unmasked setting. Using the step-size scaling described in Appendix~\ref{rev:setting}, we obtain the following continuous-depth models for residual self-attention,
SHC-1, and SHC-2, corresponding respectively to \eqref{eq:disc1}, \eqref{eq:disc2}, and \eqref{eq:disc2stream}. For each token $\ell=1,\dots,L$, the three models are
\begin{small}
\begin{alignat}{2}
  \dot{Z}^{(\ell)}
  &= V^\top \sum_{i=1}^{L}
     \softmax\,\!\bigl({Z^{(\ell)}}^\top W Z^{(i)}\bigr)\,Z^{(i)},
  \tag{ODE-1}\label{eq:vf1}\\[-6pt]
  \dot{Z}^{(\ell)}
  &= (h^{(\ell)}-1)\,Z^{(\ell)}
    + \beta^{(\ell)} V^\top \sum_{i=1}^{L} \softmax\,\!\bigl((\alpha^{(\ell)} Z^{(\ell)})^{\top} W (\alpha^{(i)} Z^{(i)})\bigr)
      \,\alpha^{(i)} Z^{(i)},
  \tag{ODE-2}\label{eq:vf2}\\[-6pt]
  \dot Z^{(\ell)}_i
  &= \sum_{j=1}^{2}(h_{ij}-\delta_{ij})\,Z_j^{(\ell)}
    + \beta_i V^\top
      \sum_{h=1}^{L}
      \softmax\,\!\!\Bigl(\tilde{Z}^{(\ell)\top} W \tilde Z^{(h)}\Bigr)
      \,\tilde Z^{(h)},
  &\quad &i=1,2, 
   \tag{ODE-3}\label{eq:vf3}
\end{alignat}
\end{small}
where $\tilde Z^{(\ell)}\defeq\sum_{j=1}^2\alpha_j Z_j^{(\ell)}$ is the weighted-sum attention input for token $\ell$. Note that the dynamics in \eqref{eq:vf1} follow the formulation of~\cite{pham2026dynamical}.

\section{Assumptions, Fundamental Lemma, and Residual Connection's Limitation}
\label{sec:setting}
In this section, we introduce the local stability framework used throughout the paper, discuss the standing assumptions, and identify a common fixed point shared by residual and hyper-connected dynamics. We then define the collapsed state, where all token representations vanish and explain how persistent zero eigenvalues complicate bifurcation analysis of the unmasked residual ODE.


\subsection{Standing Assumptions and Common Fixed Point Lemma}
\label{subsec:assum_lemma}
We first state the following assumptions, which will be used throughout our theoretical analysis.
\begin{assumption}
\label{ass:main}
Consider the self-attention dynamics with hyper-connections introduced in Section~\ref{sec:hc-attn-dynamics}. We assume the following:

(A) The value matrix $V$ is a real symmetric matrix, with nonzero eigenvalues listed with multiplicity as $\lambda_1,\ldots,\lambda_r$ and corresponding eigenvectors $v_1,\ldots,v_r\in\R^d$. For $r>0$, we denote $\lambda_{\max}\defeq\max_k\lambda_k$ and $\lambda_{\min}\defeq\min_k\lambda_k$. 

(B) Input- and output-scaling weights are positive: $\alpha^{(\ell)}, \beta^{(\ell)}>0$ for SHC-1, and $\alpha_1, \alpha_2, \beta_1, \beta_2 >0$ for SHC-2. For pitchfork sign claims only, assume $W=W^\top\succ 0$. Throughout, $L \ge 2$.
\end{assumption}

\textbf{Discussion of Assumption~\ref{ass:main}.} The symmetry of $V$ ensures that all eigenvalues of $V^\top$ are real, which is the key technical condition underlying our analysis: the secular equation~\eqref{eq:secular} and the stability thresholds in Theorems~\ref{thm:stab_vf2_s1}--\ref{thm:stab_vf3} are stated in terms of $\lambda_{\max}$ and $\lambda_{\min}$, and these are only well-defined as scalar quantities when the spectrum is real. Without symmetry, eigenvalues may be complex, and the stability characterization would require tracking complex spectral quantities, substantially complicating the analysis. Positivity of the input/output scaling weights is natural because they represent connection strengths and scaling weights, and it avoids degenerate sign cancellations unrelated to the stability mechanisms studied here.

Next, the following fundamental lemma motivates our analysis in this paper.
\begin{restatable}[Common fixed point]{lemma}{ZeroFP}\label{lem:zero_fp}
The origin $Z=0$ is a fixed point of each of \eqref{eq:vf1}-\eqref{eq:vf3}.
\end{restatable}
This lemma shows that the fully collapsed representation is a common equilibrium of both residual and hyper-connected self-attention dynamics: at zero, the attention logits vanish, the attention weights become uniform, and the vector field is zero. The proof is elementary and given in 
Appendix~\ref{sec:proof_fundamental_lemma}.


We now formalize the corresponding notion of collapse as follows.

\begin{definition}[Representation collapse]
\label{def:representation-collapse}
We say that the token dynamics undergo representation collapse if, along the continuous-depth trajectory, all token representations converge to the zero state, i.e.,
\[
Z^{(\ell)}(t)\to 0
\qquad \text{for all } \ell=1,\ldots,L
\qquad \text{as } t\to\infty.
\]

Local asymptotic stability requires stability and attraction of all sufficiently close states. In this regime,
all input-dependent information is lost. By contrast, instability of the origin indicates local escape
for some perturbations, rather than necessarily global divergence.
\end{definition}

Thus, our goal is to determine when the origin is stable or unstable as a function of the architectural parameters and the spectral properties of $V^\top$. This local stability question provides the foundation for the bifurcation analysis developed in the following sections.


{\subsection{Residual Connections: Persistent Non-Hyperbolicity Complicates Bifurcation Analysis}}
\label{sec:vf1}



The residual connection~\eqref{eq:vf1} was studied in \citep{pham2026dynamical}. Two spectral scenarios arise: 

(i)~when $A\defeq W(V^\top)^{-1}\prec0 $ and $W\succ 0$ ( all eigenvalues of $V^{\top}$ are negative given $V$ is symmetric, see Lemma~\ref{lm:NegEigVT}), the origin is a global attractor; 

(ii)~when $V^T$ has at least one positive eigenvalue, the origin is unstable.

This dichotomy shows that residual self-attention can lead either to representation collapse or local instability, depending on the spectrum of the value matrix. For comparison, the hyper-connected systems studied below admit both locally exponentially stable and unstable regimes within each spectral scenario, depending on the connection parameters (Theorems~\ref{thm:stab_vf2_s1}, \ref{thm:stab_vf2_s2}, and~\ref{thm:stab_vf3}). For the unmasked residual ODE, the persistent zero eigenvalues of the Jacobian at the origin require analysis beyond hyperbolic linearization.



The following proposition makes this degeneracy explicit.

\begin{restatable}[Non-hyperbolicity of residual self-attention]{proposition}{Nonhyper}
\label{prop:residual-nonhyperbolic}
For the residual self-attention dynamics~\eqref{eq:vf1}, the Jacobian at the origin is
\[J_{\mathrm{RC}}
=
\frac{1}{L}\mathbf{1}_L\mathbf{1}_L^\top\otimes V^\top .
\]
In particular, $\operatorname{rank}(J_{\mathrm{RC}}) \leq d < dL$,
and therefore the origin is non-hyperbolic whenever $L>1$.
\end{restatable}

{The proposition shows that the residual Jacobian retains
zero eigenvalues as the value matrix varies. Persistent zero eigenvalues leave asymptotic stability
undecided by linearization, and bifurcation analysis may
require examining nonlinear terms. HC parameters can
shift these eigenvalues, yielding regions of local
exponential stability and tractable stability boundaries.}

\begin{remark}[Hyper-connections enable rigorous analysis]
\label{rem:hc-enable-analysis}
The Jacobian matrix at the origin of~\eqref{eq:vf1} is rank-deficient. Setting $h^{(\ell)}\neq 1$ in~\eqref{eq:vf2} adds $(h^{(\ell)}-1)I_d$ to each diagonal block (see Lemma~\ref{lem:jac_vf2}), making hyperbolicity tunable away from the spectral boundaries and enabling a rigorous local bifurcation analysis. The condition $h^{(\ell)} \neq 1$ alone does not guarantee hyperbolicity.

\end{remark}




\section{One-Stream Static Hyper-Connection Dynamics: Bifurcation Analysis}


\label{sec:vf2}

We first analyze the 1-stream static hyper-connection self-attention model, SHC-1, where the residual identity coefficient is replaced by a learnable scalar parameter. We derive the eigenstructure of the linearization at the collapsed state, use it to characterize the stability region of the origin, and show that crossing a closed-form critical threshold induces a pitchfork bifurcation under some conditions. After rescaling $X^{(\ell)}=\alpha^{(\ell)} Z^{(\ell)}$, $\gamma^{(\ell)}=\alpha^{(\ell)}\beta^{(\ell)}$
(see Lemma~\ref{lem:shc1-rescaling} in Appendix~\ref{sec:AppVF1}), \eqref{eq:vf2} becomes
\begin{equation}
  \dot X^{(\ell)} = (h^{(\ell)}-1)X^{(\ell)} + \gamma^{(\ell)} V^\top\!
  \sum_{i=1}^L\softmax({X^{(\ell)}}^\top W X^{(i)})\,X^{(i)}.
  \label{eq:vf2_rescaled}
\end{equation}
\subsection{Eigenstructure of the Jacobian}
We study the Jacobian matrix of~\eqref{eq:vf2_rescaled} at the origin, specified by the following characteristic equation.
\begin{restatable}[Characteristic equation for SHC-1]{theorem}{Charvftwo}
\label{thm:chareq_vf2}
Let $\lambda_1,\ldots,\lambda_r$ be the nonzero eigenvalues of $V^\top$. The Jacobian $J$ of \eqref{eq:vf2_rescaled} at $X=0$ has the form 
$$J_{\mathrm{SHC1}}=H_{\mathrm{diag}}\otimes I_d + M\otimes V^\top,$$ 
with $H_{\mathrm{diag}}=\diag(h^{(1)}{-}1,\ldots,{h^{(L)}}{-}1)$ and $M=\frac{1}{L}\gamma\mathbf{1}_L^\top$ where $\gamma = (\gamma^{(1)}, \gamma^{(2)},...,\gamma^{(L)})^\top \in \mathbb{R}^L$. For distinct $h^{(i)}$, its $dL$ eigenvalues are (repeated parameters are treated in Theorem~\ref{rev:thm:spectrum}): 

(a)~the values $h^{(i)}-1$ with multiplicity $d-r$ each; and 

(b)~for each $\lambda_k$, the $L$ solutions of the \emph{secular equation}
\begin{equation}
  f(\mu) \;:=\; \sum_{i=1}^L\frac{\gamma^{(i)}}{\mu-(h^{(i)}-1)}
  \;=\; \frac{L}{\lambda_k}.
  \label{eq:secular}
\end{equation}
When all $h^{(i)}$ are distinct, these solutions are strictly separated from the poles $h^{(i)}-1$.
\end{restatable}

We first consider distinct carry-over coefficients $h^{(i)}$,
which separate the secular poles and clarify the relation
between carry-over coefficients and the stability spectrum.
Repeated coefficients require grouping and additional
eigenmodes for tokens sharing a coefficient. To focus the
main text on the stability mechanism, we defer this general
treatment, including the additional modes and their possible
crossings, to Appendix~\ref{sec:AppVF1}, along with all proofs.
The function $f(\mu)$ is strictly decreasing between
consecutive poles $p_i=h^{(i)}-1$, while the sign of
$L/\lambda_k$ determines the solutions' positions relative
to the poles; this geometry drives the stability analysis. Full proofs are in Appendix~\ref{sec:AppVF1}.

Theorem~\ref{thm:chareq_vf2} reduces the $dL$-dimensional Jacobian spectrum to the scalar secular equation~\eqref{eq:secular} for each nonzero eigenvalue $\lambda_k$ of $V^\top$. The poles $h^{(i)}-1$ encode the hyper-connection architecture, while $L/\lambda_k$ encodes the value-matrix spectrum, enabling closed-form stability and bifurcation analysis of SHC-1.

\subsection{Stability Region}
We use the eigenstructure above to characterize local stability of the collapsed state. Recall that $\lambda_{\max} :=\max_k \lambda_k$ where $\{\lambda_k\}_{k=1}^r$ are nonzero eigenvalues of $V^\top$. We distinguish the cases $\lambda_{\max}<0$ and $\lambda_{\max}>0$, corresponding to contractive and amplifying value-matrix directions.
Assuming $V^\top$ is full-rank and all $h^{(i)}$ are distinct (see Appendix~\ref{sec:AppVF1} for the general case), we obtain the following results.


\begin{restatable}[Stability: Scenario~1, $\lambda_{\max}<0$]{theorem}{Stabvftwosceone}
\label{thm:stab_vf2_s1}
The origin is locally exponentially stable iff all $h^{(i)}\leq 1$; or exactly one $h_{\max}>1$ with all other $h^{(i)}< 1$ and $f(0):=\sum_{i}\frac{\gamma^{(i)}}{1-h^{(i)}}<\frac{L}{\lambda_{\max}}$. It is unstable if two or more $h^{(i)}\geq1$, or if exactly one $h_{\max}>1$ with all other $h^{(i)}< 1$ and $f(0)>\frac{L}{\lambda_{\max}}$.
\end{restatable}


\begin{restatable}[Stability: Scenario~2, $\lambda_{\max}>0$]{theorem}{Stabvftwoscetwo}
\label{thm:stab_vf2_s2}
The origin is locally exponentially stable iff all $h^{(i)}< 1$ and $f(0)<\frac{L}{\lambda_{\max}}$. It is unstable if any $h^{(i)}\geq1$, or all $h^{(i)}< 1$ with $f(0)>\frac{L}{\lambda_{\max}}$.
\end{restatable}

Theorems~\ref{thm:stab_vf2_s1} and~\ref{thm:stab_vf2_s2} show that stability depends on the carry-over coefficients $h^{(i)}$, attention strengths $\gamma^{(i)}$, and the spectrum of $V^\top$. If $\lambda_{\max}<0$, the value matrix is contractive, allowing limited expansion in a hyper-connection coefficient; if $\lambda_{\max}>0$, an amplifying direction exists, requiring $h^{(i)}<1$ and $f(0)<L/\lambda_{\max}$ for stability. Thus, $h^{(i)}$ can either help escape collapse or prevent divergence, depending on the spectral regime.

\subsection{Pitchfork Bifurcation}
The stability conditions above identify where the collapsed state changes stability. We now show that, under a one-parameter variation, this boundary corresponds to a pitchfork bifurcation, yielding a precise local phase portrait and explaining how nontrivial token representations emerge.


Fix $h^{(i)} < 1$ for $i\geq 2$ and vary $h^{(1)}$ as the bifurcation
parameter. Define
$m\defeq\frac{L}{\lambda_{\max}}-\sum_{i=2}^L\frac{\gamma^{(i)}}{1-h^{(i)}}$.

For a scalar pitchfork classification, we consider a stability boundary at which exactly one eigenvalue reaches zero, with algebraic multiplicity one, while all remaining eigenvalues stay negative. We also require this eigenvalue to cross zero with nonzero speed as $h^{(1)}$ varies, and the cubic coefficient of the reduced equation to be nonzero. The first requirement ensures a genuine stability crossing; the second lets the cubic term determine the nearby equilibrium branches and their stability. The theorem below gives explicit parameter conditions ensuring these properties.

\begin{restatable}[Pitchfork bifurcation of SHC-1]{theorem}{PF}
\label{thm:pitchfork}
The stability boundary $f(0)=L/\lambda_{\max}$ is crossed at the
closed-form critical value 
$$h_1^*\defeq 1-\gamma^{(1)}/m.$$ 
Assume the hidden dimension $d=1$ and $W>0$. Scenario 2 requires $m>0$ and $u^*\ne\ones_L/L$, with $u^*$ defined in \eqref{rev:eq:ustar}.
Let $c_\eta$ and $c_3$ be constants depending on $h_1^*$ and the
model parameters $(\gamma, \lambda_{\max}, W)$, defined explicitly
via center manifold reduction
(see \eqref{rev:eq:ustar}--\eqref{rev:eq:c3} in the appendix),
where $c_3<0$ corresponds to supercritical and $c_3>0$ to
subcritical behaviour. Here $c_\eta >0$ and $\operatorname{sign}(c_3)=\operatorname{sign}(\lambda_{\max})$. Locally, as $h^{(1)}$ crosses $h_1^*$,
\eqref{eq:vf2_rescaled} undergoes a pitchfork bifurcation:
\begin{enumerate}[leftmargin=25pt]
  \item[(i)] \textbf{Stability switch.} For $h
  ^{(1)}$ sufficiently close to $h_1^*$, the origin $X=0$ is locally exponentially stable when $h^{(1)}<h_1^*$, and unstable when $h^{(1)}>h_1^*$.
  \item[(ii)] \textbf{Supercritical ($c_\eta c_3<0$).} For $h^{(1)}>h_1^*$ sufficiently close to the threshold, two stable fixed points emerge continuously from the origin with amplitude $\theta^*=\pm\sqrt{c_\eta(h^{(1)}-h_1^*)/|c_3|}(1{+}o(1))$. Nearby trajectories off the origin’s stable manifold converge to one of these states.
  \item[(iii)] \textbf{Subcritical ($c_\eta c_3>0$).} For $h^{(1)}>h_1^*$ sufficiently close to the threshold, no stable fixed point exists near the origin; and trajectories off the origin’s local stable manifold leave a neighbourhood. For $h^{(1)}<h_1^*$ sufficiently close to the threshold, the origin is locally stable and two unstable nonzero branches exist at amplitudes $\pm\sqrt{-c_\eta(h^{(1)}-h_1^*)/c_3}(1+o(1))$. These branches bound the local attracting interval in the reduced coordinate; their stable manifolds separate the local attracting and exiting regions.
\end{enumerate}
\end{restatable}
The general case of $d>1$ is discussed in Appendix~\ref{rem:d_general}. The proof proceeds via center manifold reduction. Let $\eta = h^{(1)} - h_1^*$ denote the signed distance from the critical value, and let $\theta\in\R$ be the amplitude of the token representation along the center direction. Reducing the full $dL$-dimensional system to the center manifold yields the one-dimensional normal form $\dot\theta = c_\eta\eta\theta+c_3\theta^3+O(|\theta|(\eta^2+|\eta|\theta^2+\theta^4))$,
where $c_\eta$ and $c_3$ are as defined in the theorem. Equation~\eqref{rev:eq:nf} is the standard normal form of the pitchfork bifurcation \citep[Section~20.1e]{wiggins2003introduction}. The full proof is in Appendix~\ref{sec:AppVF1}.

Theorem~\ref{thm:pitchfork} gives a complete local bifurcation picture for SHC-1: the explicit threshold $h^{(1)\ast}$ determines where stability is lost, while the sign of $c_\eta c_3$ decides whether stable nontrivial token states emerge or trajectories escape. This results in the following consequence.


\begin{corollary}[Token fate near the threshold]\label{cor:tokens_vf2}
Under Theorem~\ref{thm:pitchfork}, sufficiently close states collapse below $h_1^*$. Above it, states off the local stable manifold approach the two branches (supercritical) or leave a neighbourhood (subcritical).
\end{corollary}
Corollary~\ref{cor:tokens_vf2} provides an architectural interpretation of the carry-over parameter. 
The learnable carry-over parameter $h^{(\ell)}$ acts as an explicit stability knob with a closed-form critical value.

\subsection{Numerical Validation}
\label{sec:num_valid}
\begin{wrapfigure}[9]{r}{0.31\textwidth}
\vspace{-0.48in}
\centering
  \includegraphics[width=\linewidth]{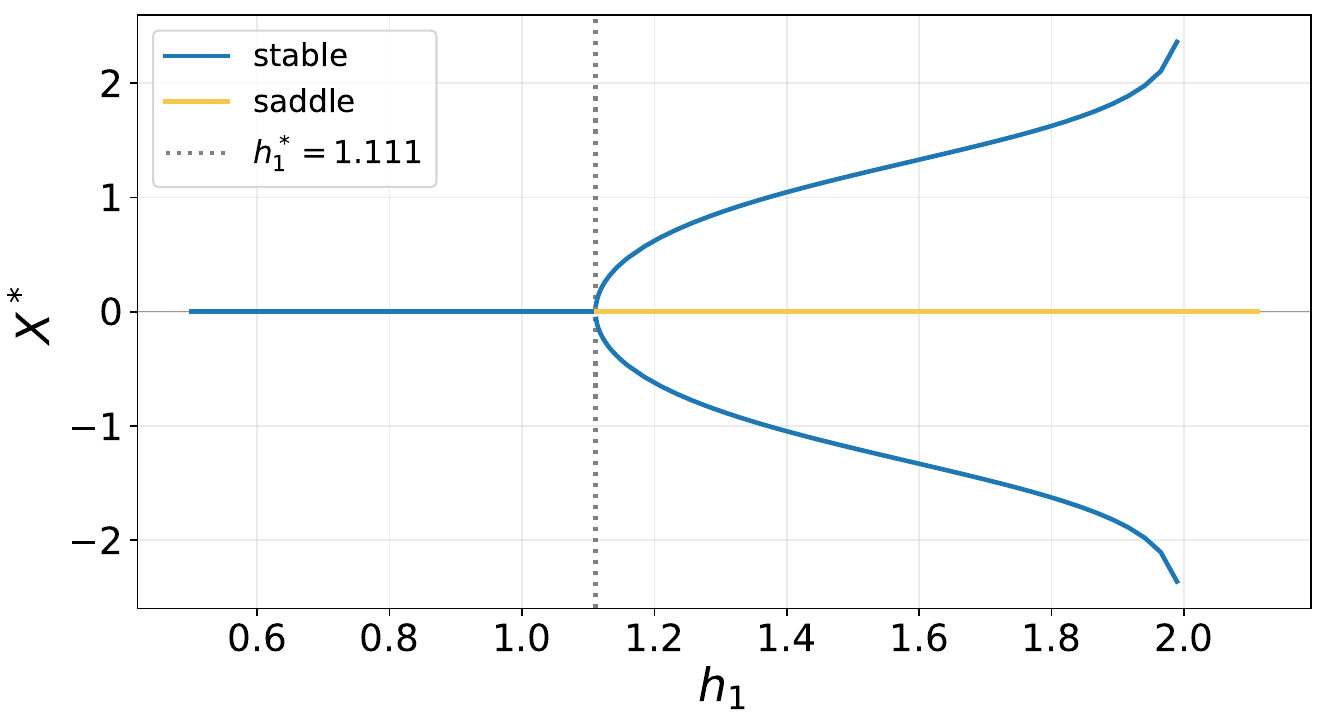}
  \caption{\textbf{ODE bifurcation diagram, SHC-1 Scenario~1 ($\lambda_{\max} <0$).} Stable branches (blue) emerge at $h_1^*=1.111$ with amplitude $\propto\sqrt{h^{(1)}-h_1^*}$. Dotted line: $h_1^*$.}
  \label{fig:shc1_bif_s1}
\end{wrapfigure}

We study SHC-1 using ODE simulations and qualitative
comparisons with pretrained language-model trajectories.
{For Scenario~1, we report three parameter configurations
and a separate one-parameter bifurcation sweep
(Section~\ref{app:ODEsetup}).
The trained networks have the limitations described in
Appendix~\ref{app:training-details}.}




\textbf{Scenario~1 ($\lambda_{\max}<0$, supercritical).}{The ODE norm plots
(Figure~\ref{fig:shc1_s1_side_by_side}) illustrate behavior
across the configurations in Appendix~\ref{app:ODEsetup}.
The bifurcation diagram
(Figure~\ref{fig:shc1_bif_s1}) illustrates the two
sign-related equilibrium branches near $h_1^*$,
consistent with Theorem~\ref{thm:pitchfork}.
Pretrained trajectories provide a qualitative comparison.} This is an empirical comparison, not a verification of Theorem~\ref{thm:pitchfork}: the trained model uses $V=-I$, whose leading eigenvalue is repeated $d$ times, so the simple-mode hypothesis of the general-$d$ pitchfork result does not hold, and the trained network differs from the ODE (Appendix~\ref{app:training-details}). Without weight sharing, this symmetry breaks and tokens diverge without settling (Figure~\ref{fig:shc1_pretrained_s1_pca} in Appendix~\ref{app:AddExp}).

\begin{figure}[t]
\centering

  \includegraphics[width=0.65\linewidth]{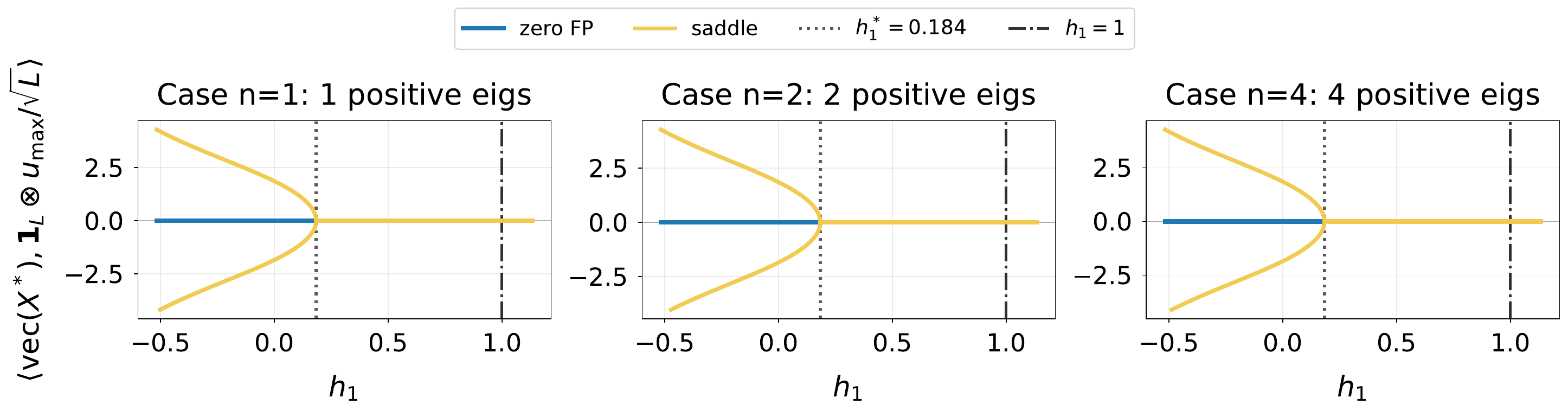}
  \vspace{-0.5em}
  \caption{\textbf{ODE bifurcation diagram, SHC-1 Scenario~2 ($\lambda_{\max} >0$).} Unstable branches (yellow) exist for $h^{(1)}<h_1^*=0.184$, identical across $n=1,2,4$ positive eigenvalues, confirming $h_1^*$ depends only on $\lambda_{\max}$.}
  \label{fig:shc1_bif_s2}
\vspace{-1.5em}
\end{figure}

\begin{figure}[t]
\centering
\begin{subfigure}[t]{0.48\linewidth}
  \centering
  \includegraphics[width=\linewidth]{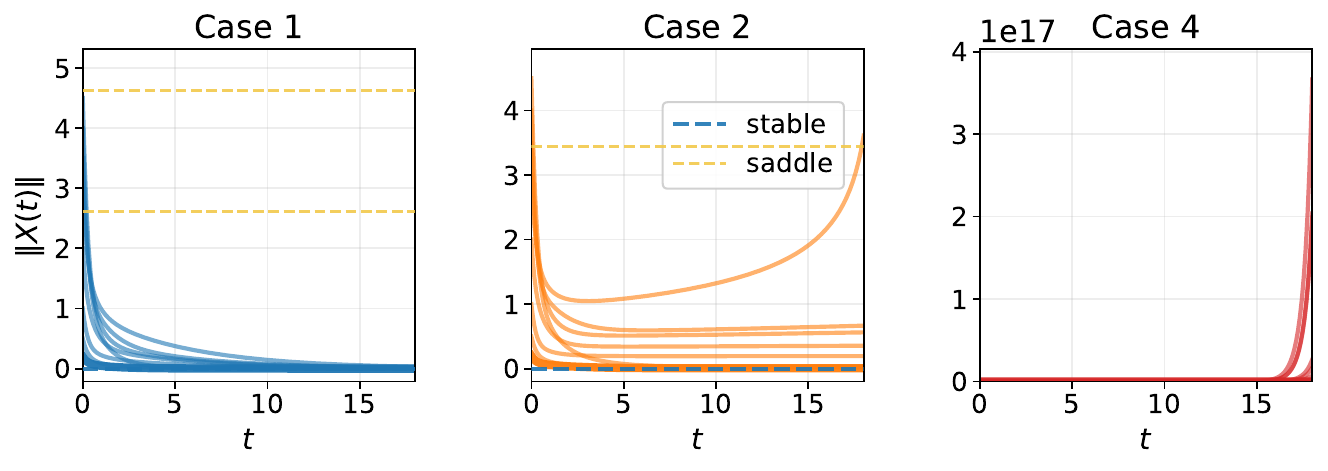}
  \label{fig:shc1_traj_s2}
\end{subfigure}%
\hfill
\smash{\raisebox{0.15cm}{%
  \tikz{\draw[dashed, gray, line width=0.4pt] (0,0) -- (0,1.8cm);}
}}%
\hfill
\begin{subfigure}[t]{0.48\linewidth}
  \centering
  \includegraphics[width=\linewidth]{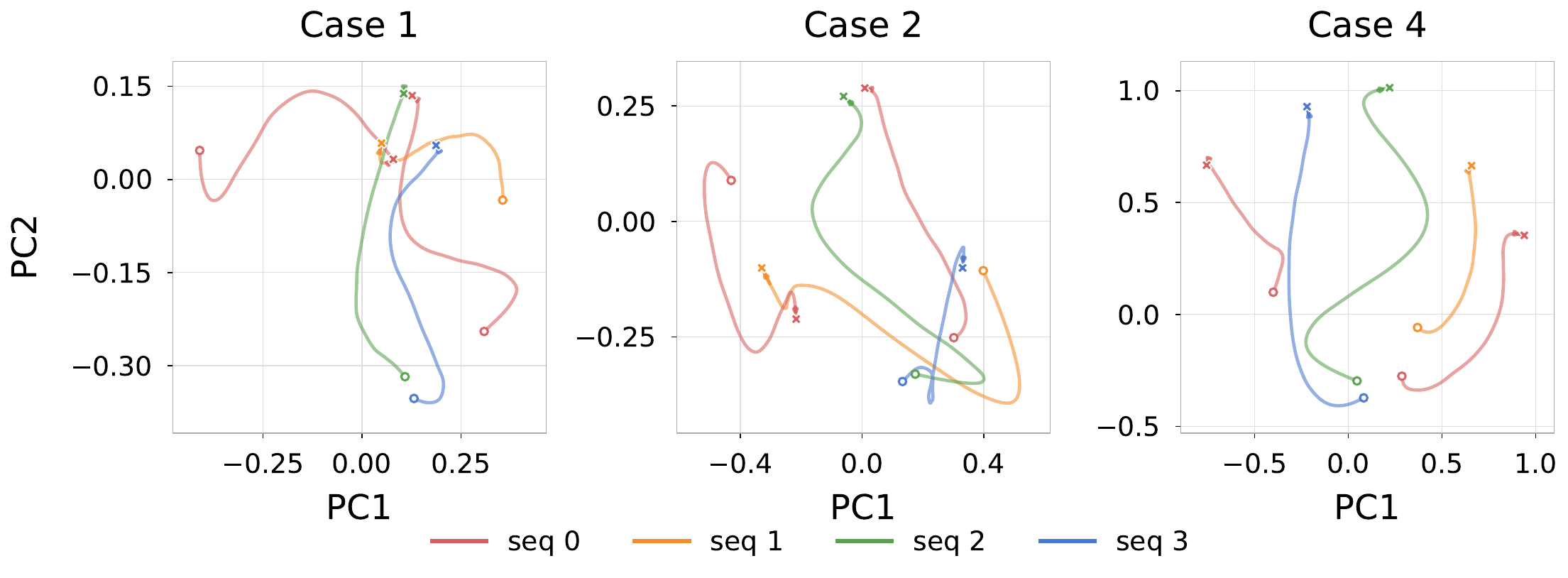}
  \label{fig:shc1_pretrained_s2}
\end{subfigure}

\vspace{-1.5em}
\caption{\textbf{SHC-1 Scenario~2} ($\lambda_{\max}>0$). 
(Left) ODE trajectories. (Right) Pretrained model trajectories without weight sharing, projected onto the first two PCA components. Open and filled circles denote initial and final layer positions, respectively. Case~1, below the threshold, collapses; Case~2, at the threshold, diverges slowly; and Case~4, above the threshold, diverges more rapidly.}
\label{fig:shc1_s2_side_by_side}
\vspace{-1em}
\end{figure}

\textbf{Scenario~2 ($\lambda_{\max}>0$, subcritical).} ODE trajectories (Figure~\ref{fig:shc1_s2_side_by_side}) exhibit growth over the simulated interval, reaching norms of $10^{11}$--$10^{17}$, while the bifurcation diagram (Figure~\ref{fig:shc1_bif_s2}) illustrates subcritical behaviour (Appendix~\ref{rem:d_general}). The identical critical value $h_1^*=0.184$ across different numbers of positive eigenvalues shows that $h_1^*$ depends only on $\lambda_{\max}$, and pretrained trajectories (Figure~\ref{fig:shc1_s2_side_by_side}) provide a qualitative comparison, subject to the implementation limitations in Appendix~\ref{app:training-details}.

\begin{figure}[t]
\centering
\begin{subfigure}[t]{0.48\linewidth}
  \centering
  \includegraphics[width=\linewidth]{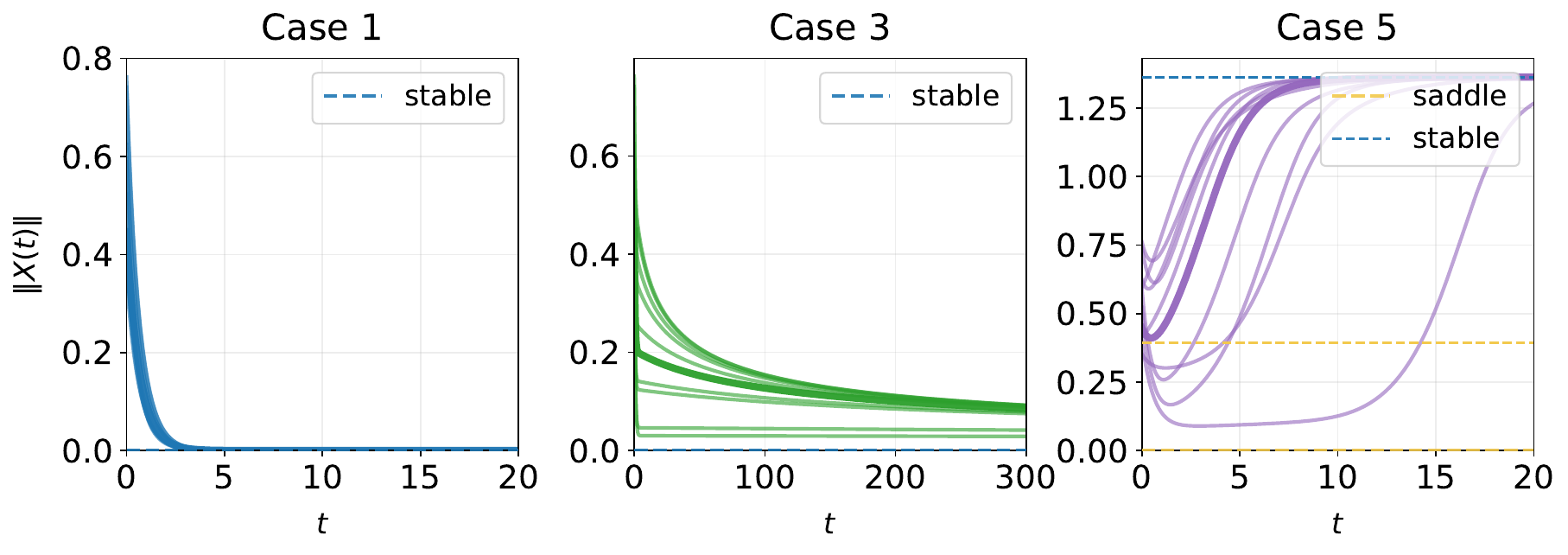}
  \label{fig:shc1_traj_s1}
\end{subfigure}%
\hfill
\smash{\raisebox{0.1cm}{%
  \tikz{\draw[dashed, gray, line width=0.4pt] (0,0) -- (0,2.3cm);}
}}%
\hfill
\begin{subfigure}[t]{0.48\linewidth}
  \centering
  \includegraphics[width=\linewidth]{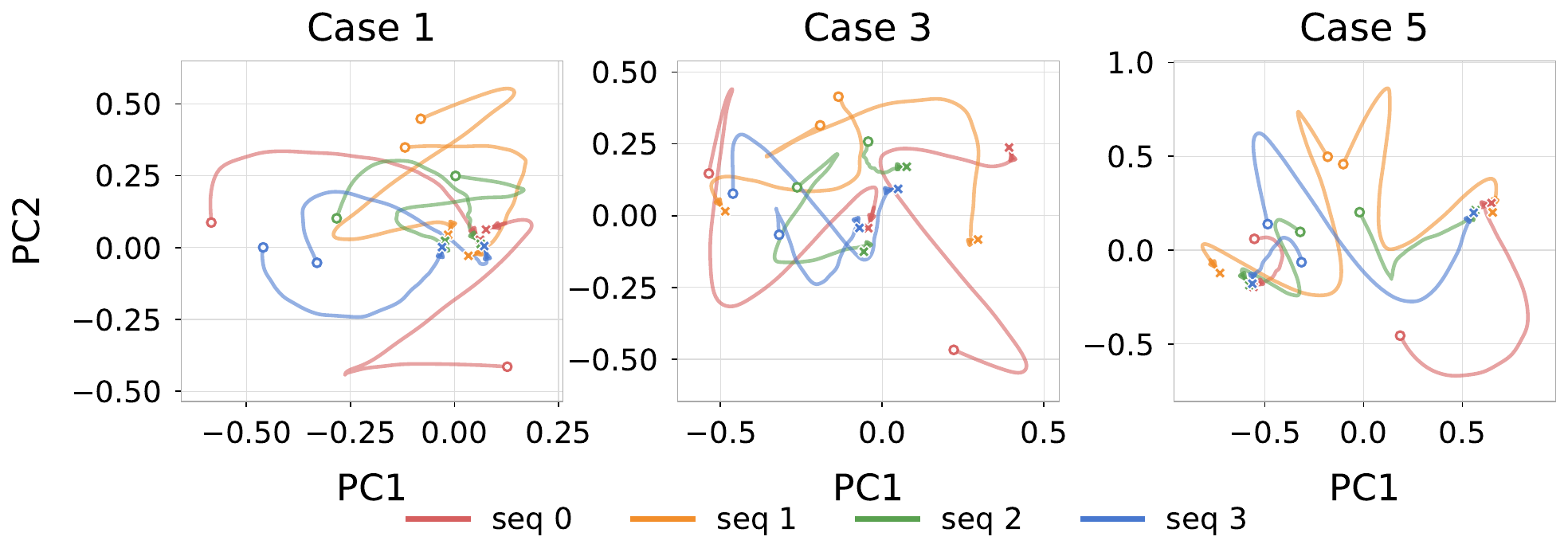}
  \label{fig:pca_share_s1}
\end{subfigure}

\vspace{-1.5em}
\caption{\textbf{SHC-1 Scenario~1} ($\lambda_{\max}<0$). { 
(Left) ODE token trajectories with $d=1$, $L=5$, $V=-1$, $W=1$ and $\alpha_k=\beta_k=1$. Cases~1, 3, and~5 illustrate configurations with a stable,
critical, and unstable origin, respectively; their parameters
are given in Appendix~\ref{app:ODEsetup}.
(Right) Shared-weight pretrained token trajectories
projected by PCA. Circles and crosses denote initial
and final layer positions.
The pretrained trajectories provide a qualitative comparison.}}
\label{fig:shc1_s1_side_by_side}
\vspace{-1em}
\end{figure}



\section{Two-Stream Static Hyper-Connection Dynamics: Richer Bifurcations}
\label{sec:vf3}



We now study SHC-2, where a $2\times2$ coupling matrix $H$ mixes two streams per token. Stability is characterized by trace and determinant conditions
on the $2\times2$ spectral blocks, enabling new instabilities such as  oscillatory transitions. As in SHC-1, we first locate the loss of exponential stability and then examine the nonlinear dynamics in the critical directions. We rewrite the 2-stream system in \eqref{eq:disc2stream} as follows:
\begin{align}
  \dot X^{(\ell)}_1 &= (h_{11}{-}1)X^{(\ell)}_1 + h_{12}X^{(\ell)}_2
    + \beta_1 V^\top\!\sum_k\softmax(\tilde X^{(\ell)\top}W\tilde X^{(k)})\tilde X^{(k)},
  \label{eq:sys1}\\
  \dot X^{(\ell)}_2 &= h_{21}X^{(\ell)}_1 + (h_{22}{-}1)X^{(\ell)}_2
    + \beta_2 V^\top\!\sum_k\softmax(\tilde X^{(\ell)\top}W\tilde X^{(k)})\tilde X^{(k)},
  \label{eq:sys2}
\end{align}
with $\tilde X^{(\ell)}=\alpha_1 X^{(\ell)}_1+\alpha_2 X^{(\ell)}_2$, $b=(\beta_1,\beta_2)^\top$, $\alpha=(\alpha_1,\alpha_2)^\top$, and
$H=\bigl[\begin{smallmatrix}h_{11}{-}1&h_{12}\\h_{21}&h_{22}{-}1\end{smallmatrix}\bigr]$.
We assume $H,\alpha,\beta$ are shared across token positions (see Remark~\ref{app_remark_shared-parameter-shc-1}).

\subsection{Eigenstructure of the Jacobian}
As in SHC-1, we linearize the dynamics at the collapsed state. The additional stream dimension combines the intra-stream coupling from $H$ with the attention-mediated coupling from $V^\top$, yielding two spectral components: eigenvalues from $H$ and quadratic roots coupled to the spectrum of $V^\top$.

\begin{restatable}[Eigenvalues of $J_{\mathrm{SHC2}}$ for SHC-2]{theorem}{CharVFthree}
\label{thm:chareq_vf3}
The $2dL$ eigenvalues of $J_{\mathrm{SHC2}}$ at $X=0$ consist of: 

(a)~eigenvalues of $H$
(from token-contrast modes and uniform value-kernel modes, see Appendix~\ref{sec:AppVF3} for further explanation of the terms), contributing
$2dL-2r$ eigenvalues in total; and 

(b)~for each nonzero eigenvalue $\lambda_k$ of $V^\top$,
two roots of
\begin{equation}\label{eq:quadratic_vf3}
  \mu^2 + B_k\mu + C_k = 0,
\end{equation}
with 
$$B_k=-\tr(H)-\lambda_k(\beta_1\alpha_1+\beta_2\alpha_2),\qquad C_k=\det(H)+\lambda_k C_0(H),$$
where $C_0(H)=\beta_1\alpha_1(h_{22}{-}1)-\beta_2\alpha_1 h_{12}
-\beta_1\alpha_2 h_{21}+\beta_2\alpha_2(h_{11}{-}1)$.
\end{restatable}
Theorem~\ref{thm:chareq_vf3} shows that SHC-2 stability depends on $\operatorname{tr}(H)$, $\det(H)$, $C_0(H)=\alpha^\top\adj(H)b$ and the spectrum of $V^\top$. The high-multiplicity eigenvalues inherited from $H$ allow stream-coupling instabilities to affect many token directions simultaneously.

\subsection{Stability Region}
We next characterize local stability of the collapsed state for SHC-2.

\begin{restatable}[Stability of the origin for SHC-2]{theorem}{StabVFthree}
\label{thm:stab_vf3}
The origin is locally exponentially stable iff 
$$\tr(H)<0,\qquad \det(H)>0,\qquad B_k>0,\qquad C_k>0$$ 
for all $k$.
\end{restatable}

\begin{restatable}[Binding constraints]{corollary}{BdVFthree}
\label{cor:binding_vf3}
Let $B\defeq-\lambda_{\max}(\beta_1\alpha_1+\beta_2\alpha_2)$, $ \mathcal{D}_1\defeq\max(0,-\lambda_{\min}C_0(H))$, and $\mathcal{D}_2\defeq\max(0,-\lambda_{\max}C_0(H),-\lambda_{\min}C_0(H)).$
Then:

\textbf{Scenario 1} ($\lambda_{\max}<0$): exponentially stable iff $\tr(H)<0$ and $\det(H)>\mathcal{D}_1$.

\textbf{Scenario 2} ($\lambda_{\max}>0$): exponentially stable iff $\tr(H)<B$ and $\det(H)>\mathcal{D}_2$.
\end{restatable}

Theorem~\ref{thm:stab_vf3} and Corollary~\ref{cor:binding_vf3}
give two types of stability constraints: a trace upper bound
and a determinant lower bound. When $\lambda_{\max}<0$,
these are $\operatorname{tr}(H)<0$ and
$\det(H)>\mathcal{D}_1$; when $\lambda_{\max}>0$,
they become $\operatorname{tr}(H)<B$ and
$\det(H)>\mathcal{D}_2$.
The determinant thresholds depend on $H$ through
$C_0(H)=\alpha^\top\operatorname{adj}(H)b$.

\subsection{Two Independent Bifurcation Mechanisms}
Theorem~\ref{thm:stab_vf3} characterizes stability through
$\operatorname{tr}(H)$, $\det(H)$, and $B_k,C_k$.
When a stability constraint becomes tight, the boundary
is \emph{static} if a critical eigenvalue is zero
(a zero-frequency linearized mode), or \emph{oscillatory}
if a nonzero imaginary conjugate pair is critical
(oscillating linearized modes).
These terms describe linear modes, not the emergence
of equilibria or periodic solutions.
An actual stability crossing requires eigenvalues to
cross the imaginary axis; nonlinear conclusions are
established separately in Theorem~\ref{rev:boundary}.

\begin{restatable}[Bifurcation types for SHC-2]{theorem}{BifVFthree}
\label{thm:bif_vf3}
On regular boundary portions of Corollary~\ref{cor:binding_vf3}, transverse crossings require the active determinant/trace derivative to be nonzero.
Two qualitatively distinct crossings arise:

\textbf{Scenario 1} ($\lambda_{\max}<0$):

(i)~\textbf{Static} (B1$^-$): $\det(H)=\mathcal{D}_1$ with $\tr(H)<0$, a zero eigenvalue is carried by $ H$ if $C_0<0$, by $ H+\lambda_{\min}b\alpha^\top$ if $C_0>0$, and by both if $C_0=0$;


(ii)~\textbf{Oscillatory} (B2$^-$): $\tr(H)=0$ with $\det(H)>\mathcal{D}_1$, a complex conjugate pair of eigenvalues of $H$ reaches $\pm i\omega^*$, $\omega^*=\sqrt{\det(H)}$.

\textbf{Scenario 2} ($\lambda_{\max}>0$):

(i)~\textbf{Static} (B1$^+$): $\det(H)=\mathcal{D}_2$ with $\tr(H)<B$; active blocks satisfy $\operatorname{det}H=0$ or $\operatorname{det}(H+\lambda_kb\alpha^\top)=0$;

(ii)~\textbf{Oscillatory} (B2$^+$): $\tr(H)=B$ with $\det(H)>\mathcal{D}_2$, giving $\omega^*=\sqrt{\det(H)+\lambda_{\max}C_0(H)}$.
\end{restatable}

The nonlinear conclusions depend on the critical subspace.
If it is entirely uniform, attention is exactly linear there, giving
equilibria or constant-amplitude oscillations at criticality.
Contrast modes can retain a cubic nonlinearity. Theorem~\ref{rev:boundary}
classifies the critical subspaces, and
Propositions~\ref{app:proposition:a-proved-simple-contrast-pitchfork}
and~\ref{app:proposition:a-proved-simple-contrast-oscillatory-bifurcation}
prove equilibrium and periodic branches in simple cases with $L=2,d=1$.
The general multidimensional contrast dynamics are not classified here.
Table~\ref{tab:shc2_summary} summarizes the linear boundaries.


\begin{table}[t]
\small
\caption{Stability and bifurcation summary for SHC-2.}
\label{tab:shc2_summary}
\centering
\begin{tabular}{@{}llp{5.5cm}@{}}
\toprule
\textbf{Scenario} & \textbf{Condition on $H$} & \textbf{Conclusion} \\
\midrule
\multirow{4}{*}{$\lambda_{\max}<0$}
  & $\operatorname{tr}(H)<0$ and $\det(H)>\mathcal{D}_1$
    & Origin \textbf{stable} (token collapse) \\
  & $\det(H)=\mathcal{D}_1$,\;$\operatorname{tr}(H)<0$
    & \textbf{Static boundary} (B1$^-$) \\
  & $\operatorname{tr}(H)=0$,\;$\det(H)>\mathcal{D}_1$
    & \textbf{Oscillatory boundary} (B2$^-$) \\
  & $\operatorname{tr}(H)>0$ or $\det(H)<\mathcal{D}_1$
    & Origin \textbf{unstable} (token escape) \\
\midrule
\multirow{4}{*}{$\lambda_{\max}>0$}
  & $\operatorname{tr}(H)<B$ and $\det(H)>\mathcal{D}_2$
    & Origin \textbf{stable} (token collapse) \\
  & $\det(H)=\mathcal{D}_2$,\;$\operatorname{tr}(H)<B$
    & \textbf{Static boundary} (B1$^+$) \\
  & $\operatorname{tr}(H)=B$,\;$\det(H)>\mathcal{D}_2$
    & \textbf{Oscillatory boundary} (B2$^+$) \\
  & $\operatorname{tr}(H)>B$ or $\det(H)<\mathcal{D}_2$
    & Origin \textbf{unstable} (token escape) \\
\bottomrule

\end{tabular}
\vspace{-1.5em}
\end{table}

\subsection{Numerical Validation}
We validate the SHC-2 predictions with ODE simulations and pretrained 2-stream models, testing the four bifurcation regimes in Theorem~\ref{thm:bif_vf3}; the setup follows Sections~\ref{app:ODEsetup} and~\ref{sec:experiments}.

\begin{figure}[t]
  \centering
  \begin{subfigure}{0.45\linewidth}
    \centering
    \includegraphics[width=\linewidth]{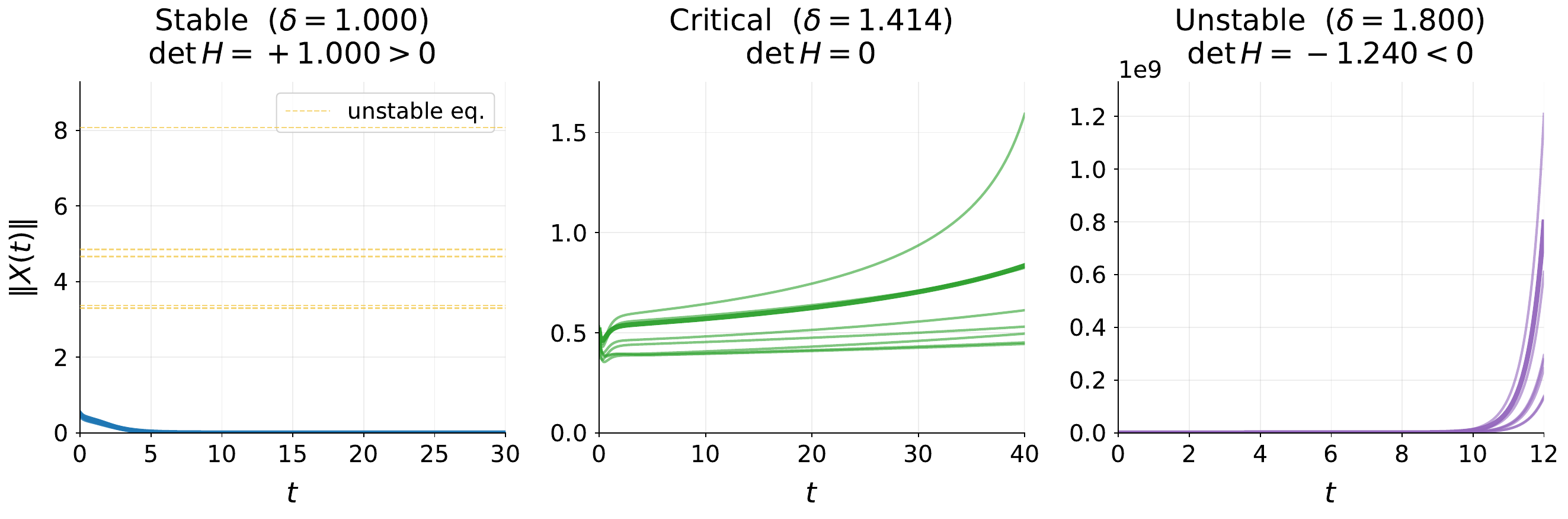}
    \caption{Scenario~1 ($\lambda_{\max} <0$).}
    \label{fig:b1minus}
  \end{subfigure}
    \hfill
  \smash{\raisebox{0.2cm}{%
    \tikz{\draw[dashed, gray, line width=0.4pt] (0,0) -- (0,2.0cm);}
  }}%
  \hfill
  \begin{subfigure}{0.45\linewidth}
    \centering
    \includegraphics[width=\linewidth]{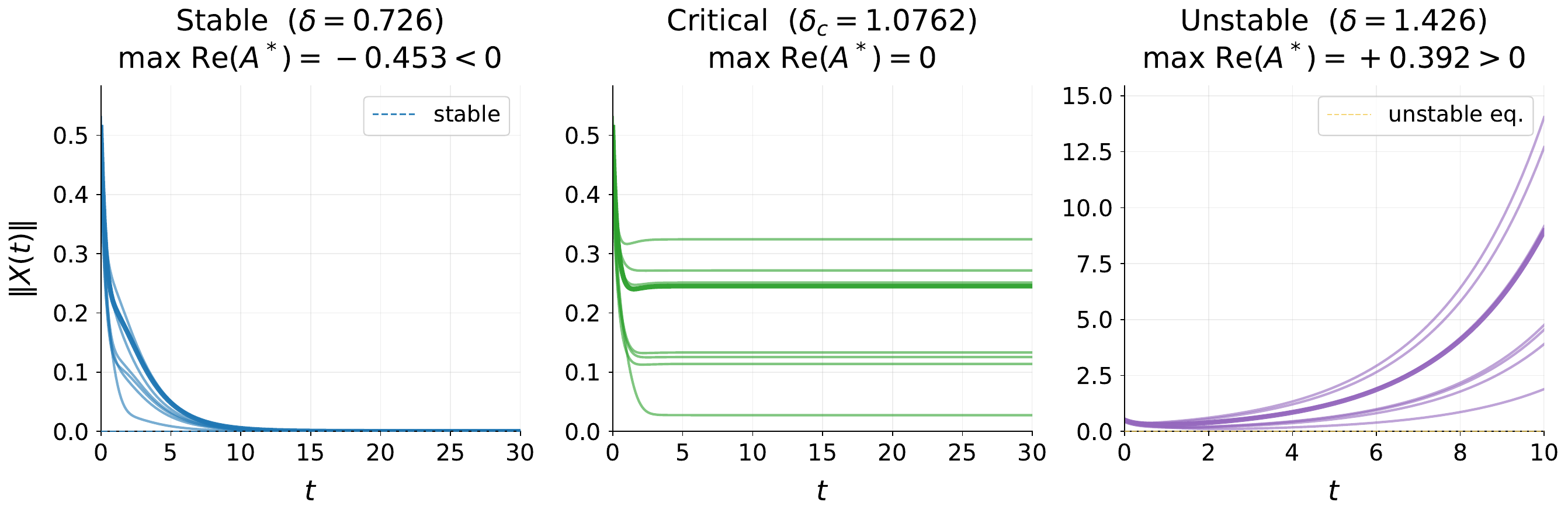}
    \caption{Scenario~2 ($\lambda_{\max} > 0$).}
    \label{fig:b1plus}
  \end{subfigure}
  \vspace{-0.5em}
  \caption{%
    \textbf{(a) SHC-2, S1: Static boundary} B1$^-$
  (fix $\operatorname{tr}(H)<0$). Left ($\det(H) > \mathcal{D}_1$): stable, convergence; dashed lines mark numerically found unstable equilibria (positive maximal real part; full saddle signatures not checked). Centre ($\det(H) = \mathcal{D}_1$): critical slowing. Right ($\det(H) < \mathcal{D}_1$): divergence. \textbf{(b) SHC-2, S2: Static boundary B1$^+$.} (fix $\operatorname{tr}(H)<B$). Left ($\det(H) > \mathcal{D}_2$): stable. Centre ($\det(H) = \mathcal{D}_2$, exact root $\delta_c$): IC-stratified freezing suggests conditional uniform linearity; equilibria form a continuum there, so no isolated equilibria are marked. Right ($\det(H) < \mathcal{D}_2$): divergence.}
  \label{fig:b2minus}
\vspace{-0.1in}
\end{figure}

\begin{figure}[t]
  \centering
  \begin{subfigure}[t]{0.45\linewidth}
    \centering
    \includegraphics[width=\linewidth]{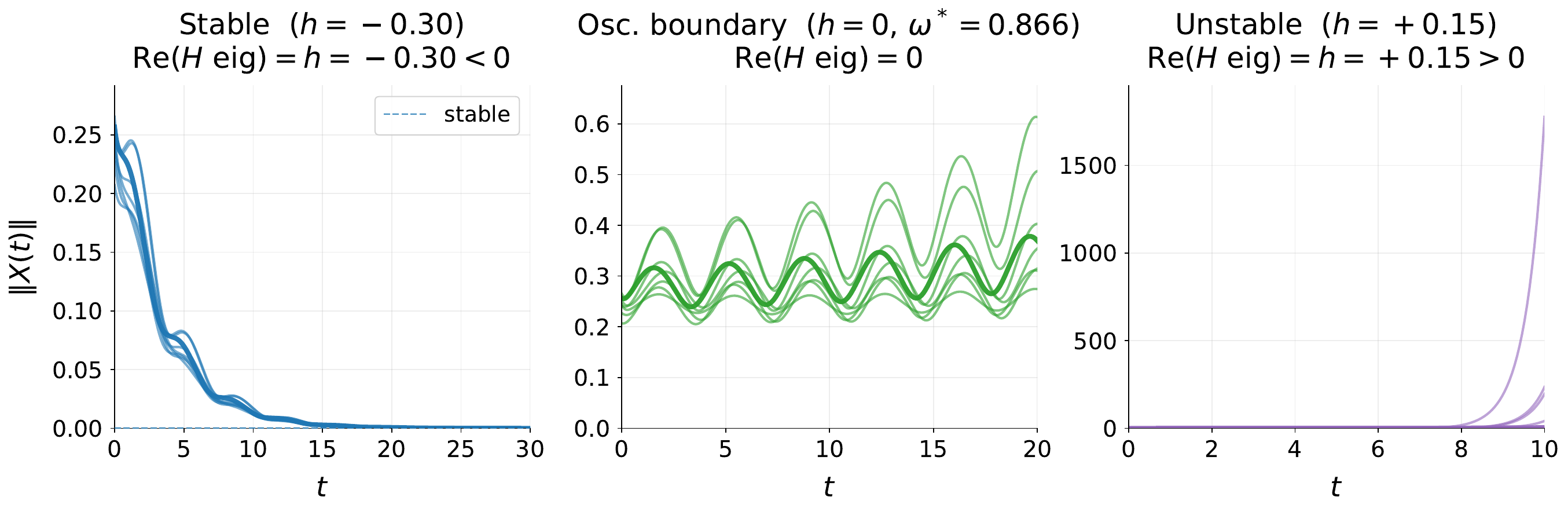}
    \caption{Scenario~1 ($\lambda_{\max} <0$).}
    \label{fig:b2minus_s1}
  \end{subfigure}%
  \hfill
  \smash{\raisebox{0.2cm}{%
    \tikz{\draw[dashed, gray, line width=0.4pt] (0,0) -- (0,2.0cm);}
  }}%
  \hfill
  \begin{subfigure}[t]{0.45\linewidth}
    \centering
    \includegraphics[width=\linewidth]{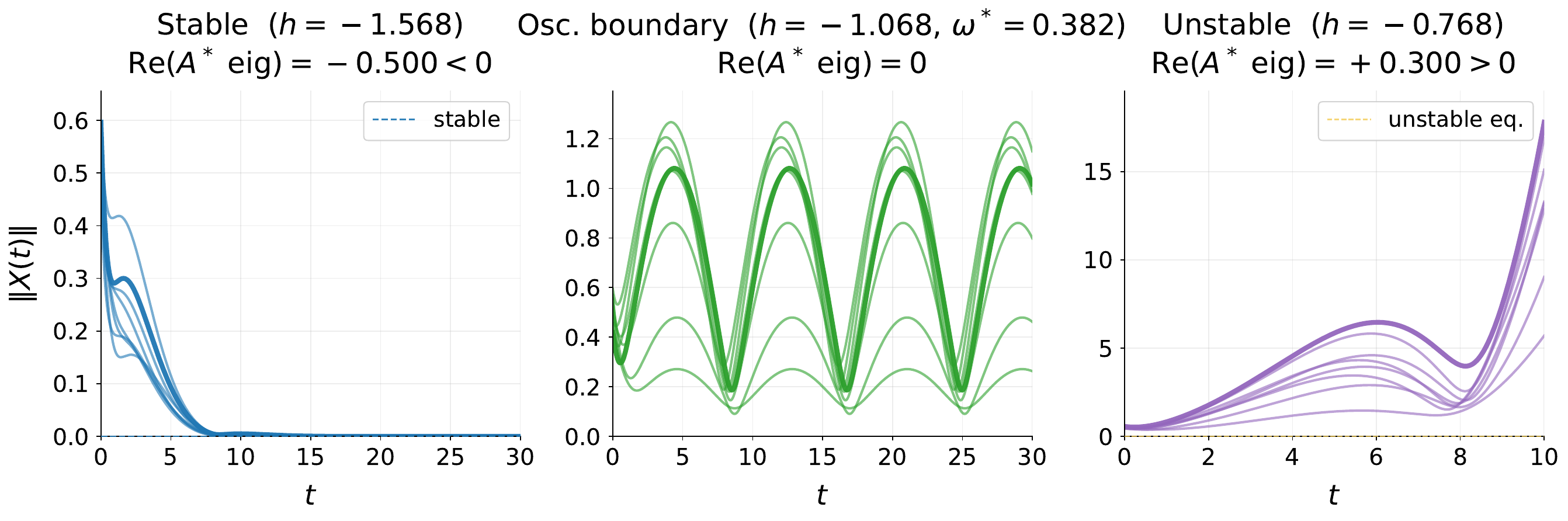}
    \caption{Scenario~2 ($\lambda_{\max} >0$).}
    \label{fig:b2plus_s2}
  \end{subfigure}

  \vspace{-0.5em}
  \caption{%
    \textbf{(a) SHC-2, S1:  oscillatory crossing B2$^-$}
    (fix $\det(H) > \mathcal{D}_1$). Left ($\operatorname{tr}(H) < 0$): damped oscillations. Centre ($\operatorname{tr}(H) = 0$):  oscillations (contrast critical modes). Right ($\operatorname{tr}(H) > 0$): divergence.
    \textbf{(b) SHC-2, S2: oscillatory crossing B2$^+$}
    (fix $\det(H) > \mathcal{D}_2$). Left ($\operatorname{tr}(H) < B$): damped oscillations. Centre ($\operatorname{tr}(H) = B$): flat oscillation envelopes, consistent with exact uniform linearity. Right ($\operatorname{tr}(H) > B$): divergence, slower than Scenario~1.}
  \label{fig:shc2-oscillatory}
  \vspace{-0.1in}
\end{figure}

\textbf{Scenario~1 ($\lambda_{\max} <0$):} Static boundary (B1$^-$, Figure~\ref{fig:b1minus}): trajectories converge in the stable regime, exhibit IC-dependent critical slowing at $\det(H)=\mathcal{D}_1$, and grow beyond the threshold. Oscillatory crossing (B2$^-$, Figure~\ref{fig:b2minus_s1}): trajectories show damped oscillations when stable, IC-dependent oscillations at $\tr(H)=0$, and growing norms over the simulated interval after crossing; the finite-time plots do not establish periodic
branches. 

\begin{figure}[t]
\centering
\begin{subfigure}[t]{0.48\linewidth}
  \centering
  \includegraphics[width=\linewidth]{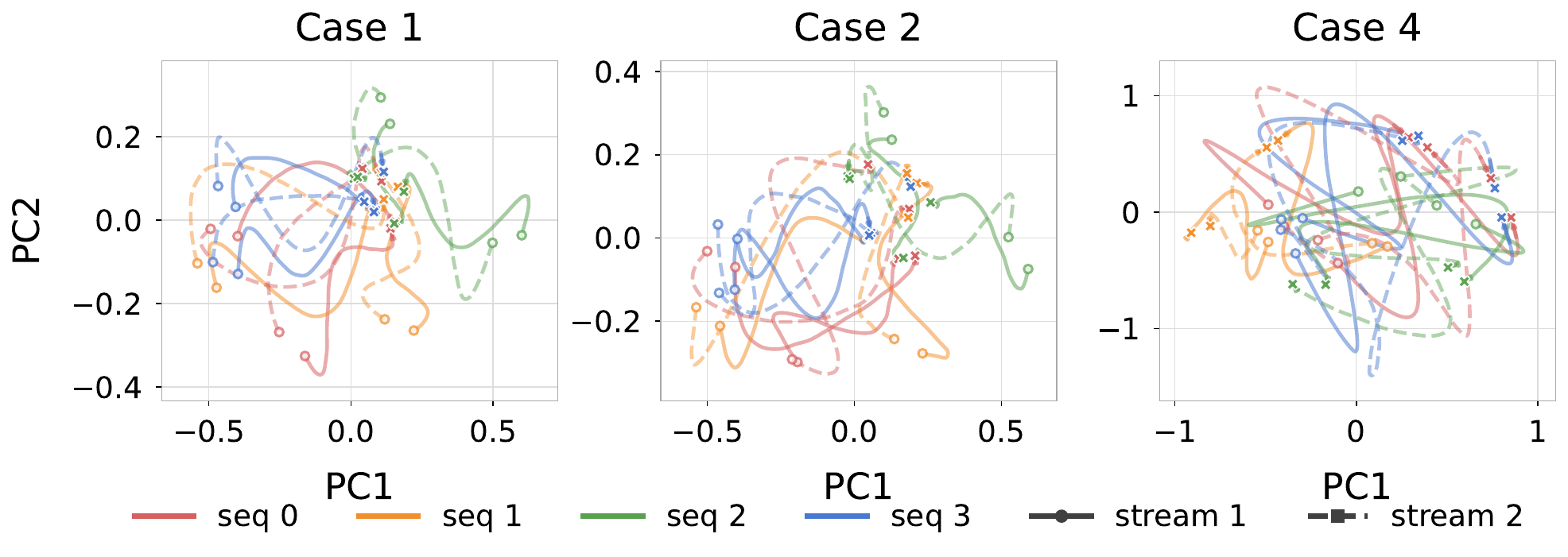}
  \caption{Scenario~1 ($\lambda_{\max} < 0$), PCA.}
  \label{fig:shc2_pretrained_s1}
\end{subfigure}%
\hfill
\smash{\raisebox{0.15cm}{%
  \tikz{\draw[dashed, gray, line width=0.4pt] (0,0) -- (0,2cm);}
}}%
\hfill
\begin{subfigure}[t]{0.48\linewidth}
  \centering
  \includegraphics[width=\linewidth]{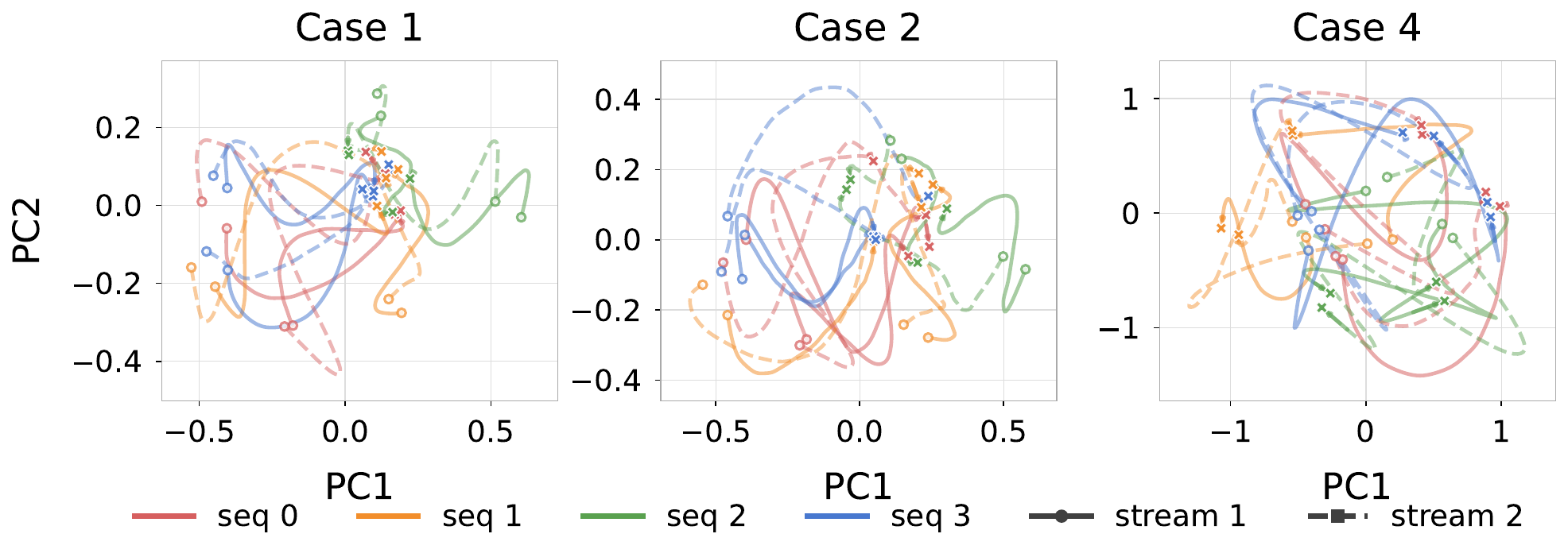}
  \caption{Scenario~2 ($\lambda_{\max} > 0$), PCA.}
  \label{fig:shc2_pretrained_s2}
\end{subfigure}

\vspace{-0.5em}
\caption{\textbf{Pretrained SHC-2 token trajectories.} Open/filled circles denote initial/final layers; solid/dashed curves denote streams~1/2. Stable cases converge, critical cases show threshold behavior, and unstable cases diverge with stream-specific patterns.}
\label{fig:shc2_pretrained_side_by_side}
\vspace{-0.2in}
\end{figure}

\textbf{Scenario~2 ($\lambda_{\max} >0$):} Static boundary (B1$^+$, Figure~\ref{fig:b1plus}): IC-stratified freezing at $\det(H)=\mathcal{D}_2$ is consistent with the conditional exact linearity in Lemma~\ref{lem:degeneracy}. Oscillatory crossing (B2$^+$, Figure~\ref{fig:b2plus_s2}): nearly flat oscillation envelopes at $\tr(H)=B$ reflect exact linearity of the uniform centre. Pretrained trajectories (Figures~\ref{fig:shc2_pretrained_s1}, \ref{fig:shc2_pretrained_s2}) provide qualitative comparisons; their regime labels require the implementation check in Appendix~\ref{app:training-details}.

\section{Additional Experimental Results}
\label{sec:experiments}

We further test the practical impact of the predicted regimes by training 1-stream and 2-stream GPT-2~\cite{radford2019languagegpt2} variants with different hyper-connection configurations. Tables~\ref{tab:ppl_configs_1stream} and~\ref{tab:ppl_configs_2stream} in Appendix~\ref{app:training-details} report the measured perplexities. Several configurations historically labelled unstable outperform the
corresponding stable-labelled configurations, and the best reported Scenario 2 runs improve on their
baselines. This is an empirical association, not a consequence of the local ODE theorems. In particular,
the historical 2-stream Case 2 label and implementation conventions require the consistency checks
described in Appendix~\ref{app:training-details}. The original measured values and historical labels are retained pending
run-level revalidation; they should not be read as a certified stability classification of the trained model.

\section{Concluding Remarks}
\label{sec:conclusion}

We analyzed self-attention token dynamics with static hyper-connections through bifurcation theory. Hyper-connection parameters make the collapsed fixed point's hyperbolicity tunable, turning representation collapse into a tractable stability problem. For SHC-1, a closed-form threshold $h_1^*$  gives a pitchfork under the stated conditions, separating local collapse from nontrivial equilibria or escape; for SHC-2, the coupling matrix $H$ creates two stability boundaries and static/ oscillatory instabilities. Experiments
explore related trajectory patterns and report perplexity improvements for some selected configurations.
These observations do not prove a causal performance benefit from ODE instability; the training
implementation and regime labels require the checks in Appendix~\ref{app:training-details}. 
Our analysis is limited to static hyper-connections and attention-only continuous-depth dynamics with shared weights, omitting dynamic hyper-connections, layer normalization, feed-forward networks, and positional encodings. In addition, the shared-parameter SHC-2 setting induces an exactly linear uniform center manifold when all critical modes are uniform, leaving general contrast-mode classification open for future work.

\newpage
\begin{ack}
This paper is dedicated to Professor Richard G. Baraniuk on the occasion of his 60th birthday.

This research is supported by the National Research Foundation Singapore under the AI Singapore Programme (AISG Award No: AISG2-TC-2023-012-SGIL). This research is also supported by the Ministry of Education, Singapore, under the Academic Research Fund Tier 1 (FY2023) (A-8002040-00-00, A-8002039-00-00), the NUS Presidential Young Professorship Award (A-0009807-01-00), the NUS Artificial Intelligence Institute--Seed Funding (A-8003062-00-00), and the Cross Faculty Grant 2025, CFG25-012 (A-8004460-00-00). T. T. Nguyen acknowledges support from the NSFC Excellent Young Scientists Fund (Overseas) and the Research Start-up Fund of Shanghai Jiao Tong University.
\end{ack}

\bibliographystyle{plainnat}
\bibliography{references}


\newpage 
\appendix
\begin{center}
{\bf \Large{Supplement to ``Understanding the Effects of Hyper-Connections on Self-Attention Dynamics: A Bifurcation Analysis''}}
\end{center}

\DoToC

\section{Related Work}

\paragraph{Token dynamics in deep sequence models.}
Recent works have studied deep sequence models by interpreting layer depth as a time variable and analyzing the induced dynamics of token representations \cite{pham2026dynamical, vo2025demystifying, geshkovski2024emergence}. For Transformers \cite{vaswani2017attention, abdullaev2025transformer, liu2024deepseek, nguyen2024pidformer, yang2021focal, radford2019languagegpt2, haber2018stable, 2015yahooagnews, scholkemper2024residual}, this viewpoint models self-attention as an interacting particle system and has been used to characterize clustering, representation collapse, metastable behavior, and divergence of token embeddings. These analyses show that the qualitative regime of token trajectories can often be determined by model parameters, such as the attention and value matrices, and that convergent or collapsed regimes may negatively affect performance. Related dynamical analyses such as \cite{vo2025demystifying} have also been developed for selective state-space models such as Mamba \cite{gu2024mamba, wang2024mamba, patro2024mamba, wang2024mambabyte, li2024videomamba, gupta2022diagonal}, where continuous-depth limits reveal convergence, divergence, token-order effects, and clustering phenomena. Together, these works suggest that token dynamics provide a useful theoretical lens for understanding representation quality in deep sequence models.

\paragraph{Residual connections and hyper-connections.}
Residual connections \cite{he2016deep, lin2018resnet, scholkemper2024residual} are central to the trainability of deep architectures \cite{pioro2024moe, ma2024semi, nguyen2022s4nd, li2024videomamba, yang2024vivim, wang2022does, su2024rope}, but different residual designs can induce different trade-offs between optimization stability and representation collapse. In Transformers, Pre-Norm \cite{xiong2020layer} variants help alleviate gradient instability but may lead to highly similar hidden states across layers, while Post-Norm variants can reduce collapse at the cost of more difficult optimization \cite{zhu2025hyperconnections}. Hyper-connections \cite{zhu2025hyperconnections, xie2025mhc, deepseekai2026deepseekv4} were proposed as a learnable alternative to standard residual connections, introducing trainable depth-wise and width-wise couplings that mix hidden states across layers and streams. Empirically, hyper-connected models reduce adjacent-layer similarity and improve pretraining performance, indicating that cross-layer coupling plays an important role in preserving representation diversity.

\section{Setting and notation}\label{rev:setting}

\subsection{Hyper-connected self-attention and its continuous-depth limits}
Throughout, $d\ge1$ and $L\ge2$.
Tokens are indexed by $\ell=1,\dots,L$ and layers by $k$. The classical residual Transformer update is
\begin{equation}\label{rev:eq:RC}
x^{(\ell)}(k+1)=x^{(\ell)}(k)+\mathrm{Layer}\bigl(x^{(\ell)}(k),\{x^{(i)}(k)\}_{i=1}^{L}\bigr).
\end{equation}
\emph{Hyper-connections} (HC) expand this to $N$ parallel streams per token with learnable couplings:
\begin{equation}\label{rev:eq:HC}
x_i^{(\ell)}(k+1)=\sum_{j=1}^{N}h^{(\ell)}_{ij}\,x_j^{(\ell)}(k)+\beta^{(\ell)}_i\,
\mathrm{Layer}\Bigl(\sum_{j=1}^{N}\alpha^{(\ell)}_j x_j^{(\ell)}(k),\Bigl\{\sum_{j=1}^{N}\alpha^{(l)}_j x_j^{(l)}(k)\Bigr\}_{l=1}^{L}\Bigr),\qquad i=1,\dots,N,
\end{equation}
with intra-token connection matrix $H^{(\ell)}=(h^{(\ell)}_{ij})\in\R^{N\times N}$, input-scaling weights $\alpha^{(\ell)}_j$ and output-scaling weights $\beta^{(\ell)}_i$. The paper studies the \emph{static} variant (SHC), for which the parameters are input-independent, in two cases:

\begin{itemize}[leftmargin=2em]
\item \textbf{SHC-1} ($N=1$, token-dependent parameters $h^{(\ell)},\alpha^{(\ell)},\beta^{(\ell)}$):
\begin{equation}\label{rev:eq:SHC1-discrete}
x^{(\ell)}(k+1)=h^{(\ell)}x^{(\ell)}(k)+\beta^{(\ell)}\,
\mathrm{Layer}\bigl(\alpha^{(\ell)}x^{(\ell)}(k),\{\alpha^{(i)}x^{(i)}(k)\}_{i=1}^{L}\bigr);
\end{equation}

\item \textbf{SHC-2} ($N=2$, parameters $H\in\R^{2\times2}$, $\alpha,\beta\in\R^{2}$ shared across token positions).
\begin{equation}\label{rev:eq:SHC2-discrete}
x_i^{(\ell)}(k+1)=\sum_{j=1}^{2}h_{ij}\,x_j^{(\ell)}(k)+\beta_i\,
\mathrm{Layer}\Bigl(\sum_{j=1}^{2}\alpha_j x_j^{(\ell)}(k),\Bigl\{\sum_{j=1}^{2}\alpha_j x_j^{(l)}(k)\Bigr\}_{l=1}^{L}\Bigr),\qquad i=1,2.
\end{equation}
\end{itemize}
Token-dependence in SHC-1 and parameter sharing in SHC-2 are complementary tractability choices; see Remark~\ref{app_remark_shared-parameter-shc-1} (Section~\ref{rev:sec:F3}) for the discussion of what happens under the opposite choices.

Following \citet{pham2026dynamical}, the layer computation is self-attention only, with layer-independent attention matrix $W\in\R^{d\times d}$ and value matrix $V\in\R^{d\times d}$:
\begin{equation}\label{rev:eq:attn}
\mathrm{Attn}(u;\{v^{(i)}\}) := V^{\top}\sum_{i=1}^{L}\sm\bigl(u^{\top}Wv^{(i)}\bigr)\,v^{(i)},\qquad
\sm\bigl(u^{\top}Wv^{(i)}\bigr)=\frac{e^{u^{\top}Wv^{(i)}}}{\sum_{j}e^{u^{\top}Wv^{(j)}}}.
\end{equation}
Writing $Z^{(\ell)}(t)\in\R^{d}$ (resp.\ $Z_i^{(\ell)}(t)$) for the representation of token $\ell$ at continuous depth $t$, for each token $\ell=1,\dots,L$ the three models are
\begin{small}
\begin{alignat}{2}
  \dot{Z}^{(\ell)}
  &= V^\top \sum_{i=1}^{L}
     \softmax\,\!\bigl({Z^{(\ell)}}^\top W Z^{(i)}\bigr)\,Z^{(i)},
  \tag{ODE-1}\\[-6pt]
  \dot{Z}^{(\ell)}
  &= (h^{(\ell)}-1)\,Z^{(\ell)}
    + \beta^{(\ell)} V^\top \sum_{i=1}^{L} \softmax\,\!\bigl((\alpha^{(\ell)} Z^{(\ell)})^{\top} W (\alpha^{(i)} Z^{(i)})\bigr)
      \,\alpha^{(i)} Z^{(i)},
  \tag{ODE-2}\\[-6pt]
  \dot Z^{(\ell)}_i
  &= \sum_{j=1}^{2}(h_{ij}-\delta_{ij})\,Z_j^{(\ell)}
    + \beta_i V^\top
      \sum_{h=1}^{L}
      \softmax\,\!\!\Bigl(\tilde{Z}^{(\ell)\top} W \tilde Z^{(h)}\Bigr)
      \,\tilde Z^{(h)},
  &\quad &i=1,2, 
   \tag{ODE-3}
\end{alignat}
\end{small}
where $\tilde Z^{(\ell)}\defeq\sum_{j=1}^2\alpha_j Z_j^{(\ell)}$ is the weighted-sum attention input for token $\ell$.

Here matrix indices use the output-row/input-column convention: $h_{ij}$ maps stream $j$ to stream $i$. $\delta_{ij}$ is the Kronecker delta, equal to $1$ if $i=j$ and $0$ otherwise.

\paragraph{From discrete hyper-connections to continuous depth}
We start from the HC update \eqref{rev:eq:HC}, with $\operatorname{Layer}=\operatorname{Attn}$ as defined in \eqref{rev:eq:attn}, and additionally assume that all parameters are shared across layers. For brevity, write
\[
\tilde x^{(\ell)}(k) :=\sum_{j=1}^{N}\alpha_j^{(\ell)}x_j^{(\ell)}(k).
\]

For $K$ layers over a fixed depth interval $[0,T]$, set $\Delta t=T/K$. A finite continuous-depth limit requires the layer increment to be of order $\Delta t$; this does not generally hold for the unscaled update above. Following the step-size construction for residual networks
in \citet[Eq.~(2.1)]{haber2018stable}, we introduce a family of HC updates whose effective discrete coefficients are
\begin{equation}\label{rev:eq:step-coefficients}
\begin{aligned}
h_{ij,\Delta t}^{(\ell)}
&:=\delta_{ij}
+\Delta t\bigl(h_{ij}^{(\ell)}-\delta_{ij}\bigr),\\
\beta_{i,\Delta t}^{(\ell)}
&:=\Delta t\,\beta_i^{(\ell)},\qquad
\alpha_{j,\Delta t}^{(\ell)}:=\alpha_j^{(\ell)}.
\end{aligned}
\end{equation}
The unsubscripted parameters are fixed as $\Delta t$ varies, whereas the subscripted coefficients are those used in each discrete update. At $\Delta t=1$, they coincide with the original coefficients. This construction preserves the HC form, but the step-size scaling is an additional modelling choice rather than a requirement of the original architecture.

Writing $x_{i,\Delta t}^{(\ell)}(k)$ for the resulting discrete states and
$\tilde x_{\Delta t}^{(\ell)}(k) =\sum_j\alpha_j^{(\ell)}x_{j,\Delta t}^{(\ell)}(k)$,
the update gives the exact difference quotient
\begin{equation}\label{rev:eq:depth-quotient}
\begin{aligned}
&\frac{x_{i,\Delta t}^{(\ell)}(k+1)
      -x_{i,\Delta t}^{(\ell)}(k)}{\Delta t}\\
&\quad=
\sum_{j=1}^{N}
\bigl(h_{ij}^{(\ell)}-\delta_{ij}\bigr)
x_{j,\Delta t}^{(\ell)}(k)
+\beta_i^{(\ell)}\operatorname{Attn}\!\left(
\tilde x_{\Delta t}^{(\ell)}(k);
\{\tilde x_{\Delta t}^{(q)}(k)\}_{q=1}^{L}
\right).
\end{aligned}
\end{equation}

To make the passage to continuous depth explicit, set $t_k=k\Delta t$ and introduce smooth interpolating curves $Z_{i,\Delta t}^{(\ell)}:[0,T]\to\mathbb{R}^d$ satisfying
\[
Z_{i,\Delta t}^{(\ell)}(t_k)
=x_{i,\Delta t}^{(\ell)}(k),
\qquad
Z_{i,\Delta t}^{(\ell)}(t_k+\Delta t)
=x_{i,\Delta t}^{(\ell)}(k+1).
\]
The subscript $\Delta t$ indicates that the interpolating curve depends on the discrete step size. We reserve $Z_i^{(\ell)}(t)$ for its continuous-depth limit as $\Delta t\to0$.

To identify the limiting equation, suppose these interpolants converge in $C^1$ to smooth curves $Z_i^{(\ell)}$ as $\Delta t\to0$. First-order expansion then gives, uniformly over the grid points,
\[
Z_{i,\Delta t}^{(\ell)}(t_k+\Delta t)
=
Z_{i,\Delta t}^{(\ell)}(t_k)
+\Delta t\,\dot Z_{i,\Delta t}^{(\ell)}(t_k)
+o(\Delta t).
\]
Substituting this expression into \eqref{rev:eq:depth-quotient} yields
\begin{align*}
\dot Z_{i,\Delta t}^{(\ell)}(t_k)+o(1)
&=
\sum_{j=1}^{N}
\bigl(h_{ij}^{(\ell)}-\delta_{ij}\bigr)
Z_{j,\Delta t}^{(\ell)}(t_k) +
\beta_i^{(\ell)}\operatorname{Attn}\!\left(
\tilde Z_{\Delta t}^{(\ell)}(t_k);
\{\tilde Z_{\Delta t}^{(q)}(t_k)\}_{q=1}^{L}
\right),
\end{align*}
where
$\tilde Z_{\Delta t}^{(\ell)}
:=\sum_j\alpha_j^{(\ell)}Z_{j,\Delta t}^{(\ell)}$.
Letting $\Delta t\to0$, we obtain
\begin{equation}\label{rev:eq:general-HC-limit}
\begin{aligned}
\dot Z_i^{(\ell)}(t)
&=
\sum_{j=1}^{N}
\bigl(h_{ij}^{(\ell)}-\delta_{ij}\bigr)
Z_j^{(\ell)}(t) +
\beta_i^{(\ell)}\operatorname{Attn}\!\left(
\tilde Z^{(\ell)}(t);
\{\tilde Z^{(q)}(t)\}_{q=1}^{L}
\right),
\qquad
\tilde Z^{(\ell)}(t)
:=\sum_{j=1}^{N}\alpha_j^{(\ell)}Z_j^{(\ell)}(t).
\end{aligned}
\end{equation}

For fixed parameters, the vector field $F$ is smooth and
satisfies $\|F(X)\|\le C\|X\|$, since attention weights
are nonnegative and sum to one. Gronwall's inequality
bounds exact and Euler trajectories on each fixed finite
interval, and standard Euler convergence then applies.
This also excludes finite-time blow-up, but does not
establish uniform-in-time approximation or stability
of the unscaled discrete network. The three models follow as special cases:
\eqref{eq:vf1} takes $N=1$ with
$h_{11}^{(\ell)}=\alpha_1^{(\ell)}=\beta_1^{(\ell)}=1$
for every token;
\eqref{eq:vf2} takes $N=1$ with token-dependent parameters
$h_{11}^{(\ell)}=h^{(\ell)}$,
$\alpha_1^{(\ell)}=\alpha^{(\ell)}$, and
$\beta_1^{(\ell)}=\beta^{(\ell)}$;
and \eqref{eq:vf3} takes $N=2$ with parameters shared
across token positions. We then analyse the long-time dynamics of the resulting continuous-depth model. Its parameter conditions guide the experimental configurations,
allowing us to test whether the predicted qualitative regimes are also observed in finite-depth pretrained models. Agreement provides empirical support for the relevance of the ODE analysis beyond its idealised setting; an exact correspondence of stability regimes
additionally requires checking the discrete update and the model assumptions.

\subsection{Standing assumptions}
\begin{assumption} \label{rev:ass:31}

Consider the self-attention dynamics with hyper-connections introduced in Section~\ref{sec:hc-attn-dynamics}. We assume the following:

(A) The value matrix $V$ is a real symmetric matrix, with nonzero eigenvalues listed with multiplicity as $\lambda_1,\ldots,\lambda_r$ and corresponding eigenvectors $v_1,\ldots,v_r\in\R^d$. For $r>0$, we denote $\lambda_{\max}\defeq\max_k\lambda_k$ and $\lambda_{\min}\defeq\min_k\lambda_k$. 

(B) Input- and output- scaling weights are positive: $\alpha^{(\ell)}, \beta^{(\ell)}>0$ for SHC-1, and $\alpha_1, \alpha_2, \beta_1, \beta_2 >0$ for SHC-2. For pitchfork sign claims only, assume $W=W^\top\succ 0$. Throughout, $L \ge 2$.
\end{assumption}



\section{Common fixed point and the residual-connection obstruction}\label{sec:proof_fundamental_lemma}\label{sec:AppNorm}

\begin{lemma}[Common fixed point]\label{app:lemma:common-fixed-point}
The origin $Z=0$ is a fixed point of each of \eqref{eq:vf1}--\eqref{eq:vf3}.
\end{lemma}

\begin{proof}
At $Z=0$ all attention logits vanish, so $\sm(0)=\tfrac1L\ones_L$. Hence each right-hand side evaluates to $0$, confirming that $Z=0$ is a fixed point.
\end{proof}

\begin{definition}[Zero-state collapse and local stability]\label{app:definition:zero-state-collapse-and-local-stability}
A trajectory collapses to zero if every token and stream representation tends to zero as $t\to\infty$. We say that the origin is locally asymptotically stable when it is Lyapunov stable and attracts all initial conditions in some neighbourhood. Local exponential stability additionally requires a uniform exponential decay estimate. Convergence of one trajectory is not equivalent to stability of the equilibrium. Instability implies that some arbitrarily small perturbations leave a neighbourhood; it does not imply that every trajectory escapes, that norms diverge, or that performance improves.
\end{definition}

\begin{lemma}[Stable $V^{\top}$]\label{lm:NegEigVT}
Let $W,V\in\R^{n\times n}$ be symmetric with $W\succ0$. If $V$ is invertible and $W(V^{\top})^{-1}\prec0$, then all eigenvalues of $V^{\top}$ are strictly negative.
\end{lemma}

\begin{proof}
Put $A=W(V^\top)^{-1}$. For any eigenpair $(\lambda,x)$ of $V$ we have $x^{\top}Ax=\tfrac1\lambda\,x^{\top}Wx$. Since $A\prec0$ implies $x^{\top}Ax<0$ and $W\succ0$ implies $x^{\top}Wx>0$, we get $1/\lambda<0$, hence $\lambda<0$.
\end{proof}

\begin{proposition}[Non-hyperbolicity of residual self-attention]\label{app:proposition:non-hyperbolicity-of-residual-self-attention}
For the residual self-attention dynamics \eqref{eq:vf1}, the Jacobian at the origin is
\[
J_{\mathrm{RC}}(0)=\frac1L\,\ones_L\ones_L^{\top}\otimes V^{\top} \in \mathbb{R}^{dL \times dL}.
\]
In particular $\rank(J_{\mathrm{RC}})=\rank(V)\le d<dL$, and therefore the origin is non-hyperbolic whenever $L>1$.
\end{proposition}

\begin{proof}
Write $s_{\ell k}:=Z^{(\ell)\top}WZ^{(k)}$ and $p^{(\ell)}_k:=\operatorname{softmax}_k(s_{\ell\cdot})=e^{s_{\ell k}}\big/\sum_{h=1}^L e^{s_{\ell h}}$, so that
\[
F^{(\ell)}(Z)=V^\top\sum_{k=1}^L p^{(\ell)}_k Z^{(k)},
\qquad
F^{(\ell)}_a=\sum_{c=1}^d V_{ca}\sum_{k=1}^L p^{(\ell)}_k Z^{(k)}_c ,
\qquad a=1,\dots,d .
\]
By the product rule, for $j=1,\dots,L$ and $b=1,\dots,d$,
\[
\frac{\partial F^{(\ell)}_a}{\partial Z^{(j)}_b}
=\sum_{c=1}^d V_{ca}\Big(\sum_{k=1}^L Z^{(k)}_c\,
 \frac{\partial p^{(\ell)}_k}{\partial Z^{(j)}_b}
 + p^{(\ell)}_j\,\delta_{cb}\Big).
\]
At $Z=0$: every $Z^{(k)}_c=0$ while $\partial p^{(\ell)}_k/\partial Z^{(j)}_b$ is finite (the softmax is smooth), so the first sum vanishes; and $s_{\ell k}=0$ gives $p^{(\ell)}_j(0)=\tfrac1L$. Hence
\[
\frac{\partial F^{(\ell)}_a}{\partial Z^{(j)}_b}\bigg|_{Z=0}
=\frac1L V_{ba}=\frac1L\big(V^\top\big)_{ab}
\;\Longrightarrow\;
\frac{\partial F^{(\ell)}}{\partial Z^{(j)}}\bigg|_{Z=0}=\frac1L V^\top
\quad\forall\,\ell,j,
\]
\[
J_{\mathrm{RC}}(0)=\Big(\frac{\partial F^{(\ell)}}{\partial Z^{(j)}}\Big|_{0}\Big)_{\ell,j=1}^{L}
=\frac1L\begin{pmatrix}V^\top&\cdots&V^\top\\ \vdots&&\vdots\\ V^\top&\cdots&V^\top\end{pmatrix}
=\frac1L\mathbf 1_L\mathbf 1_L^\top\otimes V^\top .
\]
Finally,
\[
\operatorname{rank}J_{\mathrm{RC}}(0)
=\operatorname{rank}\big(\mathbf 1_L\mathbf 1_L^\top\big)\cdot\operatorname{rank}V^\top
=\operatorname{rank}V\le d<dL \quad (L>1),
\]
so $\dim (\ker J_{\mathrm{RC}})(0)\ge d(L-1)\ge 1$: $J_{\mathrm{RC}}(0)$ has the eigenvalue $0$, and the origin is non-hyperbolic.
\end{proof}

\section{SHC-1: one-stream static hyper-connections}\label{sec:AppVF1}\label{rem:assumptions}

\subsection{Rescaling and Jacobian matrix}
\begin{lemma}[Rescaled coordinates]\label{lem:shc1-rescaling}
Define the rescaled variables
\[
X^{(\ell)}(t):=\alpha^{(\ell)}Z^{(\ell)}(t),\qquad \gamma^{(\ell)}:=\alpha^{(\ell)}\beta^{(\ell)},\qquad \ell=1,\dots,L.
\]
Under this substitution the vector field \eqref{eq:vf2} transforms to
\begin{equation}\label{rev:eq:SHC1}
\begin{aligned}
\dot X^{(\ell)}&=(h^{(\ell)}-1)X^{(\ell)}+
\gamma^{(\ell)}V^{\top}\sum_{i=1}^{L}
\sm\bigl(X^{(\ell)\top}WX^{(i)}\bigr)X^{(i)}\\
&=:F^{(\ell)}(X),\qquad \ell=1,\dots,L.
\end{aligned}
\end{equation}
We henceforth work in the $X$-coordinates.
\end{lemma}

\begin{proof}
Multiplying both sides of \eqref{eq:vf2} for token $\ell$ by $\alpha^{(\ell)}$ and substituting $X^{(\ell)}=\alpha^{(\ell)}Z^{(\ell)}$, $X^{(i)}=\alpha^{(i)}Z^{(i)}$:
\[
\frac{dX^{(\ell)}}{dt}=\alpha^{(\ell)}\frac{dZ^{(\ell)}}{dt}
=\alpha^{(\ell)}(h^{(\ell)}-1)Z^{(\ell)}
+\alpha^{(\ell)}\beta^{(\ell)}V^{\top}\sum_{i=1}^{L}\sm\bigl(\alpha^{(\ell)}Z^{(\ell)\top}W\alpha^{(i)}Z^{(i)}\bigr)\,\alpha^{(i)}Z^{(i)}.
\]
Using $\alpha^{(\ell)}Z^{(\ell)}=X^{(\ell)}$, $\alpha^{(i)}Z^{(i)}=X^{(i)}$ and $\alpha^{(\ell)}\beta^{(\ell)}=\gamma^{(\ell)}$ yields \eqref{rev:eq:SHC1}.
\end{proof}

\begin{lemma}[Jacobian structure of SHC-1]\label{lem:jac_vf2}
The Jacobian of system \eqref{rev:eq:SHC1} at $X=0$ is
\begin{equation}\label{rev:eq:Jkron}
J_{\mathrm{SHC1}}=H_{\diag}\otimes I_d+M\otimes V^{\top} \in \mathbb{R}^{dL\times dL},\qquad
H_{\diag}=\diag\bigl(h^{(1)}-1,\dots,h^{(L)}-1\bigr) \in \mathbb{R}^{L\times L},
\end{equation}
where $M=\frac1L\,\gamma\ones_L^{\top} \in \mathbb{R}^{L\times L}$ with $\gamma=(\gamma^{(1)},\dots,\gamma^{(L)})^{\top}$.
\end{lemma}

\begin{proof}
Write $p^{(\ell)}_k:=\operatorname{softmax}_k\big(X^{(\ell)\top}WX^{(\cdot)}\big)$, so that
\[
F^{(\ell)}(X)=(h^{(\ell)}-1)X^{(\ell)}+\gamma^{(\ell)}V^\top\sum_{k=1}^L p^{(\ell)}_k X^{(k)} \in \mathbb{R}^{d},
\]
of which each component
\[
F^{(\ell)}_a=(h^{(\ell)}-1)X^{(\ell)}_a+\gamma^{(\ell)}\sum_{c=1}^d V_{ca}\sum_{k=1}^L p^{(\ell)}_k X^{(k)}_c \in \mathbb{R} .
\]
For $j=1,\dots,L$ and $a,b=1,\dots,d$,
\[
\frac{\partial F^{(\ell)}_a}{\partial X^{(j)}_b}
=(h^{(\ell)}-1)\,\delta_{\ell j}\delta_{ab}
+\gamma^{(\ell)}\sum_{c=1}^d V_{ca}\Big(\sum_{k=1}^L X^{(k)}_c\,
\frac{\partial p^{(\ell)}_k}{\partial X^{(j)}_b}+p^{(\ell)}_j\,\delta_{cb}\Big).
\]
At $X=0$ we have $X^{(k)}_c=0$ and $p^{(\ell)}_j(0)=\tfrac1L$, hence
\[
\frac{\partial F^{(\ell)}_a}{\partial X^{(j)}_b}\bigg|_{X=0} =(h^{(\ell)}-1)\,\delta_{\ell j}\delta_{ab}+\frac{\gamma^{(\ell)}}{L}\big(V^\top\big)_{ab}\]
\[
\;\Longrightarrow\;
(J_{\mathrm{SHC1}})_{\ell j}:=\frac{\partial F^{(\ell)}}{\partial X^{(j)}}\bigg|_{X=0}
=(h^{(\ell)}-1)\,\delta_{\ell j}\,I_d+\frac{\gamma^{(\ell)}}{L}V^\top .
\]
Since the $(\ell,j)$ block of $A\otimes B$ is $A_{\ell j}B$, and $(H_{\rm diag})_{\ell j}=(h^{(\ell)}-1)\delta_{\ell j}$,
$M_{\ell j}=\tfrac{1}{L}\gamma^{(\ell)}$,
\[
J_{\mathrm{SHC1}}=\big((J_{\mathrm{SHC1}})_{\ell j}\big)_{\ell,j=1}^L
=\big((H_{\rm diag})_{\ell j}I_d+M_{\ell j}V^\top\big)_{\ell,j=1}^L
=H_{\rm diag}\otimes I_d+M\otimes V^\top .
\qedhere
\]
\end{proof}

\subsection{Spectrum of Jacobian $J_{\mathrm{SHC1}}$}
\subsubsection{Setup and Notation} \label{rv:sec:setup-SHC1-Jacobian}
Let $P_1,\dots,P_s$ be the \emph{distinct} values taken by $h^{(1)},\dots,h^{(L)}$, and set
\[
  \mathcal G_g:=\{\,i: h^{(i)}=P_g\,\},\qquad
  q_g:=|\mathcal G_g|,
\]
so $\sum_{g}q_g=L$, and $s=L$ exactly when all $h^{(i)}$ are distinct. Define the secular function
\begin{equation}\label{rev:eq:secular}
  f(\mu)\;:=\;\sum_{g=1}^{s}\frac{\sum_{i\in\mathcal G_g}\gamma^{(i)}}{\mu-(P_g-1)}.
\end{equation}

By Assumption~\ref{rev:ass:31}(A), $V$ is real symmetric; fix an orthonormal eigenbasis of $\R^d$. Let $\Lambda$ be the set of distinct nonzero eigenvalues of $V^\top$. For each $\lambda \in \Lambda$, define its eigenspace $E_\lambda:=\ker(V^\top-\lambda I)$ of dimension $n_\lambda$, so $\sum_{\lambda\in\Lambda}n_\lambda=r=\rank(V)$ and $\dim(\ker V^\top)=d-r$. Write $A_\lambda:=\Hdiag+\tfrac{\lambda}{L}\gamma\ones_L^\top$.

\subsubsection{Reduction and the block spectrum}
\begin{lemma}[Invariant splitting]\label{rev:lem:split}
The decomposition
\[
  \R^{dL}
  \;=\;
  \Big(\R^L\otimes\ker V^\top\Big)
  \;\oplus\;
  \bigoplus_{\lambda\in\Lambda}\Big(\R^L\otimes E_\lambda\Big)
\]
is $J_{\mathrm{SHC1}}$-invariant, and
\[
  J_{\mathrm{SHC1}}\big|_{\R^L\otimes\ker V^\top}=\Hdiag\otimes I_{d-r},
  \qquad
  J_{\mathrm{SHC1}}\big|_{\R^L\otimes E_\lambda}=A_\lambda\otimes I_{n_\lambda}.
\]
    
\end{lemma} 

\begin{proof}
\emph{The splitting.} Since $V$ is symmetric, the spectral theorem gives the orthogonal decomposition $\mathbb R^d=\ker V^\top\oplus\bigoplus_{\lambda\in\Lambda}E_\lambda$. Choosing a basis of each summand and taking the union produces a basis of $\mathbb R^d$; the corresponding vectors $e_i\otimes v_a$ then form a basis of $\mathbb R^{dL}$, partitioned according to the summand containing $v_a$. This is the displayed decomposition, and the dimensions add: $L(d-r)+\sum_\lambda Ln_\lambda=L(d-r)+Lr=dL$.

\emph{Invariance and the restrictions.} By the mixed-product rule, for
$u\in\mathbb R^L$, $v\in\mathbb R^d$,
\[
J_{\mathrm{SHC1}}(u\otimes v)=(H_{\rm diag}u)\otimes v+(Mu)\otimes(V^\top v).
\tag{$*$}
\]
Let $v_1,\dots,v_{d-r}$ be a basis of $\ker V^\top$. Every $X\in\mathbb R^L\otimes\ker V^\top$ has a unique expansion $X=\sum_a u_a\otimes v_a$ with $u_a\in\mathbb R^L$, and $V^\top v_a=0$ gives
\[
J_{\mathrm{SHC1}}X=\sum_{a=1}^{d-r}(H_{\rm diag}u_a)\otimes v_a\;\in\;\mathbb R^L\otimes\ker V^\top .
\]
Similarly, let $v_1,\dots,v_{n_\lambda}$ be a basis of $E_\lambda$. For
$X=\sum_a u_a\otimes v_a\in\mathbb R^L\otimes E_\lambda$, $V^\top v_a=\lambda v_a$ gives
\[
J_{\mathrm{SHC1}}X=\sum_{a=1}^{n_\lambda}\big[(H_{\rm diag}+\lambda M)u_a\big]\otimes v_a
=\sum_{a=1}^{n_\lambda}(A_\lambda u_a)\otimes v_a\;\in\;\mathbb R^L\otimes E_\lambda .
\]
Hence every summand is $J_{\mathrm{SHC1}}$-invariant. In the bases $\{e_i\otimes v_a\}$, i.e.\
identifying $\sum_a u_a\otimes v_a$ with $\sum_a u_a\otimes e_a$, the two
displays read
$J_{\mathrm{SHC1}}|_{\mathbb R^L\otimes\ker V^\top}=H_{\rm diag}\otimes I_{d-r}$ and
$J_{\mathrm{SHC1}}|_{\mathbb R^L\otimes E_\lambda}=A_\lambda\otimes I_{n_\lambda}$.
\end{proof}

\begin{lemma}[Spectrum of $A_\lambda$]\label{rev:lem:block}
Fix $\lambda\neq0$. The eigenvalues of $A_\lambda\in\R^{L\times L}$ are:
\begin{enumerate}
\item[(A)] $P_g -1$ for each $g$ with $q_g\ge2$, with eigenspace
\[
  \mathcal C_g:=\Big\{\,u\in\R^L:\ \supp(u)\subseteq\mathcal G_g,\ \textstyle\sum_{i\in\mathcal G_g}u_i=0\,\Big\},
  \qquad \dim\mathcal C_g=q_g-1 ;
\]
For a vector $u=(u_1,\ldots,u_L)^\top\in\mathbb{R}^L$, its support is $\supp(u):=\{i\in\{1,\ldots,L\}:u_i\neq 0\}$, the set of indices of its nonzero entries.
\item[(B)] the $s$ roots $\mu^\lambda_1<\dots<\mu^\lambda_s$ of
$f(\mu)=L/\lambda$, which are real, simple, strictly interlaced with the poles, and distinct from every $P_g-1$; the eigenvector for $\mu^\lambda_t$ is
\begin{equation}\label{rev:eq:eigvec}
  u^{(t,\lambda)}_j=\frac{\lambda}{L}\cdot\frac{\gamma^{(j)}}{\mu^\lambda_t-\big(h^{(j)}-1\big)},
  \qquad j=1,\dots,L,
\end{equation}
which is already normalised by $\ones_L^\top u^{(t,\lambda)}
=\tfrac{\lambda}{L}f(\mu^\lambda_t)=1$.
\end{enumerate}
In particular $A_\lambda$ is diagonalizable, with $(L-s)+s=L$ eigenvalues counted
with multiplicity, and $P_g-1\in\spec(A_\lambda)$ if and only if $q_g\ge2$.
\end{lemma}

\begin{proof}
Let $A_\lambda u=\mu u$. Explicitly,
\begin{equation}
    (\Hdiag - \mu I_L)u=- \frac{\lambda}{L}\gamma(\ones_L^\top u)
\end{equation}
Componentwise,
\begin{equation}\label{rev:eq:comp}
  \big(h^{(j)}-1-\mu\big)u_j=-\frac{\lambda\gamma^{(j)}}{L} \ones_L^\top u,
  \qquad j=1,\dots,L .
\end{equation}

\emph{Case $\mu=P_g-1$ for some $g$.} Taking $j\in\mathcal G_g$ in \eqref{rev:eq:comp} makes the left-hand side vanish, so $0=-\frac{\lambda\gamma^{(j)}}{L}\ones_L^\top u$; since
$\lambda\neq0$ and $\gamma^{(j)}>0$, this forces $\ones_L^\top u=0$. With this identity, \eqref{rev:eq:comp} reads $(h^{(j)}-1-\mu)u_j=0$ for all $j$, so $u_j=0$ whenever $h^{(j)}\neq P_g$, i.e.\ $\supp(u)\subseteq\mathcal G_g$; together with $\ones_L^\top u=0$ this says exactly $u\in\mathcal C_g$. Conversely every $u\in\mathcal C_g$ satisfies $A_\lambda u=\Hdiag u=(P_g-1)u$, the rank-one term being annihilated by $\ones_L^\top u=0$. The space $\mathcal C_g$ is the kernel of the nonzero linear functional $u\mapsto\sum_{i\in\mathcal G_g}u_i$ on the $q_g$-dimensional coordinate subspace $\operatorname{span}\{e_i:i\in\mathcal G_g\}$, so $\dim\mathcal C_g=q_g-1$ by rank-nullity; it is nonzero iff $q_g\ge2$. (In particular, a singleton group contributes no pole eigenvector; if all groups are singletons, there are no pole eigenvalues.)

\emph{Case $\mu\notin\{P_1-1,\dots,P_s-1\}$.} Then $h^{(j)}-1-\mu \neq 0$ for all $j$. If $\ones_L^\top u=0$ then \eqref{rev:eq:comp} gives $(h^{(j)}-1-\mu)u_j = 0$ for all $j$, hence $u_j=0$ for all $j$, contradicting $u\neq 0$. Thus $\ones_L^\top u\neq0$, and replacing $u$ by $\frac{u}{\ones_L^\top u}$ we may normalise $\ones_L^\top u=1$. Solving \eqref{rev:eq:comp} gives
\eqref{rev:eq:eigvec}, and applying $\ones_L^\top$ yields
\begin{equation}
    1 = \frac{\lambda}{L}\sum_{j=1}^{L} \frac{\gamma^{(j)}}{\mu -(h^{(j)}-1)}=\frac{\lambda}{L}\sum_{g=1}^{s} \frac{\sum_{j \in \mathcal G_g}\gamma^{(j)}}{\mu -(P_g-1)},
\end{equation}
equivalently,
\begin{equation}
    f(\mu)=\frac{L}{\lambda}.
\end{equation}
Since $\sum_{j \in \mathcal G_g}\gamma^{(j)}>0$, $f'(\mu)=-\sum_{g=1}^{s} \frac{\sum_{j \in \mathcal G_g}\gamma^{(j)}}{(\mu-P_g+1)^2}<0$: $f$
is strictly decreasing on each of the $s+1$ intervals determined by the poles, sweeping $0^-\!\to-\infty$ on $(- \infty,P_{\min}-1)$, $+\infty\!\to-\infty$ on each of the $s-1$ interior intervals, and $+\infty\!\to0^+$ on $(P_{\max}-1,\infty)$. Hence the horizontal line $L/\lambda$ is met exactly $s$ times, transversally, with the roots interlacing the poles. Each such $\mu$ has a one-dimensional eigenspace, since \eqref{rev:eq:eigvec} determines $u$ from $\ones_L^\top u$.

Counting, $\sum_g(q_g-1)+s=(L-s)+s=L$ independent eigenvectors, so $A_\lambda$
is diagonalizable.
\end{proof}

\subsubsection{Spectrum of $J_{\mathrm{SHC1}}$}
\begin{theorem}[Spectrum of the SHC-1 Jacobian; general form]\label{rev:thm:spectrum}
Under Assumption~\ref{rev:ass:31}, with the notation above, the $dL$ eigenvalues of $J_{\mathrm{SHC1}}$ are exactly the following two families, which are pairwise distinct.

\smallskip
\noindent\textbf{Family A (pole modes).} For each $g=1,\dots,s$ the value $P_g-1$, with geometric multiplicity
\[
  \operatorname{mult}(p_g)=q_g\,d-r\ 
\]
and eigenspace
\[
  \Big(\operatorname{span}\{e_i: i\in\mathcal G_g\}\otimes\ker V^\top\Big)
  \ \oplus\
  \Big(\mathcal C_g\otimes\range V\Big),
\]
of dimensions $q_g(d-r)$ and $(q_g-1)r$ respectively. The value $P_g-1$ is an eigenvalue of $J_{\mathrm{SHC1}}$ if and only if $q_gd>r$.

\smallskip
\noindent\textbf{Family B (secular modes).} For each $\lambda\in\Lambda$ and each of the $s$ roots $\mu^\lambda_t$ of $f(\mu)=L/\lambda$, the value $\mu^\lambda_t$, with geometric multiplicity
\[
  \operatorname{mult}(\mu^\lambda_t)=n_\lambda\ 
\]
and eigenspace $u^{(t,\lambda)}\otimes E_\lambda$, where $u^{(t,\lambda)}$ is given by \eqref{rev:eq:eigvec}. There are $rs$ such eigenvalues counted with multiplicity.

\smallskip
The two families together account for $\sum_{g}(q_gd-r)+rs=dL$ eigenvalues, all real; $J_{\mathrm{SHC1}}$ is diagonalizable.
\end{theorem}

\begin{proof}
By Lemma~\ref{rev:lem:split} it suffices to collect the spectra of the restrictions. On $\R^L\otimes\ker V^\top$ the operator is $\Hdiag\otimes I_{d-r}$, whose eigenvalue $P_g-1$ has eigenspace $\operatorname{span}\{e_i:i\in\mathcal G_g\}\otimes\ker V^\top$ of dimension $q_g(d-r)$. On $\R^L\otimes E_\lambda$ the operator is $A_\lambda\otimes I_{n_\lambda}$, so by Lemma~\ref{rev:lem:block} its spectrum is $P_g-1$ with multiplicity $(q_g-1)n_\lambda$ and each $\mu^\lambda_t$ with multiplicity $n_\lambda$. Summing the pole contributions over $\lambda$ gives $(q_g-1)r$, and $q_g(d-r)+(q_g-1)r=q_gd-r$.

The families are disjoint: no $\mu^\lambda_t$ equals a pole
(Lemma~\ref{rev:lem:block}), and $\mu^\lambda_t=\mu^{\lambda'}_{t'}$ would give $L/\lambda= f(\mu)=L/\lambda'$, hence $\lambda=\lambda'$ by injectivity of $\lambda\mapsto L/\lambda$, and then $t=t'$ by simplicity. Distinct $p_g$ are distinct by construction. Finally $\sum_g(q_gd-r)+\sum_{\lambda}s\,n_\lambda=dL-sr+sr=dL$, so the listed geometric multiplicities exhaust the dimension and $J_{\mathrm{SHC1}}$ is diagonalizable.
\end{proof}

\begin{corollary}[Shared parameters]\label{rev:cor:shared}
If $h^{(\ell)}\equiv h$ and $\gamma^{(\ell)}\equiv\gamma$ then $s=1$, $q_1=L$, $\Gamma_1=L\gamma$, and $f(\mu)=L\gamma/(\mu-(h-1))$. Family~A is the single value $h-1$ with multiplicity $Ld-r$; Family~B is $\mu^\lambda=(h-1)+\gamma\lambda$, one per distinct $\lambda$, with multiplicity $n_\lambda$. This is the shared-parameter spectrum of Remark~\ref{app_remark_shared-parameter-shc-1}.
\end{corollary}
\begin{proof}
For shared coefficients, $\Hdiag=(h-1)I_L$ and $M=(\gamma/L)\ones_L\ones_L^\top$. On $\ones_L^\perp$, $M=0$; on $\operatorname{span}\{\ones_L\}$ it acts as multiplication by $\gamma$. Combining this with the value eigenspaces proves the formula and multiplicities.
\end{proof}

\subsection{Stability region for fixed point $0$ of SHC-1}
\label{rev:sec:shc1-stability}
Theorem~\ref{rev:thm:spectrum} describes the whole spectrum of the Jacobian $J_{\mathrm{SHC1}}$ at $X=0$. In this section we use it to decide when the collapsed state is stable. Since $J_{\mathrm{SHC1}}$ has real spectrum, its largest eigenvalue is negative, zero, or positive. The origin is locally exponentially stable in the first case and unstable in the third. In the second case linearization alone is inconclusive, and the nonlinear analysis of Section~\ref{rev:sec:pitchfork} takes over. Our task is therefore to locate the eigenvalues of $J_{\mathrm{SHC1}}$ relative to the origin.

\paragraph{Notation.}
We keep the notation of Section~\ref{rv:sec:setup-SHC1-Jacobian}: $P_1,\dots,P_s$ are the distinct values among $h^{(1)},\dots,h^{(L)}$, $\mathcal G_g=\{i : h^{(i)}=P_g\}$ and $q_g=|\mathcal G_g|$. We assume $V\neq 0$, so that $\lambda_{\max}$ is defined, and we set
\[
  \Gamma_g := \sum_{j\in\mathcal G_g}\gamma^{(j)} > 0,
  \qquad\text{so that}\qquad
  f(\mu)=\sum_{g=1}^{s}\frac{\Gamma_g}{\mu-(P_g-1)} .
\]
The poles of $f$ are the numbers $P_g-1$. The origin $\mu=0$ is a pole exactly when $P_g=1$ for some $g$; otherwise
\[
  f(0)=\sum_{g=1}^{s}\frac{\Gamma_g}{1-P_g}=\sum_{i=1}^{L}\frac{\gamma^{(i)}}{1-h^{(i)}}.
  \]
Finally, let
\[
  n_+ := \#\{\,g : P_g>1\,\}
\]
denote the number of positive poles of $f$.

The argument is graphical. By Theorem~\ref{rev:thm:spectrum}, the secular eigenvalues attached to $\lambda\in\Lambda$ are the abscissae at which the graph of $f$ meets the horizontal line $y=L/\lambda$. Recall from the proof of Lemma~\ref{rev:lem:block} that $f$ is strictly decreasing on each of the $s+1$ intervals cut out by its poles. It decreases from $0^-$ to $-\infty$ on the leftmost interval, from $+\infty$ to $-\infty$ on every interior interval, and from $+\infty$ to $0^+$ on the rightmost one. The following lemma turns this picture into a count.

\begin{lemma}[Nonnegative secular roots]\label{rev:lem:root-count}
Assume that $P_g\neq 1$ for every $g$, and let $c\in\mathbb R\setminus\{0\}$.
Then:
\begin{enumerate}
  \item[(i)] $\mu=0$ solves $f(\mu)=c$ if and only if $f(0)=c$;
  \item[(ii)] the number of solutions of $f(\mu)=c$ in $(0,\infty)$ is
  \[
    N_+(c)=n_+-1+\mathbb{I}\{f(0)>c\}+\mathbb{I}\{c>0\};
  \]
  where $\mathbb{I}\{\cdot\}$ equals $1$ if the condition holds and $0$ otherwise;
  \item[(iii)] consequently, $f(\mu)=c$ has no solution in $[0,\infty)$ if and only if
  \begin{itemize}
    \item for $c<0$: either $n_+=0$, or $n_+=1$ and $f(0)<c$;
    \item for $c>0$: $n_+=0$ and $f(0)<c$.
  \end{itemize}
\end{enumerate}
\end{lemma}
 
\begin{proof}
Part~(i) is immediate, since $f$ is defined and continuous at $0$.
 
For (ii), suppose first that $n_+\ge 1$ and let $0<\pi_1<\dots<\pi_{n_+}$ be the positive poles. They split $(0,\infty)$ into
the open intervals
\[
  I_0=(0,\pi_1),\qquad I_j=(\pi_j,\pi_{j+1})\ (1\le j\le n_+-1),\qquad
  I_{n_+}=(\pi_{n_+},\infty).
\]
Because $f$ is strictly decreasing on each of them, the equation $f(\mu)=c$ has at most one solution in each, and it has one exactly when $c$ lies strictly between the two end values of $f$. On $I_0$ the function decreases from $f(0)$ to $-\infty$, so there is a solution if and only if $f(0)>c$. On each of the $n_+-1$ intervals $I_j$ it decreases from $+\infty$ to $-\infty$, so there is always exactly one solution. On $I_{n_+}$ it decreases from $+\infty$ to $0^+$, so there is a solution if and only if $c>0$. Adding up gives the formula.
 
If $n_+=0$, all poles are negative, hence every term $\Gamma_g/(1-P_g)$ is positive and $f(0)>0$. On $(0,\infty)$ the function decreases from $f(0)$ to $0^+$, so $f(\mu)=c$ has a solution there if and only if $0<c<f(0)$. For $c<0$ this never happens, while $\mathbb{I}\{f(0)>c\}=1$ and $\mathbb{I}\{c>0\}=0$; for $c>0$ it happens if and only if $f(0)>c$. In both
cases the count agrees with the formula for $n_+=0$.
 
Part~(iii) follows by requiring $N_+(c)=0$ and $f(0)\neq c$. For $c<0$ this reads $n_+ +\mathbb{I}\{f(0)>c\}=1$; when $n_+=0$ it holds automatically because $f(0)>0>c$, and when $n_+=1$ it holds if and only if $f(0)<c$. For $c>0$ it
reads $n_+ +\mathbb{I}\{f(0)>c\}=0$, that is, $n_+=0$ and $f(0)<c$.
\end{proof}

We can now state the stability region. Recall that Scenario~1 refers to $\lambda_{\max}<0$ and Scenario~2 to $\lambda_{\max}>0$.

\begin{theorem}[Stability region of the origin]\label{rev:thm:shc1-stability}
Let Assumption~\ref{rev:ass:31} hold, with the notation above.
\begin{enumerate}
  \item[(i)] \emph{Stability.} All eigenvalues of $J_{\mathrm{SHC1}}$ are negative if and only if the following two conditions hold.
  \begin{enumerate}
    \item[(S1)] (pole modes) $P_g<1$ for every $g$ with $q_g d>r$.
    \item[(S2)] (secular modes)
    \begin{itemize}
      \item Scenario~1: either (a) $P_g\le 1$ for all $g$; or (b) there is exactly one index $g_0$ with $P_{g_0}>1$, all other groups satisfy $P_g<1$, and $f(0)<L/\lambda_{\max}$.
      \item Scenario~2: $P_g<1$ for all $g$, and $f(0)<L/\lambda_{\max}$.
    \end{itemize}
  \end{enumerate}
  In this case the origin is locally exponentially stable. Moreover, in case (b) of Scenario~1 the exceptional group must satisfy $q_{g_0}d=r$; that is, $\mathcal G_{g_0}$ is a single token and $V^\top$ is invertible.
 
  \item[(ii)] \emph{Zero eigenvalues (not necessarily a stability boundary).} $J_{\mathrm{SHC1}}$ has the eigenvalue $0$ if and only if either $P_g=1$ for some $g$ with $q_g d>r$, or $P_g\ne 1$ for all $g$ and $f(0)=L/\lambda$ for some $\lambda\in\Lambda$.

\item[(iii)] \emph{Positive eigenvalues and the actual boundary.} Put
$D_\gamma=\diag(\gamma^{(1)},\ldots,\gamma^{(L)})$, $g=D_\gamma^{1/2}\ones_L$,
and $\widehat\lambda=\max\spec(V)$ (including zero if present). Then
\[
 a(J_{\mathrm{SHC1}}):=\max\spec J_{\mathrm{SHC1}}=\lambda_{\rm largest}\!\left(\Hdiag+\frac{\widehat\lambda}{L}gg^\top\right).
\]
If $a(J_{\mathrm{SHC1}})>0$, the origin is unstable even if $J_{\mathrm{SHC1}}$ also has zero eigenvalues.
The boundary of the Hurwitz region is $a(J_{\mathrm{SHC1}})=0$; this condition, rather than singularity alone, identifies the points where nonlinear analysis is needed. In particular, if neither (i) nor (ii) applies, the origin is unstable.
\end{enumerate}
\end{theorem}

\begin{proof}
By Theorem~\ref{rev:thm:spectrum}, the spectrum of $J_{\mathrm{SHC1}}$ is the union of the pole family (Family~A) and the secular family (Family~B), and it is real. We treat the two families separately and write $c_\lambda:=L/\lambda$ for
$\lambda\in\Lambda$.
 
\smallskip\noindent
\emph{Pole modes.} The number $P_g-1$ is an eigenvalue of $J_{\mathrm{SHC1}}$ exactly when $q_g d>r$. Hence Family~A lies in $(-\infty,0)$ if and only if (S1) holds.
 
\smallskip\noindent
\emph{Secular modes in Scenario~1.} Here every $\lambda\in\Lambda$ is negative, so every line $y=c_\lambda$ lies below the axis. Since $\lambda\mapsto L/\lambda$ is decreasing on $(-\infty,0)$, the lowest of these lines is $c_{\lambda_{\max}}=L/\lambda_{\max}$, i.e.\ $c_{\lambda_{\max}}\le c_\lambda$ for all $\lambda\in\Lambda$.
 
\emph{Sufficiency of (a).} If $P_g\le1$ for all $g$, every pole is nonpositive. Fix $\lambda\in\Lambda$. The solution on the leftmost interval
lies below the smallest pole, and the solution on each interior interval lies strictly below the right endpoint of that interval, which is at most the largest pole and hence at most $0$. On the rightmost interval $f>0>c_\lambda$, so there is no solution there. All $s$ secular roots are therefore negative.
 
\emph{Sufficiency of (b).} Now $0$ is not a pole and $n_+=1$. For every $\lambda\in\Lambda$ we have $f(0)<c_{\lambda_{\max}}\le c_\lambda<0$, so
Lemma~\ref{rev:lem:root-count}(iii) rules out solutions in $[0,\infty)$.
 
\emph{Necessity.} Assume all secular roots are negative. If two poles were positive, $f$ would take every real value on the interval between them, and the line $y=c_{\lambda_{\max}}$ would meet it at a positive abscissa. Hence $n_+\le 1$. If $n_+=0$ we are in case (a). If $n_+=1$, let $\pi>0$ be the positive pole. Were some other $P_g$ equal to $1$, the origin would be a pole and $f$ would sweep $(-\infty,+\infty)$ on $(0,\pi)$, again producing a positive root; so all other groups satisfy $P_g<1$. Then $0$ is not a pole, and Lemma~\ref{rev:lem:root-count}(iii) with $c=c_{\lambda_{\max}}$ gives $f(0)<L/\lambda_{\max}$, which is case (b).
 
\smallskip\noindent
\emph{Secular modes in Scenario~2.} Now $c_{\lambda_{\max}}>0$, and since $\lambda\mapsto L/\lambda$ is decreasing on $(0,\infty)$,
$c_{\lambda_{\max}}\le c_\lambda$ for every positive $\lambda\in\Lambda$.
 
\emph{Sufficiency.} If $P_g<1$ for all $g$, then $n_+=0$ and $0$ is not a pole. For positive $\lambda$ we have $f(0)<c_{\lambda_{\max}}\le c_\lambda$, and for negative $\lambda$ we have $c_\lambda<0$; in both cases Lemma~\ref{rev:lem:root-count}(iii) excludes roots in $[0,\infty)$.
 
\emph{Necessity.} If $P_g\ge 1$ for some $g$, the largest pole is nonnegative. On the rightmost interval $f$ decreases from $+\infty$ to $0^+$,
so it meets the positive line $y=c_{\lambda_{\max}}$ to the right of that pole, at a positive abscissa. Hence $P_g<1$ for all $g$, and
Lemma~\ref{rev:lem:root-count}(iii) with $c=c_{\lambda_{\max}}$ yields $f(0)<L/\lambda_{\max}$.
 
\smallskip\noindent
\emph{The exceptional group.} In case (b) of Scenario~1 we have $P_{g_0}>1$, so (S1) forces $q_{g_0}d\le r$. As $q_{g_0}\ge1$ and $r\le d$,
this is possible only if $q_{g_0}=1$ and $r=d$.
 
\smallskip\noindent
\emph{Parts (ii) and (iii).} Family~A contains $0$ exactly when $P_g=1$ for some $g$ with $q_g d>r$. A secular root is never a pole
(Lemma~\ref{rev:lem:block}), so Family~B can contain $0$ only if $0$ is not a pole, i.e.\ $P_g\neq1$ for all $g$; in that case, by
Lemma~\ref{rev:lem:root-count}(i), $0$ is a secular root for $\lambda$ if and only if $f(0)=L/\lambda$. This proves (ii). For (iii),
$D_\gamma^{-1/2}A_\lambda D_\gamma^{1/2} =\Hdiag+(\lambda/L)gg^\top$, a real symmetric matrix. Its largest eigenvalue is nondecreasing in $\lambda$ by the Rayleigh quotient, and the zero-value block is $\Hdiag$. Thus the largest full eigenvalue is the displayed one.
Adding the same $\varepsilon$ to all $h^{(i)}$ adds $\varepsilon I$ to $J_{\mathrm{SHC1}}$,
so every point with $a(J_{\mathrm{SHC1}})=0$ is approached from both sides of the Hurwitz
region. Points with $a(J_{\mathrm{SHC1}})>0$ are unstable by the indirect method.
 
The dynamical conclusions follow from Lyapunov's indirect method.
\end{proof}

In the setting when all $h^{(i)}$ are distinct and $V^\top$ is invertible, every group is a single token. (S1) is then empty, and Theorem~\ref{rev:thm:shc1-stability} takes the following explicit form in each scenario.

\begin{remark}[Interpretation]

Stability is governed by three ingredients: the carry-over coefficients $h^{(i)}$, the attention strengths $\gamma^{(i)}$, and the spectrum of
$V^\top$. Only the largest eigenvalue $\lambda_{\max}$ enters the secular condition, since the line $y=L/\lambda_{\max}$ is always the binding one. This is why the critical value in Figure~\ref{fig:shc1_bif_s2} is the same for one, two and four positive eigenvalues. When $\lambda_{\max}<0$, the value matrix is contractive and the model can afford one token with $h^{(i)}>1$, provided the weighted sum $f(0)$ stays below $L/\lambda_{\max}$. Raising that single coefficient is therefore a way out of collapse. When $\lambda_{\max}>0$ there is an amplifying direction, and stability requires every $h^{(i)}<1$ together with $f(0)<L/\lambda_{\max}$. Here lowering the carry-over coefficients is what prevents divergence. On the one-token parameter paths admitting a secular first crossing, the boundary is the hypersurface $f(0)=L/\lambda_{\max}$, which Section~\ref{rev:sec:pitchfork} crosses along a
one-parameter family.
\label{rev_rem_stability-interpretation}
\end{remark}

\subsection{Threshold and type of the crossing}
\label{rev:sec:pitchfork}

\paragraph{Setting.}
Throughout this subsection $h^{(1)}$ is the bifurcation parameter. All other parameters are fixed, and the remaining carry-over coefficients satisfy $h^{(i)}<1$ for $i\ge2$; ties among them are allowed. We write
\[
  S:=\sum_{i=2}^{L}\frac{\gamma^{(i)}}{1-h^{(i)}}>0,
  \qquad
  m:=\frac{L}{\lambda_{\max}}-S,
  \qquad
  F(h^{(1)}):=\frac{\gamma^{(1)}}{1-h^{(1)}}+S\quad(h^{(1)}\neq1),
\]
so that $F(h^{(1)})$ is the value $f(0)$ of Section~\ref{rev:sec:shc1-stability} along the parameter path. We denote by $n_{\max}$ the multiplicity of $\lambda_{\max}$ as an eigenvalue of $V^\top$.

\begin{lemma}[Critical value]\label{rev:lem:critical}
The function $F$ is strictly increasing on $(-\infty,1)$, with range $(S,\infty)$, and on $(1,\infty)$, with range $(-\infty,S)$. The equation $F(h^{(1)})=L/\lambda_{\max}$ has a solution if and only if $m\neq0$; the solution is then unique and equals
\begin{equation}\label{rev:eq:hstar}
  h_1^{*}=1-\frac{\gamma^{(1)}}{m}.
\end{equation}
In particular $h_1^*<1$ if $m>0$ and $h_1^*>1$ if $m<0$. In Scenario~1 one always has $m<0$, hence $h_1^*>1$; in Scenario~2 both signs of $m$ are possible.
\end{lemma}
 
\begin{proof}
The monotonicity and the ranges follow from $\gamma^{(1)}>0$. The equation $F(h^{(1)})=L/\lambda_{\max}$ is equivalent to $\gamma^{(1)}/(1-h^{(1)})=m$, which has no solution for $m=0$ and the unique solution \eqref{rev:eq:hstar} otherwise. In Scenario~1, $m$ is the sum of the negative number $L/\lambda_{\max}$ and the negative number $-S$.
\end{proof}

Recall from Theorem~\ref{rev:thm:spectrum} that the eigenvalues of $J_{\mathrm{SHC1}}$ are
of two kinds: the values $P_g-1$ (Family~A) and the roots of the secular equations $f(\mu)=L/\lambda$, $\lambda\in\Lambda$ (Family~B). As $h^{(1)}$ increases from a value at which the origin is exponentially stable, the Hurwitz region ends when some eigenvalue reaches $0$. The next proposition shows that this eigenvalue is either a secular root or the Family~A eigenvalue $h^{(1)}-1$, and says which one.
 
\begin{proposition}[First loss of exponential stability]\label{rev:prop:first-crossing}
Let Assumption~\ref{rev:ass:31} hold, and let $h^{(1)}$ increase from a value at which the origin is exponentially stable. The first loss of exponential stability happens in one of two ways.
\begin{enumerate}[label=(\roman*)]
  \item \emph{A secular root crosses $0$ first.} This happens if either $r=d$ in Scenario~1, or Scenario~2 with $m>0$ and any $r$. Before the crossing $h^{(1)}<h_1^*$, and the crossing happens at $h^{(1)}=h_1^*$. There, $\mu=0$ is a root of $f(\mu)=L/\lambda_{\max}$ and of no other secular equation, so it is an eigenvalue of $J_{\mathrm{SHC1}}$ of multiplicity $n_{\max}$.
  \item \emph{The eigenvalue $h^{(1)}-1$ crosses $0$ first.} This happens if $r<d$ in Scenario~1. Before the crossing $h^{(1)}<1$, and the crossing happens at $h^{(1)}=1$, with eigenspace $E_c:=\operatorname{span}\{e_1\}\otimes\ker V^\top$ of dimension $d-r$.
\end{enumerate}
In both cases all other eigenvalues of $J_{\mathrm{SHC1}}$ are negative at the crossing. In Scenario~2 with $m\le0$ the origin is unstable for every $h^{(1)}$, so no loss-of-stability crossing occurs (other eigenvalues may still cross zero).
\end{proposition}
 
\begin{proof}
Along the path only the group of token~$1$ changes, and $f(0)=F(h^{(1)})$.
 
\emph{Where the origin is stable.} We apply Theorem~\ref{rev:thm:shc1-stability}(i). Consider first (S1). Groups not
containing token~$1$ have value $<1$, and the group of token~$1$ has value $h^{(1)}$. If this group contains another token, then $h^{(1)}<1$; otherwise it is a singleton, and $q\,d>r$ holds exactly when $r<d$. Hence (S1) holds if and only if $r=d$ or $h^{(1)}<1$.
 
Consider next (S2). In Scenario~1, case (a) means $h^{(1)}\le1$, and case (b) means $h^{(1)}>1$ and $F(h^{(1)})<L/\lambda_{\max}$, that is, $1<h^{(1)}<h_1^*$ by Lemma~\ref{rev:lem:critical}; hence (S2) holds if and only if
$h^{(1)}<h_1^*$. In Scenario~2, (S2) requires $h^{(1)}<1$ and $F(h^{(1)})<L/\lambda_{\max}$. Since $F(h^{(1)})>S$ for $h^{(1)}<1$, this never holds when $m\le0$, that is, when $L/\lambda_{\max}\le S$. The origin is then unstable: for $h^{(1)}\ge1$ by the Scenario~2 necessity argument in Theorem~\ref{rev:thm:shc1-stability}, and for $h^{(1)}<1$ by
Lemma~\ref{rev:lem:root-count}(ii), which gives $N_+(L/\lambda_{\max})=1$. When $m>0$, (S2) holds if and only if $h^{(1)}<h_1^*$, and (S1) then holds automatically because $h_1^*<1$.
 
Combining the two conditions, the origin is exponentially stable exactly for $h^{(1)}<h_1^*$ in the cases of (i), and exactly for $h^{(1)}<1$ in case (ii), where $h_1^*>1$.
 
\emph{Which eigenvalue crosses.} At the right endpoint $J_{\mathrm{SHC1}}$ has the eigenvalue $0$, and Theorem~\ref{rev:thm:shc1-stability}(ii) tells us where it comes from. In case (i) we have $h_1^*\neq1$, so no group has value $1$, while $f(0)=L/\lambda_{\max}$. Thus $0$ is a root of $f(\mu)=L/\lambda_{\max}$, and of no other secular equation, since $f(0)\neq L/\lambda$ for $\lambda\neq\lambda_{\max}$; by Theorem~\ref{rev:thm:spectrum} it is an
eigenvalue of multiplicity $n_{\max}$. In case (ii), token~$1$ forms a singleton group with value $1$ and $d>r$, so $0$ is the Family~A eigenvalue $h^{(1)}-1$, with eigenspace $E_c$ of dimension $d-r$ (Theorem~\ref{rev:thm:spectrum}); it is not a secular root, because $\mu=0$ is then a pole of $f$.
 
Finally, the eigenvalues of $J_{\mathrm{SHC1}}$ depend continuously on $h^{(1)}$ and are negative before the crossing. So at the crossing they are all $\le0$, and all except the zero eigenvalues just identified are negative.
\end{proof}


Proposition~\ref{rev:prop:first-crossing} identifies where the origin first loses exponential stability and which directions become critical. To determine the local dynamics at this threshold, we must examine the full system along those directions: do nearby nonzero equilibria appear, and what is their stability? We treat the two crossings separately. We call case (i) a \emph{secular crossing} and case (ii) a \emph{null-space crossing}, since in case (ii) the critical eigenvectors are $e_1\otimes v$ with $v$ in the null space of $V^\top$. The two crossings have very different characters.

For the null-space crossing, the critical subspace is exactly invariant, and the attention contribution vanishes there. This allows us to determine the
restricted dynamics directly. For the secular crossing, we use a centre-manifold reduction to account for the nonlinear terms.

\begin{lemma}[Exact linearity on the kernel subspace] \label{rev:lem:kernel}
The subspace
\[
  \mathcal K:=\R^L\otimes\ker V^\top=\{X : X^{(\ell)}\in\ker V^\top\ \text{for all }\ell\}
\]
is invariant under the full system~\eqref{rev:eq:SHC1}. On $\mathcal K$ the dynamics are linear and decoupled,
\[
  \dot X^{(\ell)}=(h^{(\ell)}-1)X^{(\ell)},\qquad \ell=1,\dots,L,
\]
at every amplitude.
\end{lemma}
 
\begin{proof}
For $X\in\mathcal K$ the attention term at token $\ell$ is
\[
  \gamma^{(\ell)}\sum_{i=1}^{L}\sm\bigl(X^{(\ell)\top}WX^{(i)}\bigr)\,V^\top X^{(i)}=0,
\]
because the softmax weights are scalars and $V^\top X^{(i)}=0$. The remaining local term $(h^{(\ell)}-1)X^{(\ell)}$ preserves $\ker V^\top$.
\end{proof}

\begin{proposition}[Exact linear dynamics at the null-space crossing]\label{rev:prop:nullspace}
Assume Scenario~1 with $r<d$, and let 
\[
  E_c
  :=\{X:X^{(1)}\in\ker V^\top,\;
           X^{(\ell)}=0\text{ for }\ell=2,\dots,L\}
\]
be the critical subspace identified in Proposition~\ref{rev:prop:first-crossing}(ii). Then the following statements hold.
\begin{enumerate}[label=(\roman*)]
  \item For every $h^{(1)}$, $E_c$ is invariant under~\eqref{rev:eq:SHC1}, and the flow on it is $\dot\xi=(h^{(1)}-1)\xi$ with $\xi:=X^{(1)}\in\ker V^\top$. At $h^{(1)}=1$, $E_c$ is a centre manifold of the origin, and the reduced equation has vanishing coefficients at every nonlinear order.
  \item Near $(X,h^{(1)})=(0,1)$ the equilibria are exactly $X=0$ for $h^{(1)}\neq1$. At $h^{(1)}=1$, the equilibria
  in this neighbourhood are precisely the points of $E_c$.
  Thus there is a continuum of equilibria at the critical parameter, but no nearby nonzero equilibrium branch extending to either side of the crossing.
  \item At $h^{(1)}=1$ the origin is Lyapunov stable but not asymptotically stable. For $h^{(1)}>1$, every solution starting in $E_c\setminus\{0\}$ satisfies $X^{(1)}(t)=e^{(h^{(1)}-1)t}X^{(1)}(0)$ and its norm tends to infinity as $t\to\infty$.
\end{enumerate}
Thus, the origin loses stability through exactly linear dynamics on the critical invariant subspace, with no nonzero equilibrium branch extending to either side of the threshold.
\end{proposition}
 
\begin{proof}
We first identify the dynamics on the critical subspace, then
characterize the nearby equilibria and their stability.

(i) Since $E_c\subset\mathcal K$, Lemma~\ref{rev:lem:kernel} applies. The decoupled flow keeps $X^{(\ell)}=0$ for $\ell\ge2$ and acts on $X^{(1)}$ by $\dot\xi=(h^{(1)}-1)\xi$. At $h^{(1)}=1$, $E_c$ is an invariant manifold equal
to the centre eigenspace (Proposition~\ref{rev:prop:first-crossing}(ii)), hence a centre manifold.
 

(ii) Regard $h^{(1)}$ as an additional state variable satisfying $\dot h^{(1)}=0$. Near $(0,1)$, the set $E_c\times\R$ is an invariant manifold tangent to the centre subspace of this augmented system, and hence is a local centre manifold. Every sufficiently nearby equilibrium lies on this
manifold. Its equilibrium equation is exactly
\[
  (h^{(1)}-1)\xi=0.
\]
If $h^{(1)}\neq1$, this equation forces $\xi=0$, so $X=0$. If $h^{(1)}=1$, every $\xi\in\ker V^\top$ satisfies it. This gives the asserted local equilibrium set and rules out a nearby nonzero equilibrium branch for parameters on either side of the crossing.
 
(iii) At $h^{(1)}=1$ every solution of the reduced equation is constant, so the origin is Lyapunov stable within the centre manifold. All transverse eigenvalues have negative real part; the centre-manifold reduction principle therefore gives Lyapunov stability for the full system.
However, $r<d$ implies that $\ker V^\top$ contains nonzero vectors. There are consequently nonzero equilibria in $E_c$ arbitrarily close to the origin, and these equilibria do not converge to it. The origin is therefore not asymptotically stable. Finally, for $h^{(1)}>1$, solving the exact equation from (i) gives $X^{(1)}(t)=e^{(h^{(1)}-1)t}X^{(1)}(0)$.
Every nonzero initial condition in $E_c$ thus grows exponentially.
\end{proof} 

We now turn to the secular crossing. Unlike the null-space case, the critical eigenspace need not be invariant under the nonlinear system. We therefore construct a local centre manifold tangent to it and study the dynamics on this manifold. We first consider $d=1$, for which the critical eigenvalue is simple and the reduced equation is scalar. The sign symmetry forces this equation to be odd; computing its cubic coefficient then determines whether the crossing produces a supercritical
or subcritical pitchfork, provided that coefficient is nonzero. The extension to higher hidden dimension is discussed afterward.

\begin{theorem}[Pitchfork bifurcation of SHC-1] \label{rev:thm:pitchfork}
Let $d=1$, write $W=\omega$ for the scalar score coefficient, let $L\ge2$, and assume Assumption~\ref{rev:ass:31}(B), together with either Scenario~1 or Scenario~2 with $m>0$. Let $h_1^*$ be the critical value \eqref{rev:eq:hstar}, write $h^*_1:=h_1^*$ and $h^*_j:=h^{(j)}$ for $j\ge2$, and define
\begin{equation}\label{rev:eq:ustar}
  u^*_j:=\frac{\lambda_{\max}}{L}\,\frac{\gamma^{(j)}}{1-h^*_j},\qquad
  S_2:=\sum_{j=1}^{L}\frac{\gamma^{(j)}}{(1-h^*_j)^2},\qquad
  c_\eta:=\frac{\gamma^{(1)}}{S_2\,(1-h_1^*)^2}>0 .
\end{equation}
In Scenario~2 assume in addition $u^*\neq\ones_L/L$. Set
\begin{equation}\label{rev:eq:c3}
  c_3:=\frac{\lambda_{\max}\,\omega}{L}\,
  \Bigl(\|u^*\|^2-\frac1L\Bigr)\,
  \frac{1}{S_2}\sum_{j=1}^{L}\frac{(\gamma^{(j)})^2}{(1-h^*_j)^2}.
\end{equation}
Then $\operatorname{sign}c_3=\operatorname{sign}\lambda_{\max}$, and system~\eqref{rev:eq:SHC1} undergoes a pitchfork bifurcation at $h^{(1)}=h_1^*$. Write $\eta:=h^{(1)}-h_1^*$. For $|\eta|$ small and initial data sufficiently close to the origin:
\begin{enumerate}[label=(\roman*)]
  \item \emph{Stability switch.} The origin is locally exponentially stable for $\eta<0$ and unstable for $\eta>0$. At $\eta=0$, it is locally asymptotically stable, but not exponentially stable, in Scenario~1 and unstable in Scenario~2.
  
  \item \emph{Scenario~1 is supercritical ($c_3<0$).} For $\eta>0$,
  two stable equilibria $X^*_\pm=\theta^*_\pm u^*+O(|\theta^*|^3)$ emerge from the origin, with
  \[
    \theta^*_\pm=\pm\sqrt{c_\eta\,\eta/|c_3|}\,\bigl(1+o(1)\bigr).
  \]
  Every trajectory off the codimension-one local stable manifold of the origin converges to one of them. Trajectories on that manifold converge to the origin.
  
  \item \emph{Scenario~2 is subcritical ($c_3>0$).} For $\eta>0$ there is no stable equilibrium near the origin, and every trajectory off the local stable manifold of the origin leaves a fixed neighbourhood of it. For $\eta<0$ the origin is stable, but the width of its local attracting region in the reduced centre coordinate is $O(\sqrt{|\eta|})$ as $\eta\to0^-$, bounded by two unstable equilibria at distance $O(\sqrt{|\eta|})$. Their local stable manifolds
  separate the local attracting and exiting regions. This gives no assertion that the full global basin shrinks to the origin.
\end{enumerate}
\end{theorem}

\begin{proof}
We separate the critical (centre) and stable directions, construct a local centre manifold, and compute the scalar dynamics on it.

\emph{Linearization and nonlinear terms.}
Set $\eta:=h^{(1)}-h_1^*$ and let $A^*$ be the Jacobian at the critical parameter. The system can be written as
\[
  \dot X=A^*X+\eta e_1e_1^\top X+N(X),
\]
where $e_1$ is the first standard basis vector and
\[
  N_\ell(X)
  =\gamma^{(\ell)}\lambda_{\max}
   \sum_{i=1}^L
   \left[\sm_i(\omega X_\ell X_i)-\frac1L\right]X_i.
\]
Since $d=1$, $V=\lambda_{\max}$ here. The attention scores are unchanged under $X\mapsto-X$, so $N$ is odd. Expanding the softmax at zero gives
\[
  N_\ell(X)
  =\frac{\lambda_{\max}\omega}{L}\gamma^{(\ell)}X_\ell
   \left(\|X\|^2-L\bar X^2\right)+O(\|X\|^5),
  \qquad
  \bar X:=\frac1L\sum_iX_i.
\]
Thus the nonlinearity starts at cubic order, and $DN(X)=O(\|X\|^2)$.

\emph{Centre and stable coordinates.}
By Proposition~\ref{rev:prop:first-crossing}, $A^*$ has a simple zero eigenvalue and all its other eigenvalues are negative. Let $u^*$ and $w^*$ be right and left zero eigenvectors, normalized by $\mathbf1_L^\top u^*=1$ and $w^{*\top}u^*=1$. Solving the eigenvector equations yields
\[
  u_j^*=\frac{\lambda_{\max}\gamma^{(j)}}{L(1-h_j^*)},
  \qquad
  w_j^*=\frac{L}{\lambda_{\max}S_2(1-h_j^*)},
  \qquad
  S_2=\sum_j\frac{\gamma^{(j)}}{(1-h_j^*)^2}.
\]
The normalization of $u^*$ follows from the secular condition $\sum_j\gamma^{(j)}/(1-h_j^*)=L/\lambda_{\max}$.

Choose a matrix $P_s$ whose columns form a basis for the stable subspace, and define the stable coordinate map $Q_s$ by
\[
  \begin{pmatrix}w^{*\top}\\Q_s\end{pmatrix}
  =\begin{pmatrix}u^*&P_s\end{pmatrix}^{-1}.
\]
Writing $X=\theta u^*+P_s\zeta$, we have $\theta=w^{*\top}X$ and $\zeta=Q_sX$. With $B:=Q_sA^*P_s$, whose eigenvalues are negative, the transformed equations are
\[
\begin{aligned}
  \dot\theta
  &=c_\eta\eta\theta
    +\eta w_1^*(P_s\zeta)_1
    +w^{*\top}N(\theta u^*+P_s\zeta),\\
  \dot\zeta
  &=B\zeta
    +\eta Q_se_1\bigl(\theta u_1^*+(P_s\zeta)_1\bigr)
    +Q_sN(\theta u^*+P_s\zeta),
\end{aligned}
\]
where
\[
  c_\eta=w_1^*u_1^*
  =\frac{\gamma^{(1)}}{S_2(1-h_1^*)^2}>0.
\]
This is also the derivative of the critical eigenvalue with respect to $\eta$ at the crossing.

\emph{The invariant graph.}
Adjoin $\dot\eta=0$. The centre-manifold theorem gives a sufficiently smooth local invariant graph $\zeta=\Psi(\theta,\eta)$, with $\Psi(0,0)=0$ and $D\Psi(0,0)=0$. We choose it to respect the sign symmetry: $\Psi(-\theta,\eta)=-\Psi(\theta,\eta)$.

For clarity, if $F_c$ and $F_s$ denote the right-hand sides of the transformed centre and stable equations, invariance means
\[
  \partial_\theta\Psi(\theta,\eta)
  F_c(\theta,\Psi(\theta,\eta),\eta)
  =F_s(\theta,\Psi(\theta,\eta),\eta).
\]
There is no parameter-derivative term because $\dot\eta=0$. Although this equation can be used to compute the coefficients of $\Psi$, we only need its order of vanishing. Smoothness and oddness give $\Psi(\theta,\eta)=\partial_\theta\Psi(0,\eta)\theta +O(|\theta|^3)$, while tangency gives
$\partial_\theta\Psi(0,\eta)=O(|\eta|)$. Hence
\[
  \Psi(\theta,\eta)=O\!\left(|\theta|(|\eta|+\theta^2)\right).
\]

\emph{Dynamics on the centre manifold.}
Substitute $\zeta=\Psi(\theta,\eta)$ into the centre equation. The graph estimate implies
\[
  \eta w_1^*(P_s\Psi)_1
  =O\!\left(|\theta|(\eta^2+|\eta|\theta^2)\right).
\]
Since $DN(X)=O(\|X\|^2)$, it also implies
\[
  N(\theta u^*+P_s\Psi)-N(\theta u^*)
  =O\!\left(|\theta|^3(|\eta|+\theta^2)\right).
\]
Consequently, the graph correction does not affect the pure cubic coefficient. On $X=\theta u^*$, the normalization $\mathbf1_L^\top u^*=1$ gives
$\|X\|^2-L\bar X^2=\theta^2(\|u^*\|^2-1/L)$. Projecting the cubic expansion with $w^{*\top}$ therefore yields
\begin{equation} \label{rev:eq:nf}
  \dot\theta =c_\eta\eta\theta+c_3\theta^3+O\!\left(|\theta|(\eta^2+|\eta|\theta^2+\theta^4)\right),
\end{equation}
where
\[
  c_3
  =\frac{\lambda_{\max}\omega}{L}\left(\|u^*\|^2-\frac1L\right)\sum_jw_j^*\gamma^{(j)}u_j^*
  =\frac{\lambda_{\max}\omega}{L}\left(\|u^*\|^2-\frac1L\right)\frac1{S_2}\sum_j\frac{(\gamma^{(j)})^2}{(1-h_j^*)^2}.
\]

\emph{Sign of the cubic coefficient.}
Since $\sum_j u_j^*=1$,
\[
  \|u^*\|^2-\frac1L=\sum_j\left(u_j^*-\frac1L\right)^2.
\]
This factor vanishes exactly when $u^*=\mathbf1_L/L$, which is excluded in Scenario~2. In Scenario~1, such equality would imply $1-h_j^*=\lambda_{\max}\gamma^{(j)}<0$ for $j\ge2$, contrary to $h^{(j)}<1$. Thus this factor is positive in both cases. The remaining sum is positive, and $\omega>0$, so $c_3\neq0$ and
$\operatorname{sign}(c_3)=\operatorname{sign}(\lambda_{\max})$.

\emph{Bifurcation and stability.}
The reduced equation is odd in $\theta$, so it can be written as $\dot\theta=\theta G(\theta,\eta)$, where $G$ is smooth, even in $\theta$, and
\[
  G(\theta,\eta) =c_\eta\eta+c_3\theta^2+O(\eta^2+|\eta|\theta^2+\theta^4).
\]
Because $\partial_\eta G(0,0)=c_\eta>0$, the implicit function theorem expresses the nonzero-equilibrium condition as
\[
  \eta=-\frac{c_3}{c_\eta}\theta^2+O(\theta^4).
\]
It follows that two opposite branches exist on the side $\eta c_3<0$, with
\[
  \theta_\pm^* =\pm\sqrt{-\frac{c_\eta\eta}{c_3}}\,
    \bigl(1+O(|\eta|)\bigr).
\]
The derivative of the reduced vector field at these equilibria is $-2c_\eta\eta+O(\eta^2)$. They are therefore stable for $\eta>0$ and unstable for $\eta<0$. At the origin, the derivative is $c_\eta\eta+O(\eta^2)$, so the origin changes from stable to unstable as $\eta$ increases through zero. This gives a supercritical pitchfork in Scenario~1 and a subcritical pitchfork in Scenario~2.

At $\eta=0$, the reduced equation is $\dot\theta=c_3\theta^3+O(\theta^5)$. The origin is therefore asymptotically stable in Scenario~1 and unstable in Scenario~2.
Its zero linear eigenvalue rules out exponential stability in Scenario~1.

The transverse directions remain stable near the crossing, so centre-manifold reduction transfers these local conclusions to the full system. All sufficiently nearby equilibria lie on the invariant graph. Along the bifurcating branches, $\eta=O(\theta^2)$, and hence
\[
  X_\pm^*
  =\theta_\pm^*u^*+P_s\Psi(\theta_\pm^*,\eta)
  =\theta_\pm^*u^*+O(|\theta_\pm^*|^3).
\]
For $\eta>0$, the origin has one unstable direction and a codimension-one local stable manifold. In Scenario~1, nearby trajectories outside that manifold converge to one of the two stable equilibria. In Scenario~2, they leave a sufficiently small fixed neighbourhood of the origin. For $\eta<0$ in Scenario~2, the two unstable reduced equilibria bound the local attracting interval, whose width is $O(\sqrt{|\eta|})$; their stable manifolds provide the corresponding local boundaries in the full system. These statements concern local dynamics and make no claim about the global basin of attraction or divergence to infinite norm.
\end{proof}

\begin{corollary}[Token fate near the threshold]\label{rev:cor:fate}
Under the hypotheses of Theorem~\ref{rev:thm:pitchfork}, the single number $h_1^*$ determines the local behaviour near the collapsed state. Below it, all nearby representations converge to zero. Above it, apart from the measure-zero local stable manifold of the origin, they either converge to one of two nontrivial states (Scenario~1) or leave a neighbourhood of the origin (Scenario~2). This local result does not prove divergence to infinite norm.
\end{corollary}

\begin{remark}[Architectural interpretation]\label{app:remark:architectural-interpretation}
Within the stated heterogeneous SHC-1 parameter path, raising $h^{(1)}$ through $h_1^*>1$ in Scenario~1 creates two attracting nonzero equilibria; in Scenario~2, lowering it below $h_1^*<1$ restores local exponential stability. These statements concern the frozen ODE. They do not establish global collapse or divergence for residual attention, nor a performance ordering for trained Transformers. Proposition~\ref{app:proposition:non-hyperbolicity-of-residual-self-attention} only establishes non-hyperbolicity of residual attention at zero.
\end{remark}

\begin{remark}[Role of Assumption~\ref{rev:ass:31}(B)]\label{rev:rem:role-W}
The query--key matrix does not enter the linear analysis: at $X=0$ the attention weights are uniform, so $J_{\mathrm{SHC1}}$, the thresholds $h_1^*$ and $1$, and Propositions~\ref{rev:prop:first-crossing} and~\ref{rev:prop:nullspace} are independent of $W$. It enters only through the cubic coefficient, where $c_3$ carries the factor $\lambda_{\max}\omega$. Assumption~\ref{rev:ass:31}(B) fixes $\omega>0$ and thereby ties the direction of the bifurcation to the sign of $\lambda_{\max}$ alone. Without it, the same proof shows that the direction is decided by the sign of $\lambda_{\max}\omega$, so a negative $\omega$ would exchange the two cases.
\end{remark}

\begin{remark}[Summary]\label{rev:rem:summary}
With $h^{(1)}$ as the bifurcation parameter and $h^{(i)}<1$ fixed for $i\ge2$, the first crossing is:


\begin{center}
\small
\setlength{\tabcolsep}{4pt}
\renewcommand{\arraystretch}{1.35}

\begin{tabular}{@{}
  >{\raggedright\arraybackslash}p{0.18\linewidth}
  >{\raggedright\arraybackslash}p{0.07\linewidth}
  >{\raggedright\arraybackslash}p{0.14\linewidth}
  >{\raggedright\arraybackslash}p{0.23\linewidth}
  >{\raggedright\arraybackslash}p{\dimexpr0.38\linewidth-8\tabcolsep\relax}
@{}}
\toprule
Condition & Rank & Threshold & Critical space & Character \\
\midrule

$\lambda_{\max}<0$
& $r=d$
& $h_1^*>1$
& $u^*\otimes E_{\lambda_{\max}}$
& Supercritical pitchfork$^{\dagger}$ \\

$\lambda_{\max}<0$
& $r<d$
& $h^{(1)}=1$
& $e_1\otimes\ker V^\top$
& Exactly linear
  (Prop.~\ref{rev:prop:nullspace}) \\

$\lambda_{\max}>0$,\newline $m>0$
& Any
& $h_1^*<1$
& $u^*\otimes E_{\lambda_{\max}}$
& Subcritical pitchfork$^{\dagger}$ \\

$\lambda_{\max}>0$,\newline $m\le0$
& Any
& None
& ---
& Unstable for all $h^{(1)}$ \\

\bottomrule
\end{tabular}
\end{center}
{\small $^{\dagger}$Requires $W\succ0$, simple $\lambda_{\max}$, and $u^*\ne\ones_L/L$; see Theorem~\ref{rev:thm:pitchfork} and Proposition~\ref{app:proposition:pitchfork-for-arbitrary-hidden-dimension}. Repeated value eigenvalues and the uniform exception are discussed below.}
\end{remark}

\subsection{SHC-1 in general hidden dimension \texorpdfstring{$d$}{d}} \label{rem:d_general}



We now extend the scalar pitchfork result to vector-valued tokens. The essential requirement is that the full Jacobian have a simple zero eigenvalue at the secular crossing, with all remaining eigenvalues negative. Under this condition, the centre manifold at the crossing is still one-dimensional, even when $d>1$.
We first identify the critical space and then show that the scalar calculation applies on an invariant subspace of the full system.

Throughout this subsection, we consider a secular first crossing as in Proposition~\ref{rev:prop:first-crossing}(i). All starred coefficients are evaluated at $h^{(1)}=h_1^*$. Write
\[
  A_\lambda^*
  :=\operatorname{diag}(h_1^*-1,\ldots,h_L^*-1)
    +\frac{\lambda}{L}\gamma\mathbf1_L^\top,
  \qquad
  A^*:=A_{\lambda_{\max}}^*.
\]
We use the critical token vector $u^*$ and the normalization from the scalar analysis:
\[
  u_j^*=\frac{\lambda_{\max}\gamma^{(j)}}{L(1-h_j^*)},
  \qquad
  S_2=\sum_j\frac{\gamma^{(j)}}{(1-h_j^*)^2},
  \qquad
  w_j^*=\frac{L}{\lambda_{\max}S_2(1-h_j^*)}.
\]
Thus $A^*u^*=0$, $w^{*\top}A^*=0$, $\mathbf1_L^\top u^*=1$, and $w^{*\top}u^*=1$.

\begin{lemma}[Critical space at a secular first crossing]
\label{app:lemma:only-one-distinct-value-eigenvalue-is-critical}
At a secular first crossing, zero is a simple eigenvalue of $A^*$. The kernel of the full Jacobian is
\[
  \ker J_{\mathrm{SHC1}}
  =\{u^*\otimes v:v\in E_{\lambda_{\max}}\},
\]
and its dimension equals the multiplicity $n_{\max}$ of $\lambda_{\max}$ as an eigenvalue of $V^\top$. All remaining eigenvalues of $J_{\mathrm{SHC1}}$ are negative.
In particular, the full Jacobian has a simple zero eigenvalue if and only if $\lambda_{\max}$ is simple.
\end{lemma}

\begin{proof}
No pole equals zero at a secular first crossing. Hence $f(0)=L/\lambda$ can hold for only one distinct nonzero value eigenvalue, namely $\lambda_{\max}$. The determinant identity gives
\[
  \left.\frac{d}{d\mu}\det(\mu I-A^*)\right|_{\mu=0}
  =
  -\det(-H_{\mathrm{diag}}^*)
   \frac{\lambda_{\max}}{L}f'(0)\neq0,
\]
where $H_{\mathrm{diag}}^*=\operatorname{diag}(h_1^*-1,\ldots,h_L^*-1)$. Indeed, this diagonal matrix is invertible and $f'(0)=-S_2<0$. Thus zero is simple in $A^*$.

For each $v\in E_\lambda$, the Jacobian acts on token-feature products by $J_{\mathrm{SHC1}}(u\otimes v)=(A_\lambda^*u)\otimes v$. The spectral decomposition therefore gives the stated kernel, with one independent critical direction for each independent vector in $E_{\lambda_{\max}}$. Negativity of all remaining eigenvalues follows from Proposition~\ref{rev:prop:first-crossing}.
\end{proof}

The preceding lemma separates two notions of simplicity. A secular root may be simple in the token matrix $A^*$ while appearing several times in the full Jacobian because $\lambda_{\max}$ is repeated. Distinct carry-over coefficients $h^{(i)}$ do not remove this multiplicity. For $d=1$, however, the value matrix is scalar, so its nonzero eigenvalue is necessarily simple.

The next lemma connects the vector-valued system to the scalar problem. It concerns an entire subspace of token configurations, rather than only the critical line.

\begin{lemma}[Invariant value-eigendirection subspaces]
\label{app:lemma:invariant-value-eigendirection-subspaces}
Let $v\neq0$ satisfy $V^\top v=\lambda v$.
Then
\[
  \mathcal V_v
  :=\{X:X^{(\ell)}=s_\ell v,\ \ell=1,\ldots,L,
          \text{ for some }s\in\mathbb R^L\}
\]
is invariant under the full SHC-1 system. With $\omega:=v^\top Wv$, its restricted dynamics are
\[
  \dot s_\ell
  =(h^{(\ell)}-1)s_\ell
   +\gamma^{(\ell)}\lambda
    \sum_{i=1}^L\sm_i(\omega s_\ell s_i)s_i,
  \qquad \ell=1,\ldots,L.
\]
\end{lemma}

\begin{proof}
For $X^{(\ell)}=s_\ell v$, the attention scores are $X^{(\ell)\top}WX^{(i)}=\omega s_\ell s_i$. Every value vector is $V^\top X^{(i)}=\lambda s_i v$, so the attention contribution is parallel to $v$. The local term is also parallel to $v$. Thus the vector field preserves $\mathcal V_v$, and comparison of the coefficients of $v$ gives the stated scalar equations.
\end{proof}

We can now extend the pitchfork theorem. Simplicity of $\lambda_{\max}$ supplies a single critical feature direction, and the invariant subspace above allows the centre-manifold calculation to be carried out using scalar token amplitudes.

\begin{proposition}[Pitchfork for arbitrary hidden dimension]
\label{app:proposition:pitchfork-for-arbitrary-hidden-dimension}
Assume Assumption~\ref{rev:ass:31}, including $W=W^\top\succ0$, and let $L\ge2$. Vary $h^{(1)}$ while keeping $h^{(i)}<1$ fixed for $i\ge2$; these fixed coefficients need not be distinct. Suppose either:
\begin{enumerate}[label=(\roman*)]
  \item Scenario~1 holds and $r=d$; or
  \item Scenario~2 holds and $m>0$.
\end{enumerate}
Assume that $\lambda_{\max}$ is simple, with unit eigenvector $v^*$, and that $u^*\neq\mathbf1_L/L$. The latter condition is automatic in Scenario~1.

Then the system undergoes a pitchfork bifurcation at $h^{(1)}=h_1^*$. With $\eta:=h^{(1)}-h_1^*$, the equation on a local centre manifold is
\[
  \dot\theta
  =c_\eta\eta\theta+c_3\theta^3
   +O\!\left(
      |\theta|(\eta^2+|\eta|\theta^2+\theta^4)
     \right),
\]
where
\[
  c_\eta
  =\frac{\gamma^{(1)}}{S_2(1-h_1^*)^2}>0,
  \qquad
  c_3
  =\frac{\lambda_{\max}(v^{*\top}Wv^*)}{L}
   \left(\|u^*\|^2-\frac1L\right)
   \langle w^*,\gamma\odot u^*\rangle.
\]
Here $\odot$ denotes componentwise multiplication.

The local stability and bifurcation conclusions of Theorem~\ref{rev:thm:pitchfork} hold: the pitchfork is supercritical in Scenario~1 and subcritical in Scenario~2.
The two nonzero equilibrium branches satisfy
\[
  X_\pm^*
  =\theta_\pm^*(u^*\otimes v^*)
   +O(|\theta_\pm^*|^3),
  \qquad
  \theta_\pm^*
  =\pm\sqrt{-\frac{c_\eta\eta}{c_3}}\,
     \bigl(1+O(|\eta|)\bigr),
\]
on the side $\eta c_3<0$. Every token on these branches is exactly parallel to $v^*$.
\end{proposition}

\begin{proof}
By Lemma~\ref{app:lemma:only-one-distinct-value-eigenvalue-is-critical}, the full Jacobian has a simple zero eigenvalue with eigenvector $u^*\otimes v^*$, and all its other eigenvalues are negative. In Scenario~1, the full-rank assumption excludes an earlier null-space crossing. In Scenario~2, all $h_j^*<1$, so any
null-space modes remain stable at the secular threshold.

By Lemma~\ref{app:lemma:invariant-value-eigendirection-subspaces},
the subspace $\mathcal V_{v^*}$ is exactly invariant. Its dynamics are the scalar-token system with value coefficient $\lambda_{\max}$ and attention coefficient
$\omega=v^{*\top}Wv^*>0$. We may therefore apply the centre-manifold construction from Theorem~\ref{rev:thm:pitchfork} within this subspace.

After adjoining $\dot\eta=0$, the resulting manifold is invariant and tangent to the full centre subspace, consisting of the direction $u^*\otimes v^*$ and the parameter direction. It is consequently a centre manifold for the full system. The scalar calculation gives the displayed reduced equation and coefficients.

To determine the cubic sign, observe that
\[
  \langle w^*,\gamma\odot u^*\rangle
  =\frac1{S_2}
   \sum_j\frac{(\gamma^{(j)})^2}{(1-h_j^*)^2}>0,
  \qquad
  \|u^*\|^2-\frac1L
  =\sum_j\left(u_j^*-\frac1L\right)^2>0.
\]
Hence $c_3\neq0$ and $\operatorname{sign}(c_3)=\operatorname{sign}(\lambda_{\max})$. The scalar pitchfork classification applies, and the stable complement gives the same local stability conclusions in the full state space.

All sufficiently nearby equilibria lie on this centre manifold, which is contained in $\mathcal V_{v^*}$. Their tokens are therefore exactly parallel to $v^*$.
Finally, the centre-manifold correction is $O(|\theta|(|\eta|+\theta^2))$ and the equilibrium branches satisfy $\eta=O(\theta^2)$, giving the stated expansion for
$X_\pm^*$.
\end{proof}

The positive-definiteness assumption on $W$ fixes the sign of the effective scalar coefficient $v^{*\top}Wv^*$. If it is replaced by $v^{*\top}Wv^*\neq0$, the same reduction holds, but the pitchfork direction is determined by $\operatorname{sign}(\lambda_{\max}v^{*\top}Wv^*)$: a negative sign gives the supercritical case and a positive sign gives the subcritical case.

\begin{corollary}[The uniform critical profile]
\label{app:corollary:nondegeneracy-and-its-uniform-exception}
Retain the hypotheses of the preceding proposition except the condition $u^*\neq\mathbf1_L/L$. The cubic coefficient vanishes if and only if the critical token profile is uniform. Equivalently,
\[
  u^*=\frac{\mathbf1_L}{L}
  \quad\Longleftrightarrow\quad
  h_j^*=1-\lambda_{\max}\gamma^{(j)}
  \quad\text{for every }j.
\]
This case cannot occur in Scenario~1. When it occurs in Scenario~2, the full system has the exact line of equilibria
\[
  \{X:X^{(j)}=a v^*
       \text{ for every }j,\ a\in\mathbb R\}
\]
at the critical parameter. The restricted vector field vanishes identically on this line, so higher-order terms do not restore a nonzero reduced dynamics there.
\end{corollary}

\begin{proof}
All factors in $c_3$ except $\|u^*\|^2-1/L$ are nonzero, and this factor vanishes exactly when $u^*=\mathbf1_L/L$. Substituting the formula for $u_j^*$ gives the stated conditions on $h_j^*$. In Scenario~1, these conditions would imply $h_j^*>1$ for $j\ge2$, contrary to the hypotheses.

For a uniform state $X^{(j)}=a v^*$, all attention scores in each row are equal, so the attention weights are uniform. The vector field at token $j$ is therefore
\[
  \dot X^{(j)}
  =\bigl(h_j^*-1+\lambda_{\max}\gamma^{(j)}\bigr)a v^*
  =0.
\]
This identity holds for every $a$, proving the final claim.
\end{proof}

\begin{remark}[Repeated leading value eigenvalues]
\label{app:remark:repeated-leading-eigenvalues}
If $\lambda_{\max}$ has multiplicity $q>1$, the secular threshold is still covered by the preceding spectral analysis, but the critical space has dimension $q$. The centre-manifold equation is then a system of $q$ equations, so the scalar pitchfork classification does not apply to the full system.

Each fixed value eigendirection still defines an invariant scalar-token subsystem. However, a scalar calculation within one such subsystem does not determine stability with respect to the other critical directions. Our pitchfork classification is therefore restricted to simple $\lambda_{\max}$, which is automatic for $d=1$. A full nonlinear classification of repeated leading eigenvalues is left for future work.
\end{remark}

\section{SHC-2: Spectrum and exponential stability}\label{sec:AppVF3}

\subsection{Setting and notation}
The 2-stream system (from \eqref{eq:vf3} with $N=2$ and shared parameters) reads
\begin{align}
\dot X_1^{(\ell)} &= (h_{11}-1)X_1^{(\ell)}+h_{12}X_2^{(\ell)}+\beta_1V^{\top}\sum_{k}\sm\bigl(\tilde X^{(\ell)\top}W\tilde X^{(k)}\bigr)\tilde X^{(k)},\label{rev:eq:SHC2a}\\
\dot X_2^{(\ell)} &= h_{21}X_1^{(\ell)}+(h_{22}-1)X_2^{(\ell)}+\beta_2V^{\top}\sum_{k}\sm\bigl(\tilde X^{(\ell)\top}W\tilde X^{(k)}\bigr)\tilde X^{(k)},\label{rev:eq:SHC2b}
\end{align}
where $\tilde X^{(\ell)}=\alpha_1X_1^{(\ell)}+\alpha_2X_2^{(\ell)}$,
$\alpha=(\alpha_1,\alpha_2)^\top$, $b=(\beta_1,\beta_2)^\top$, and
$H=\bigl[\begin{smallmatrix}h_{11}-1&h_{12}\\h_{21}&h_{22}-1\end{smallmatrix}\bigr]$.
The matrix $H$ is the continuous-depth generator, including the diagonal
shifts, and $H,\alpha,b$ are shared across token positions.
We assume the standing symmetry and positivity conditions on $V,\alpha,b$;
positive definiteness of $W$ is not needed for the linear results.

Write $X^{(\ell)}=(X_1^{(\ell)},X_2^{(\ell)})\in\mathbb R^{2d}$ for the
two streams at token $\ell$. Define the uniform and contrast subspaces by
\[
U=\{X:X^{(\ell)}=X^{(1)}\text{ for every }\ell\},
\qquad
U^\perp=\{X:\textstyle\sum_\ell X^{(\ell)}=0\}.
\]
Every state splits uniquely into its token mean and its zero-sum contrasts,
so $\mathbb R^{2dL}=U\oplus U^\perp$, with $\dim U=2d$.
Uniformity refers to equality across tokens, not equality between streams.

We follow the same sequence as for SHC-1: identify the critical linear modes, locate the stability boundary, and then study the full system in the critical directions.

\subsection{Jacobian at the collapsed state}
\begin{lemma}[Linearisation of the attention term]\label{lem:linearization}
The origin $X=0$ is a fixed point of \eqref{rev:eq:SHC2a}--\eqref{rev:eq:SHC2b}. The partial derivative of the nonlinear attention term $F_i^{(l)}(X)=\beta_iV^{\top}\sum_{k=1}^{L}\sm\bigl(\tilde X^{(l)\top}W\tilde X^{(k)}\bigr)\tilde X^{(k)}$ with respect to $X_j^{(k)}$, evaluated at $X=0$, is
\[
\frac{\partial F_i^{(l)}}{\partial X_j^{(k)}}\bigg|_{X=0}=\frac{\beta_i}{L}\,\alpha_j\,V^{\top},\qquad i,j=1,2,\quad k=1,\dots,L .
\]
\end{lemma}

\begin{proof}
At $X=0$ every attention input $\tilde X^{(k)}=0$, so every logit $\tilde X^{(l)\top}W\tilde X^{(k)}=0$ and $\sm(0)=\tfrac1L\ones$, giving $F_i^{(l)}(0)=0$; hence $X=0$ is a fixed point. For the Jacobian, each logit is $O(\|X\|^{2})$, so to first order
\[
\begin{aligned}
F_i^{(l)}(X)&=\frac{\beta_i}{L}V^{\top}\sum_{k=1}^{L}\tilde X^{(k)}+O(\|X\|^{3})\\
&=\frac{\beta_i}{L}V^{\top}\sum_{k=1}^{L}\bigl(\alpha_1X_1^{(k)}+\alpha_2X_2^{(k)}\bigr)+O(\|X\|^{3}).
\end{aligned}
\]
Differentiating with respect to $X_j^{(k)}$ at $X=0$ gives the stated formula.
\end{proof}

\begin{lemma}[Jacobian structure for the 2-stream system]\label{prop:jac_vf3}
The Jacobian of \eqref{rev:eq:SHC2a}--\eqref{rev:eq:SHC2b} at $X=0$ is $J_{\mathrm{SHC2}}=J_{\mathrm{loc}}+J_{\mathrm{attn}}$, where $J_{\mathrm{loc}}=\diag(H\otimes I_d,\dots,H\otimes I_d)$ ($L$ identical blocks) and every $(l,k)$-th $2d\times2d$ block of $J_{\mathrm{attn}}$ equals $\frac1L\,b\alpha^{\top}\otimes V^{\top}$. Equivalently,
\[
J_{\mathrm{SHC2}}=I_L\otimes H\otimes I_d
+\frac{\mathbf1_L\mathbf1_L^\top}{L}\otimes b\alpha^\top\otimes V^\top.
\]
\end{lemma}

\begin{proof}
The local linear terms contribute $H\otimes I_d$ in each diagonal block. By Lemma~\ref{lem:linearization}, the derivative of $F_i^{(l)}$ with respect to $(X_1^{(k)},X_2^{(k)})$ is $\frac1L(\beta_i\alpha_1,\beta_i\alpha_2)\otimes V^{\top}$, which is the $i$-th row of $\frac1L b\alpha^{\top}\otimes V^{\top}$. Since $b$ and $\alpha$ are independent of both $l$ and $k$, every block of $J_{\mathrm{attn}}$ is identical.
\end{proof}

\begin{proposition}[Uniform and contrast decomposition]
\label{app:proposition:invariant-uniform-contrast-splitting}
The Jacobian preserves $U$ and $U^\perp$. Identifying a uniform state
with its common token vector gives
\[
J_{\mathrm{SHC2}}|_U=H\otimes I_d+b\alpha^\top\otimes V^\top,
\qquad
J_{\mathrm{SHC2}}|_{U^\perp}=I_{L-1}\otimes H\otimes I_d,
\]
where the second formula uses an orthonormal basis of the zero-sum token
space. Along a value eigendirection with eigenvalue $\lambda$, the
uniform stream matrix is $H+\lambda b\alpha^\top$.
\end{proposition}

\begin{proof}
The token-averaging matrix $\mathbf1_L\mathbf1_L^\top/L$ is the identity
on constant token vectors and zero on zero-sum token vectors. Applying
the Jacobian formula to these two subspaces gives the restrictions.
For $V^\top v=\lambda v$, the uniform restriction sends $s\otimes v$
to $[(H+\lambda b\alpha^\top)s]\otimes v$, proving the last assertion.
\end{proof}

This is a decomposition of the linearized system. The full nonlinear
flow also preserves $U$, as we prove below, but it need not preserve
$U^\perp$ for general $L$.

\begin{theorem}[Eigenvalues of $J_{\mathrm{SHC2}}$]
\label{app:theorem:eigenvalues-of-j-for-shc-2}
The spectrum consists of the spectrum of $H$ repeated $Ld-r$ times
and, for each nonzero value eigenvalue $\lambda_k$ listed with multiplicity,
the two roots of
\begin{equation}\label{rev:eq:quadratic}
\mu^2+B_k\mu+C_k=0,
\end{equation}
where
\[
B_k=-\tr(H)-\lambda_k\alpha^\top b,
\qquad C_k=\det(H)+\lambda_kC_0(H),
\]
and
\[
\begin{aligned}
C_0(H)&=\alpha^\top\adj(H)b\\
&=\beta_1\alpha_1(h_{22}-1)+\beta_2\alpha_2(h_{11}-1)
-\beta_2\alpha_1h_{12}-\beta_1\alpha_2h_{21}.
\end{aligned}
\]
All multiplicities are algebraic and add when roots from different
blocks coincide. No diagonalizability assumption on $H$ is required.
\end{theorem}
\begin{proof}
The contrast subspace contributes $(L-1)d$ copies of $H$.
The uniform value-kernel directions contribute another $d-r$ copies,
while each nonzero value eigendirection contributes
$H+\lambda_kb\alpha^\top$. This accounts for
$2(L-1)d+2(d-r)+2r=2Ld$ eigenvalues.

The trace of the latter block is $\tr(H)+\lambda_k\alpha^\top b$.
The rank-one determinant identity gives
\[
\det(H+\lambda_kb\alpha^\top)
=\det(H)+\lambda_k\alpha^\top\adj(H)b.
\]
Its characteristic polynomial is therefore \eqref{rev:eq:quadratic}.
Equivalently, for $\mu\notin\spec H$, the determinant lemma gives
\begin{equation}\label{rev:eq:res}
\alpha^\top(\mu I_2-H)^{-1}b=\frac1{\lambda_k}.
\end{equation}
The polynomial formula remains valid at eigenvalues of $H$, so no
roots are lost when the blocks have coincident eigenvalues.
\end{proof}

\subsection{Stability region}
Having identified all linear modes, we require each block to be stable. This determines exponential stability; behaviour on the boundary requires the nonlinear analysis in the next section.

\begin{theorem}[Exponential stability of the origin]
\label{app:theorem:stability-of-the-origin-for-shc-2}
For $L\ge2$, the origin is locally exponentially stable if and only if
\[
\tr(H)<0,\qquad\det(H)>0,\qquad B_k>0,\qquad C_k>0
\quad\text{for all }k.
\]
\end{theorem}
\begin{proof}
A real quadratic $\mu^2+b\mu+c$ has both roots in the open left
half-plane exactly when $b,c>0$. Apply this to the characteristic
polynomial of $H$ and to \eqref{rev:eq:quadratic}.
The Jacobian is therefore Hurwitz exactly under the stated conditions,
which are equivalent to local exponential stability for this smooth system.
\end{proof}



\begin{corollary}[Binding constraints]\label{app:corollary:binding-constraints}
For $V\ne0$, write $S:=\alpha^\top b>0$, $B:=-\lambda_{\max}S$, and
\[
\begin{gathered}
D_1:=\max\bigl(0,\,-\lambda_{\min}C_0(H)\bigr),\\
D_2:=\max\bigl(0,\,-\lambda_{\max}C_0(H),\,-\lambda_{\min}C_0(H)\bigr).
\end{gathered}
\]
In Scenario~1, exponential stability is equivalent to
$\tr(H)<0$ and $\det(H)>D_1$.
In Scenario~2, it is equivalent to $\tr(H)<B$ and $\det(H)>D_2$.
\end{corollary}

\begin{proof}
By Theorem~\ref{app:theorem:stability-of-the-origin-for-shc-2}, local exponential stability is equivalent to: (a) $\tr(H)<0$ and $\det(H)>0$; and (b) $B_k>0$ and $C_k>0$ for every $k=1,\dots,r$. We reduce (a)--(b) to the stated scalar inequalities in each scenario.

\smallskip
\noindent\textbf{Scenario 1} ($\lambda_{\max}<0$, so all $\lambda_k<0$).

\emph{Condition on $B_k$.} $B_k=-\tr(H)-\lambda_k(\beta_1\alpha_1+\beta_2\alpha_2)$. Since $\lambda_k<0$ and $S=\beta_1\alpha_1+\beta_2\alpha_2>0$, we have $-\lambda_kS>0$ for every $k$, hence $B_k>-\tr(H)$. Given condition (a) ($\tr(H)<0$), $B_k>0$ holds automatically for every $k$; conversely, condition (a) is required in its own right by the $H$-modes. So no constraint beyond $\tr(H)<0$ arises.

\emph{Condition on $C_k$.} $C_k=\det(H)+\lambda_kC_0(H)$; we need $C_k>0$ for every $k$.
\emph{Case $C_0(H)\le0$:} then $\lambda_kC_0(H)\ge0$ for every $\lambda_k<0$, so $C_k\ge\det(H)$, and $C_k>0$ for all $k$ whenever $\det(H)>0$ --- already required by (a). Here the constraint imposes nothing beyond $\det(H)>0=\max(0,-\lambda_{\min}C_0(H))$.
\emph{Case $C_0(H)>0$:} then $\lambda_kC_0(H)<0$ for every $k$, and the binding constraint is at $\lambda_{\min}$ (the most negative eigenvalue), since $\lambda_{\min}C_0(H)$ is the most negative contribution:
\[
C_k\ge\det(H)+\lambda_{\min}C_0(H)\quad\text{for all }k,
\]
with equality at $k=\argmin_k\lambda_k$. Hence $C_k>0$ for all $k$ iff $\det(H)>-\lambda_{\min}C_0(H)$.
Combining both cases with $\det H>0$: $C_k>0$ for all $k$ iff $\det(H)>\max\bigl(0,-\lambda_{\min}C_0(H)\bigr)=D_1$.

\emph{Conclusion.} Conditions (a)--(b) reduce to $\tr(H)<0$ (which ensures $B_k>0$ for all $k$ and, with $\det(H)>0$, the stability of the $H$-modes) and $\det(H)>D_1$ (which ensures $C_k>0$ for all $k$ and implies $\det(H)>0$). These are necessary and sufficient.

\smallskip
\noindent\textbf{Scenario 2} ($\lambda_{\max}>0$, remaining $\lambda_k$ of either sign).

\emph{Condition on $B_k$.} Since $S>0$, the term $-\lambda_kS$ is decreasing in $\lambda_k$, so $\min_kB_k$ is attained at $\lambda_k=\lambda_{\max}$:
\[
\min_kB_k=-\tr(H)-\lambda_{\max}S=-\tr(H)+B,
\]
recalling $B=-\lambda_{\max}S<0$. Hence $B_k>0$ for all $k$ iff $-\tr(H)+B>0$, i.e.\ $\tr(H)<B$.

\emph{Condition on $C_k$.} The minimum of $C_k=\det(H)+\lambda_kC_0(H)$ over $k$ depends on the sign of $C_0(H)$.
\emph{Case $C_0(H)>0$:} $C_k$ is decreasing in $-\lambda_k$, i.e.\ the binding constraint is at $\lambda_{\min}$ (most negative): $C_k>0$ for all $k$ iff $\det(H)>-\lambda_{\min}C_0(H)$.
\emph{Case $C_0(H)<0$:} $C_k$ is increasing in $-\lambda_k$; the binding constraint is at $\lambda_{\max}$ (largest, positive): $C_k>0$ for all $k$ iff $\det(H)>-\lambda_{\max}C_0(H)$.
\emph{Case $C_0(H)=0$:} $C_k=\det(H)>0$ for all $k$, already required by (a).
Combining with $\det H>0$: $C_k>0$ for all $k$ iff $\det(H)>\max\bigl(0,-\lambda_{\max}C_0(H),-\lambda_{\min}C_0(H)\bigr)=D_2$; the $0$ in the maximum accounts for (a).

\emph{Condition (a) is implied.} Since $\lambda_{\max}>0$ and $S>0$, $B=-\lambda_{\max}S<0$, so $\tr(H)<B<0$; and $D_2\ge0$, so $\det(H)>D_2\ge0$. Hence (a) is automatic, and conditions (a)--(b) reduce to $\tr(H)<B$ and $\det(H)>D_2$.
\end{proof}

These thresholds depend on $H$ through $C_0(H)$. They must therefore be recomputed when $H$ varies, rather than treated as fixed levels in an unrestricted trace--determinant plane. When $V=0$, attention vanishes and exponential stability is determined by $H$ alone.

\section{SHC-2: nonlinear structure and crossings}
The spectral conditions locate the loss of exponential stability, but do
not determine whether nonzero equilibria or periodic solutions appear.
As in SHC-1, we must examine the full vector field in the critical
directions. We first identify an exact invariant subspace on which the
dynamics are linear. We then compute the cubic terms for contrast modes
and prove bifurcation results when the critical dynamics have one real
amplitude or one oscillatory pair.
\subsection{The nonlinearity vanishes when attention-input contrast vanishes}
Define the mean attention input and the token contrast
\[
\bar{\tilde X}:=\frac1L\sum_{j}\tilde X^{(j)},\qquad
\delta^{(\ell)}:=\tilde X^{(\ell)}-\bar{\tilde X},
\]
and write $p_{\ell k}:=\sm_k\bigl(\tilde X^{(\ell)\top}W\tilde X^{(k)}\bigr)$ for the attention weights (so $\sum_kp_{\ell k}=1$). The following identity shows why uniform
critical modes differ from contrast modes.

\begin{lemma}[Exact decomposition and contrast dependence]\label{app:lemma:exact-decomposition-and-contrast-dependence}
The system \eqref{rev:eq:SHC2a}--\eqref{rev:eq:SHC2b} can be written \emph{exactly} as
\[
\dot X^{(\ell)}=(J_{\mathrm{SHC2}}X)^{(\ell)}+N^{(\ell)},\qquad
N^{(\ell)}=b\otimes\Bigl(V^{\top}\sum_{k}\bigl(p_{\ell k}-\tfrac1L\bigr)\delta^{(k)}\Bigr),
\]
with
\[
p_{\ell k}-\frac1L=\frac1L\,\tilde X^{(\ell)\top}W\delta^{(k)}+\text{h.o.t.},\qquad
N=O\bigl(|X|\,|\delta|^{2}\bigr)\ \text{locally}.
\]
The weights still depend on the query $\tilde X^{(\ell)}$, and hence generally on the mean as well as the contrasts. In particular $N\equiv0$ on the token-uniform subspace $U$, \emph{exactly and at every amplitude}. Only row-stochasticity $\sum_kp_{\ell k}=1$ is used for the linearity on $U$, so this conclusion survives positional bias and causal masking (the invariant splitting of Proposition~\ref{app:proposition:invariant-uniform-contrast-splitting} does not).
\end{lemma}

\begin{proof}
Row-stochasticity and $\sum_k\delta^{(k)}=0$ give the decomposition: writing $\tilde X^{(k)}=\bar{\tilde X}+\delta^{(k)}$,
\[
\sum_kp_{\ell k}\tilde X^{(k)}=\bar{\tilde X}+\sum_kp_{\ell k}\delta^{(k)}
=\underbrace{\frac1L\sum_k\tilde X^{(k)}}_{\text{attention part of }J_{\mathrm{SHC2}}X}+\sum_k\bigl(p_{\ell k}-\tfrac1L\bigr)\delta^{(k)},
\]
where the term $b\otimes(V^{\top}\bar{\tilde X})$ is exactly the attention part of $(J_{\mathrm{SHC2}}X)^{(\ell)}$ (Lemma~\ref{prop:jac_vf3}). For the estimate, recentre using the translation invariance of the softmax: $p_{\ell k}=\sm_k(z_{\ell k})$ with $z_{\ell k}=\tilde X^{(\ell)\top}W\delta^{(k)}$ (subtracting the $k$-independent quantity $\tilde X^{(\ell)\top}W\bar{\tilde X}$ from every logit leaves the softmax unchanged); a Taylor expansion in $z$ gives $p_{\ell k}-\tfrac1L=\tfrac1Lz_{\ell k}+O(|z|^{2})$. Since $z=O(|X||\delta|)$ and $N$ carries one further factor of $\delta$, $N=O(|X||\delta|^{2})$: both factors vanish with $\delta$, hence $N\equiv0$ on $U$ exactly.

For the linear invariance caveat, when $V\ne0$: $U^{\perp}$ is preserved by the Jacobian if and only if the zero-state weight matrix $P_0$ is doubly stochastic, $\ones^{\top}P_0=\ones^{\top}$ (for $V=0$ invariance holds for every $P_0$); it fails for the causal mask (column sums $\sum_{\ell\ge k}1/\ell\neq1$ for $L>1$) and for a key-only bias $P_0=\ones\pi^{\top}$ exactly when $\pi$ is nonuniform. These are statements about the Jacobian: for $L>2$, $U^\perp$ is generally not invariant under the full nonlinear flow even for unmasked attention.
\end{proof}

The nonlinearity is therefore controlled by differences between attention
inputs, although the weights also depend on their mean through the query.
The exact linearity on $U$ uses only that the weights in each row sum
to one. It survives row-normalized positional bias or causal masking,
but the spectral decomposition above need not survive those changes:
the zero-state attention matrix is then generally not uniform.

\subsection{Exactly linear dynamics on uniform critical spaces}
\label{appx:struc-degen}\label{rem:degen_d_general}
Suppose all critical directions are uniform. The preceding lemma then
allows us to construct a centre manifold directly, without solving for
a nonlinear graph over the critical eigenspace.

\begin{lemma}[An exactly linear centre manifold]\label{lem:degeneracy}
Suppose the entire centre spectral subspace $E^c$ of
$J_{\mathrm{SHC2}}$ is contained in $U$, with all complementary modes
hyperbolic. Then $E^c$ is an invariant centre manifold at criticality.
For a smooth parameter path $\varepsilon$ with a spectral gap, it
continues to an invariant subspace $E^c(\varepsilon)\subset U$ with
exactly linear restricted dynamics
\[
\dot z=A_c(\varepsilon)z.
\]
Here $A_c(\varepsilon)$ represents the restriction to the continued
critical subspace. At a static boundary with semisimple zero
eigenvalues, every point of $E^c$ is an equilibrium. If the critical
spectrum consists only of a semisimple pair $\pm i\Omega$, possibly
repeated, every nonzero orbit in $E^c$ is periodic with period
$2\pi/\Omega$. These orbits form a continuum, not isolated limit cycles.
\end{lemma}
\begin{proof}
On $U$, the vector field is exactly the linear map
$H\otimes I_d+b\alpha^\top\otimes V^\top$.
Its critical spectral subspace is therefore invariant for the full
system and tangent to the centre subspace, so it is a centre manifold.
A spectral gap allows a smooth continuation of this invariant subspace
along the parameter path. After adjoining $\dot\varepsilon=0$, the
resulting family is an invariant manifold tangent to the augmented
centre subspace. Its fibre dynamics are the displayed linear equation.

At a semisimple zero eigenvalue, the critical restriction is zero.
At a semisimple imaginary pair with common frequency $\Omega$, the
restriction is a direct sum of rotation blocks of that frequency.
These give the asserted equilibria and periodic orbits.
\end{proof}

This lemma constructs an exact reduction in linear coordinates on the
invariant subspace. There is consequently no nonlinear amplitude term
to select an isolated branch there. Its hypothesis is essential:
uniform critical directions alone do not suffice if contrast directions
are critical at the same parameter.

\subsection{Contrast dynamics and simple bifurcations}
We next consider critical modes involving differences between tokens.
The attention nonlinearity need not vanish on these modes. We first
count the critical directions and compute their cubic terms; a scalar
classification will then be possible in the simple cases identified below.

\begin{proposition}[Scenario-1 oscillatory critical space]
\label{rem:scenario1_open}
In Scenario~1, at $\tr H=0$ and $\det H>D_1$, the critical eigenvalues
are $\pm i\sqrt{\det H}$, each with algebraic multiplicity $Ld-r$.
The real centre space is
\[
E^c=U^\perp\oplus
\bigl(\operatorname{span}\{\mathbf1_L\}\otimes\mathbb R^2
\otimes\ker V^\top\bigr).
\]
%
All complementary eigenvalues have negative real parts. In particular,
for full-rank $V$, $E^c=U^\perp$ and each imaginary eigenvalue has
multiplicity $(L-1)d$. Along a smooth path,
$({\rm Re}\,\mu)'=(\tr H)'/2$ for these eigenvalues at the boundary.
\end{proposition}
\begin{proof}
Every contrast block and every uniform value-kernel block is a copy
of $H$. At zero trace and positive determinant, its eigenvalues are
$\pm i\sqrt{\det H}$. There are $(L-1)d+(d-r)=Ld-r$ such copies.
For each nonzero $\lambda_k<0$, the uniform block has negative trace
$\lambda_kS$ and positive determinant by $\det H>D_1$, so it is stable.
Near the boundary, the real part of the eigenvalues of $H$ equals
$\tr H/2$, giving the derivative formula.
\end{proof}

Unlike in the scalar SHC-1 theorem, the critical space can be large even
when the value eigenvalues are simple. To see what the nonlinearity does,
we evaluate it on a token contrast, a stream vector, and a value
eigendirection. This gives a cubic term in the centre equation, but not
yet a classification of a multidimensional crossing.

\begin{proposition}[The contrast cubic and its projection]
\label{app:proposition:the-contrast-cubic-and-its-projection}
Let $u\ne0$ satisfy $\mathbf1_L^\top u=0$, let $s\in\mathbb R^2$,
and let $V^\top v=\lambda v$ with $\|v\|=1$.
Then
\[
N(\theta u\otimes s\otimes v)
=\frac{\lambda(v^\top Wv)\|u\|^2(\alpha^\top s)^3}{L}
\theta^3(u\otimes b\otimes v)+O(\theta^5).
\]
The cubic is nonzero exactly when
$\lambda(v^\top Wv)(\alpha^\top s)\ne0$.
At the oscillatory boundary of Proposition~\ref{rem:scenario1_open},
this is also the centre-manifold cubic along the stated direction in
spectral-projection coordinates; it is not a radial normal-form coefficient.

At a static boundary with $\det H=0$, $T:=\tr H<0$, and all nonzero-value
uniform blocks stable, choose $Hs_0=0$, $w_0^\top H=0$, and
$w_0^\top s_0=1$. The centre projection along
$u\otimes s_0\otimes v$ has cubic coefficient
\[
c(u,v)=\frac{\lambda(v^\top Wv)\|u\|^2}{L}
(\alpha^\top s_0)^3(w_0^\top b),
\qquad C_0(H)=T(\alpha^\top s_0)(w_0^\top b).
\]
In particular, $C_0(H)\ne0$ ensures that both stream factors are nonzero.
\end{proposition}
\begin{proof}
Along this direction the mean attention input is zero, and
$\tilde X^{(\ell)}=\theta u_\ell(\alpha^\top s)v$.
The softmax expansion therefore gives
\[
p_{\ell j}-\frac1L
=\frac{\theta^2}{L}u_\ell u_j(\alpha^\top s)^2(v^\top Wv)
+O(\theta^4).
\]
Multiplying by $\tilde X^{(j)}$, summing over $j$, and applying
$b\otimes V^\top$ proves the first formula.

Choose a centre manifold respecting the odd symmetry of the vector
field. At criticality its graph over the centre space starts at cubic
order. Its linear contribution vanishes under the centre spectral
projection, while its substitution into $N$ changes only terms of fifth
order or higher. Thus the projected cubic can be computed directly
on the centre subspace, as in the SHC-1 proof.
At the oscillatory boundary, $u\otimes b\otimes v$ already lies in
that subspace. At the static boundary, the stream projection is
$s_0w_0^\top$, giving $c(u,v)$.
Finally, $H$ has eigenvalues $0,T$, so
$\adj H=T I_2-H=T s_0w_0^\top$. Multiplication by $\alpha^\top$
and $b$ gives the identity for $C_0(H)$.
\end{proof}

For $L=2,d=1$, the contrast token space has dimension one. A static
contrast crossing can therefore have a single critical amplitude,
and an oscillatory contrast crossing can have a single critical pair.
These are the cases in which the preceding calculation yields a full
local bifurcation result.

%
%
\begin{proposition}[A simple contrast pitchfork]
\label{app:proposition:a-proved-simple-contrast-pitchfork}
Let $L=2$, $d=1$, $V=\lambda\ne0$, and $W=\omega\ne0$.
Suppose $\det H=0$, $T:=\tr H<0$, and $H+\lambda b\alpha^\top$
is Hurwitz at the critical parameter. Assume the zero eigenvalue of
$H$ crosses zero with nonzero derivative along a smooth parameter path.
Using this eigenvalue as the local parameter, the reduced equation has
a nonzero cubic coefficient of sign $-\operatorname{sign}\omega$.
The pitchfork is supercritical for $\omega>0$ and subcritical for
$\omega<0$.
\end{proposition}
\begin{proof}
The full Jacobian has one zero eigenvalue and three stable eigenvalues.
Take $u=(1,-1)^\top/\sqrt2$ and use the normalized stream eigenvectors
from the preceding proposition. Stability of the uniform block implies
$\lambda C_0(H)>0$. Its projected cubic is therefore
\[
c_3=\frac{\omega}{2}(\alpha^\top s_0)^2\frac{\lambda C_0(H)}{T},
\qquad \operatorname{sign}c_3=-\operatorname{sign}\omega.
\]
The identity for $C_0(H)$ shows that $\alpha^\top s_0\ne0$, so
$c_3\ne0$. The centre manifold is one-dimensional and its equation
is odd. The same invariant-graph and equilibrium-branch argument as in
Theorem~\ref{rev:thm:pitchfork} applies, with the crossing eigenvalue
as parameter. The other directions remain stable, giving the stated
classification in the full system.
\end{proof}

%
\begin{proposition}[A simple contrast oscillatory bifurcation]
\label{app:proposition:a-proved-simple-contrast-oscillatory-bifurcation}
Let $L=2$, $d=1$, $V=\lambda<0$, and $W=\omega\ne0$.
Suppose $\tr H=0$, $\det H>D_1$, and $(\tr H)'\ne0$ along a smooth
parameter path. A branch of small periodic orbits emerges at this
crossing. Oriented towards increasing trace, it is supercritical with
stable periodic orbits for $\omega>0$, and subcritical with unstable
periodic orbits for $\omega<0$.
\end{proposition}
\begin{proof}
The subspace $X^{(1)}=y$, $X^{(2)}=-y$, with $y\in\mathbb R^2$,
is invariant under the full system: it is the fixed subspace of token
exchange followed by sign reversal. Its exact equation is
\[
\dot y=Hy+\lambda b(\alpha^\top y)
\tanh\!\bigl(\omega(\alpha^\top y)^2\bigr)
=Hy+\lambda\omega b(\alpha^\top y)^3+O(\|y\|^7).
\]
At criticality this plane is a centre manifold, and the uniform
complement is stable by Proposition~\ref{rem:scenario1_open}.

Let $H_0$ be the critical matrix and $\Omega=\sqrt{\det H_0}>0$.
Since $H_0$ is real-similar to a rotation generator, choose a symmetric
matrix $Q\succ0$ with $H_0^\top Q+QH_0=0$.
In the amplitude $\rho^2=y^\top Qy$, the linear orbits can be written
$y=\rho Q^{-1/2}e(\phi)$, where
$e(\phi)=(\cos\phi,\sin\phi)^\top$ and the angular speed has magnitude
$\Omega$. The cubic contribution to $\dot\rho$ is
\[
\lambda\omega\rho^3
(e^\top Q^{1/2}b)(\alpha^\top Q^{-1/2}e)^3.
\]
Averaging over one rotation gives the radial cubic coefficient
\[
\ell=\frac{3\lambda\omega}{8}
(\alpha^\top b)(\alpha^\top Q^{-1}\alpha).
\]
Indeed, for planar vectors $c,d$, the angular average of
$(d\cdot e)(c\cdot e)^3$ is $3(d\cdot c)\|c\|^2/8$.
There are no quadratic terms to contribute further corrections at
cubic order. Since $\alpha^\top b>0$ and $\lambda<0$,
$\ell\ne0$ and its sign is $-\operatorname{sign}\omega$.

The linear radial growth rate is $\tr H/2$, with nonzero derivative
along the path. The bifurcation theorem for a simple imaginary pair
therefore gives a stable small periodic orbit on the positive-trace
side when $\ell<0$, and an unstable one on the negative-trace side
when $\ell>0$. The complementary uniform modes remain stable, so
these stability conclusions also hold in the full system.
\end{proof}

\subsection{Meaning of static and oscillatory stability boundaries}
The terminology refers to the time dependence of the critical linearized modes.
For a real eigenvalue $\mu$ with eigenvector $v$, the solution along that eigendirection is $x(t)=c e^{\mu t}v$, where $c$ is its initial amplitude.
There is no oscillatory factor, and the mode is constant at $\mu=0$.
This explains the name \emph{static} or zero-frequency boundary; it does not imply that the nonlinear system has a new branch of equilibria.

For a conjugate pair $a\pm i\omega$, with $\omega>0$, choose real coordinates $(y_1,y_2)$ on an invariant plane in which the linearized equation is $\dot y_1=ay_1-\omega y_2$, $\dot y_2=\omega y_1+ay_2$.
Writing $y_1=r\cos\phi$ and $y_2=r\sin\phi$ gives
\[
 \dot r=ar,\qquad \dot\phi=\omega,\qquad
 r(t)=r(0)e^{at},\qquad \phi(t)=\phi(0)+\omega t.
\]
Thus the mode oscillates while its amplitude decays for $a<0$ or grows for $a>0$; at $a=0$ the linearized oscillations have constant amplitude.
This explains the name \emph{oscillatory} or nonzero-frequency boundary.
These statements apply to the invariant planes of the semisimple imaginary pairs considered here, including repeated pairs.

A boundary describes parameter values, whereas a crossing describes a parameter path passing through it.
The derivative conditions in the following theorem ensure that the critical real part changes sign with nonzero speed along the path.
Neither a static nor an oscillatory crossing alone determines the nonlinear branches.
In particular, periodic orbits at the critical parameter on an exactly linear uniform centre are not isolated cycles born on one side of the boundary.
Proposition~\ref{app:proposition:a-proved-simple-contrast-oscillatory-bifurcation} proves a periodic branch in the simple contrast case; the general multidimensional contrast case is not classified here.

\subsection{Which modes become critical at each boundary}
We now combine the spectral conditions with the preceding nonlinear results.
At a static boundary, we identify the blocks with zero determinant; at an
oscillatory boundary, we identify those with zero trace and positive
determinant. This determines whether the critical space is uniform,
contains contrast directions, or includes both. The theorem states the
nonlinear conclusion only where the corresponding hypotheses hold.

\begin{theorem}[Boundary carriers and proved nonlinear conclusions]\label{rev:boundary}
Assume $L\ge2$ and $V\ne0$. Use the exponential-stability region of
Corollary~\ref{app:corollary:binding-constraints}. The following describes its regular boundary portions;
trace/determinant intersections are excluded. A crossing along a parameter
path additionally requires the transversality condition stated below.

Define the zero space contributed by $H$ at $\det H=0$ by
\[
 E_H=(\ones_L^\perp\otimes\ker H\otimes\R^d)
 \oplus(\operatorname{span}\{\ones_L\}\otimes\ker H\otimes\ker V^\top),
 \qquad \dim E_H=Ld-r.
\]
The corresponding uniform zero space for a nonzero value eigenvalue
$\lambda$ is $\operatorname{span}\{\ones_L\}\otimes
\ker(H+\lambda b\alpha^\top)\otimes E_\lambda$.

\begin{enumerate}[label=(\roman*),leftmargin=2.5em]
\item \textbf{Scenario~1, static $(B1-)$:} $\det H=D_1$, $\tr H<0$.
If $C_0<0$, then $D_1=0$, the centre space is $E_H$, and every nonzero-value
uniform block is stable. If $C_0>0$, then $D_1=-\lambda_{\min}C_0>0$;
only the uniform blocks for $\lambda_{\min}$ have zero eigenvalues, and
Lemma~\ref{lem:degeneracy} gives an exactly linear reduction. If $C_0=0$, then $\det H=0$
and every uniform block also has a zero eigenvalue: both carriers are critical,
and Lemma~\ref{lem:degeneracy} does not classify their coupled centre dynamics.

\item \textbf{Scenario~1, oscillatory $(B2-)$:} $\tr H=0$, $\det H>D_1$.
The frequency, centre space, multiplicity, and stable complement are given
by Proposition~\ref{rem:scenario1_open}. For full-rank $V$ the centre space consists entirely
of contrast modes; otherwise it also contains uniform kernel modes.
Proposition~\ref{app:proposition:the-contrast-cubic-and-its-projection} gives a nonzero contrast cubic on rays with
$\lambda(v^\top Wv)(\alpha^\top s)\ne0$.
This is a proved oscillatory crossing with a contrast nonlinearity, not a
general proof of periodic branches. The simple case $L=2,d=1$ is the
oscillatory bifurcation proved in Proposition~\ref{app:proposition:a-proved-simple-contrast-oscillatory-bifurcation}.

\item \textbf{Scenario~2, static $(B1+)$:} $\det H=D_2$, $\tr H<B$.
If $D_2>0$, $H$ is stable and the centre space is the direct sum of the
uniform zero spaces for all nonzero $\lambda$ satisfying
$D_2+\lambda C_0=0$. Lemma~\ref{lem:degeneracy} applies, giving a linear subspace of exact equilibria.
If $D_2=0$ and $C_0>0$, all nonzero $\lambda_k$ must be positive; the
centre space is $E_H$, and all nonzero-value uniform blocks are stable.
If $D_2=0$ and $C_0=0$, both carriers are critical as in (i).
There is no case $D_2=0$, $C_0<0$ in Scenario~2.

\item \textbf{Scenario~2, oscillatory $(B2+)$:} $\tr H=B$, $\det H>D_2$.
The frequency is $\Omega=\sqrt{\det H+\lambda_{\max}C_0}>0$.
The pair is carried by the uniform $\lambda_{\max}$ blocks, with complex
multiplicity $n_{\max}$ and real centre dimension $2n_{\max}$; all other
modes are stable. Lemma~\ref{lem:degeneracy} gives an exactly linear centre with a continuum
of periodic orbits, rather than a branch of isolated periodic orbits away from criticality.
\end{enumerate}

At a static boundary a carrying block has trace $T<0$ and a simple zero;
its eigenvalue derivative is $\mu'=D'/T$, where $D$ is the determinant of
that block along the path. Thus $D'\ne0$ is the transversality condition.
For (ii) it is $(\tr H)'\ne0$, and for (iv) it is
$[\tr H+\lambda_{\max}S]'\ne0$ (with the parameters in this expression
varied along the path). The real-part derivative is half this trace derivative.
These statements include the variation of $C_0(H)$; treating $D_1,D_2$
as constants while varying $H$ is generally incorrect.
\end{theorem}

\begin{proof}
For the $H$ blocks, stability requires $\tr H<0$, $\det H>0$.
For a nonzero-value uniform block, the trace is $\tr H+\lambda S$ and the
determinant is $\det H+\lambda C_0$. These are the full set of blocks by
Proposition~\ref{app:proposition:invariant-uniform-contrast-splitting}, including the uniform kernel copies of $H$.

In (i), all nonzero-value uniform traces are negative.
If $C_0<0$, their determinants at $\det H=0$ are $\lambda C_0>0$.
If $C_0>0$, the least determinant occurs at $\lambda_{\min}$ and first
vanishes at $\det H=-\lambda_{\min}C_0>0$, while $H$ remains Hurwitz.
If $C_0=0$, all determinants equal $\det H$ and vanish together.
The simple zero of a $2\times2$ matrix with negative trace gives exactly
the eigenspaces stated. Part (ii) is Proposition~\ref{rem:scenario1_open}.

In (iii), $\tr H<B$ makes every block trace strictly negative.
If $D_2>0$, $H$ is Hurwitz and only the listed uniform determinants vanish.
If $D_2=0$, its definition requires $\lambda_kC_0\ge0$ for every nonzero
$\lambda_k$. Because $\lambda_{\max}>0$, necessarily $C_0\ge0$.
For $C_0>0$ all nonzero eigenvalues must be positive and the uniform
determinants are strictly positive, leaving exactly $E_H$ critical.
For $C_0=0$ every determinant vanishes. This proves all cases of (iii).

In (iv), $\tr H=B<0$ and $\det H>D_2\ge0$ make $H$ Hurwitz.
All uniform determinants are positive. Their traces are
$(\lambda_k-\lambda_{\max})S$, zero exactly for eigenvalues equal to
$\lambda_{\max}$ and negative for the others. Hence the critical pair is
semisimple, with the stated multiplicity. The entire centre space is in $U$,
so Lemma~\ref{lem:degeneracy} applies. The same argument proves its use in the static
uniform-only cases, whose zero eigenvalues are semisimple.

Finally, differentiating $\mu^2-T\mu+D=0$ at $\mu=0$ gives
$-T\mu'+D'=0$. Near a nonzero imaginary pair the real part is $T/2$.
These identities give the transversality statements.
\end{proof}

\begin{remark}[Scope, degeneracies, and a missing boundary case]\label{app:remark:scope-degeneracies-and-a-missing-boundary-case}
For a mixed-sign nonzero value spectrum, $D_2=0$ is equivalent to $C_0=0$.
When all nonzero value eigenvalues are positive, however,
$D_2=0$ is equivalent to $C_0\ge0$. For example,
\[
 H=\begin{pmatrix}-1&-4\\-1/2&-2\end{pmatrix},\qquad
 \alpha=b=(1,1)^\top,\qquad V=1
\]
has $\tr H=-3<B=-2$, $\det H=0$, $C_0=3/2>0$, and
$\tr(H+b\alpha^\top)=-1$, $\det(H+b\alpha^\top)=3/2$.
Thus the Scenario~2 static crossing is a contrast crossing even for $d=1$.
This case cannot be labelled an exactly linear uniform crossing.

For $r=d$, the multiplicity of an $H$ eigenvalue is $(L-1)d$.
Only the token factor $\ones_L^\perp$ is the standard irreducible
$S_L$ representation; the full centre representation includes stream
and value factors and is not generally irreducible. Except for a simple
critical mode/pair as in Propositions~\ref{app:proposition:a-proved-simple-contrast-pitchfork}--\ref{app:proposition:a-proved-simple-contrast-oscillatory-bifurcation}, a scalar pitchfork calculation or a radial
coefficient for one mode cannot classify the entire centre dynamics. Multidimensional
branch existence, selection and stability remain open here. A nonzero
projected cubic is evidence of a nonlinear centre reduction, not a proof
of such a classification.

At $C_0=0$, simultaneous uniform and contrast criticality needs its own
analysis; exact linearity of the entire centre manifold is not asserted.
For singular $V$, $\R^L\otimes\R^2\otimes\ker V^\top$ carries exactly
the linear dynamics $I_L\otimes H$. If $V=0$, the full system is linear.

A real $2\times2$ carrying block $A$ has nonreal eigenvalues precisely if
$(A_{11}-A_{22})^2+4A_{12}A_{21}<0$. A negative off-diagonal product is
necessary but is not sufficient by itself. At an oscillatory boundary
$\tr A=0$, the additional condition $\det A>0$ supplies this inequality.
Positive off-diagonal entries rule out the corresponding pair for $H$
and for $H+\lambda_{\max}b\alpha^\top$ when $\lambda_{\max}>0$.
\end{remark}

\subsection{Parameter sharing and its limits}\label{rev:sec:F3}

\begin{remark}[Shared-parameter SHC-1]
For $h^{(\ell)}=h$ and $\gamma^{(\ell)}=\gamma$, the uniform eigenvalues
are $(h-1)+\gamma\lambda$ for every eigenvalue $\lambda$ of $V$,
including zero; contrast eigenvalues are $h-1$, with multiplicity $(L-1)d$.
Thus local exponential stability requires $h<1$ and, if $V\ne0$,
$h<1-\gamma\lambda_{\max}$. Repeated poles must be included as pole
modes; the secular root is not repeated $L$ times.

In Scenario~1 with $r=d$, the first crossing is at $h=1$ with
$(L-1)d$ contrast zero modes. Along $u\otimes v$, $u\perp\ones_L$,
$V^\top v=\lambda v$, the cubic is
$[\gamma\lambda(v^\top Wv)\|u\|^2/L]\,u\otimes v$ for unit $v$;
this is a ray evaluation of a vector cubic, not generally a scalar normal form.
If $r<d$, uniform kernel modes also cross, giving total centre dimension $Ld-r$.
In Scenario~2 the first crossing is at $h=1-\gamma\lambda_{\max}$;
the critical space is $\operatorname{span}\{\ones_L\}\otimes
E_{\lambda_{\max}}$ and its dynamics are exactly linear.
Token-dependence can remove these degeneracies, but does not guarantee a
simple critical value eigenvalue or exclude the uniform exception of
Corollary~\ref{app:corollary:nondegeneracy-and-its-uniform-exception}. These are the reasons for the explicit pitchfork hypotheses.

Token-dependent SHC-2 generally loses the simple uniform/contrast block
decomposition and needs a different analysis; it does not automatically
produce a high-dimensional or degenerate centre. Likewise, state-dependent
HC coefficients need not make an ODE non-autonomous: dependence on the
current state alone gives an autonomous nonlinear vector field, while
explicit depth/time dependence gives a non-autonomous one.
\label{app_remark_shared-parameter-shc-1} 
\end{remark}

\section{ODE Simulation Setup}
\label{app:ODEsetup}

\subsection{Hyper-Connection ODE System}
\label{app:hc}

We consider a continuous-depth Hyper-Connection dynamical system with
$L = 5$ tokens. The state is written as
\[
X(t) =
\begin{bmatrix}
X_1(t) \\
\vdots \\
X_5(t)
\end{bmatrix},
\]


{The Scenario~1 figures use \texttt{hc\_simulation.py} with
$L=5$, $d=1$, $V=-1$, $W=1$, and $\alpha_k=\beta_k=1$.
The three ODE panels in Figure~\ref{fig:shc1_s1_side_by_side}
use the carry-over vectors
\[
\begin{aligned}
\text{Case 1:}\quad &(-0.5,-0.5,-0.5,-0.5,-0.5),\\
\text{Case 3:}\quad &(10/9,0,0,0,0),\\
\text{Case 5:}\quad &(1.5,1.2,0,0,0).
\end{aligned}
\]
These are separate parameter configurations, not three
points on a single $h_1$ sweep.
The separate bifurcation diagram in
Figure~\ref{fig:shc1_bif_s1} fixes $h_2=\cdots=h_5=0$
and varies $h_1$, with critical value $h_1^*=10/9$.
Here $X$ denotes the unrescaled state of \eqref{eq:vf2};
with these unit input weights it coincides with the
coordinates of \eqref{eq:vf2_rescaled}.
The variable $X_k(t)$ denotes the state of token $k$.}


Each token evolves according to
\begin{equation}
\frac{dX_k}{dt}
=
(h_k - 1)X_k
+
\beta_k V^{\top}
\sum_{i=1}^{5}
a_{ki}(X)\,\alpha_i X_i,
\qquad k = 1,\ldots,5,
\label{eq:hc-dyn}
\end{equation}
where the first term is a token-wise linear contribution and the second term is
an attention-weighted Hyper-Connection coupling across tokens.

The attention weights are defined by
\begin{equation}
a_{ki}(X)
=
\frac{
\exp\!\left(\alpha_k X_k^{\top} W \alpha_i X_i\right)
}{
\sum_{j=1}^{5}
\exp\!\left(\alpha_k X_k^{\top} W \alpha_j X_j\right)
},
\label{eq:hc-attn}
\end{equation}
so that the softmax is applied over the token index $i$ for each fixed query token $k$.

\begin{itemize}
\item $h_k \in \mathbb{R}$ controls the linear decay or growth of token $k$.
\item $\alpha_k,\beta_k \in \mathbb{R}$ are token-dependent coupling parameters.
\item $V^{\top}$ is chosen so that all eigenvalues are negative.
\item $W$ is chosen positive definite, denoted $W > 0$.
\end{itemize}

\subsection{Stability and Fixed Points}
\label{app:hc-fixedpoints}

A fixed point $X^*$ satisfies
\begin{equation}
0
=
(h_k - 1)X_k^*
+
\beta_k V^{\top}
\sum_{i=1}^{5}
a_{ki}(X^*)\,\alpha_i X_i^*,
\qquad k = 1,\ldots,5.
\label{eq:hc-fixedpoint}
\end{equation}

The origin $X = 0$ is always a fixed point. To identify additional fixed
points, the simulation solves the nonlinear system
\[
\frac{dX}{dt} = 0
\]
from multiple initial guesses. Each fixed point is classified by the eigenvalues
of the Jacobian of the full stacked system: it is stable if all eigenvalues have
negative real part and unstable if at least one eigenvalue has positive real
part.

\subsection{Bifurcation Along $h_1$}
\label{app:hc-bifurcation}

For the bifurcation experiment, the parameters
$\{h_i\}_{i=2}^{5}$, $\{\alpha_i\}_{i=1}^{5}$, and
$\{\beta_i\}_{i=1}^{5}$ are fixed, while only $h_1$ is varied.

Let
\[
\lambda_{\max} = \max_j \lambda_j(V^{\top})
\]
denote the largest eigenvalue of $V^{\top}$. Since $V^{\top}$ is negative
definite, $\lambda_{\max} < 0$. The critical value is determined by
\begin{equation}
\sum_{i=1}^{5}
\frac{\alpha_i \beta_i}{1-h_i}
=
\frac{5}{\lambda_{\max}}.
\label{eq:hc-critical}
\end{equation}

Equivalently, solving for the bifurcation parameter $h_1$ gives
\begin{equation}
h_1^*
=
1
-
\frac{\alpha_1\beta_1}{
\frac{5}{\lambda_{\max}}
-
\sum_{i=2}^{5}
\frac{\alpha_i\beta_i}{1-h_i}
}.
\label{eq:hc-h1crit}
\end{equation}

\subsection{Simulation Regimes}
\label{app:hc-regimes}

The simulations verify five parameter regimes.

\begin{itemize}
\item[Case 1.] All eigenvalues of $V^{\top}$ are negative, $W > 0$, and
$h_i < 0$ for all $i$. The origin is locally
exponentially stable; the plotted trajectories converge to $0$. A finite fixed-point search does
not establish uniqueness globally.

\item[Case 2.] All eigenvalues of $V^{\top}$ are negative, $W > 0$,
$h_1 > 1$, and $h_i < 1$ for $i=2,\ldots,5$, with
\[
\sum_{i=1}^{5}
\frac{\alpha_i\beta_i}{1-h_i}
<
\frac{5}{\lambda_{\max}}.
\]
The origin is locally exponentially stable and sufficiently small initial states converge to $0$.

\item[Case 3.] The same conditions as Case 2 hold, but with equality:
\[
\sum_{i=1}^{5}
\frac{\alpha_i\beta_i}{1-h_i}
=
\frac{5}{\lambda_{\max}}.
\]
This is the critical transition point.

\item[Case 4.] The same conditions as Case 2 hold, but
\[
\sum_{i=1}^{5}
\frac{\alpha_i\beta_i}{1-h_i}
>
\frac{5}{\lambda_{\max}}.
\]
The origin becomes unstable. Under the simple-mode pitchfork hypotheses, two stable
nonzero equilibria exist sufficiently close to the threshold; 

\item[Case 5.] All eigenvalues of $V^{\top}$ are negative, $W > 0$, and at
least two token parameters satisfy $h_i,h_j > 1$. The origin is unstable. The one-parameter local pitchfork theorem does not establish the number or stability of nonzero equilibria in this regime.
\end{itemize}

\subsection{Numerical Outputs}
\label{app:hc-outputs}

For each regime, the simulation plots the total norm
\[
\|X(t)\|
\]
as well as the per-token norms
\[
\|X_k(t)\|,\qquad k=1,\ldots,5.
\]
The bifurcation diagram is drawn with $h_1$ on the horizontal axis and the
fixed-point value, or fixed-point norm, on the vertical axis. Stable fixed
points are shown in blue and unstable fixed points are shown in red.
 
\subsection{Scenario-2 SHC-1 simulation}
The Scenario 2 scripts \texttt{hc\_simulation\_d5.py} and \texttt{hc\_simulation\_d5\_setting2.py} use $L=5, \alpha_i=\beta_i=1, W=0.2I_5$, and $(h_2,h_3,h_4,h_5)=(-1.6,-2.0,-2.4,-2.8)$. The symmetric value matrix has one, two, or four positive eigenvalues, with the simple maximum $\lambda_{\max}=2$. The threshold is $h_1^*=1-[5/2-\sum_{i=2}^5(1-h_i)^{-1}]^{-1} \simeq0.184$.

\subsection{SHC-2 ODE System}
\label{app:shc2}
The SHC-2 simulation equations are implemented in \texttt{shc2\_ode\_simulation\_final.py}. They use $L=5, d=2, V^\top=\lambda I_2, 
W=-I_2$ and the system \eqref{eq:sys1}--\eqref{eq:sys2}. The feature dimension and the number of streams both equal two; these are different indices. 



\begin{equation}
  \tilde{X}^{(\ell)} = \alpha_1 X_1^{(\ell)} + \alpha_2 X_2^{(\ell)},
  \label{eq:shc2-query}
\end{equation}
and the shared attention output at position $\ell$,
\begin{equation}
  \mathcal{A}^{(\ell)}(X)
  = V^{\top} \sum_{k=1}^{L}
    \operatorname{softmax}_k\!\bigl(\tilde{X}^{(\ell)\top} W \tilde{X}^{(k)}\bigr)
    \tilde{X}^{(k)},
  \label{eq:shc2-attn}
\end{equation}
where the softmax is taken over all $k = 1, \ldots, L$. The two sub-streams
evolve as
\begin{align}
  \frac{dX_1^{(\ell)}}{dt}
    &= (h_{11} - 1)\,X_1^{(\ell)} + h_{12}\,X_2^{(\ell)}
       + \beta_1\,\mathcal{A}^{(\ell)}(X),
  \label{eq:shc2-s1} \\
  \frac{dX_2^{(\ell)}}{dt}
    &= h_{21}\,X_1^{(\ell)} + (h_{22} - 1)\,X_2^{(\ell)}
       + \beta_2\,\mathcal{A}^{(\ell)}(X).
  \label{eq:shc2-s2}
\end{align}


Fixed parameters used in all experiments are listed in
Table~\ref{tab:shc2-params}.

\begin{table}[h]
\centering
\begin{tabular}{ll}
\toprule
Parameter & Value \\
\midrule
$d$                     & $2$ \\
$L$                     & $5$ \\
$\beta_1,\,\beta_2$     & $1.0,\;0.8$ \\
$\alpha_1,\,\alpha_2$   & $0.9,\;1.1$ \\
$W$                     & $-I_2$ \\
$h_{12}$                & $1.0$ \\
$h_{21}$                & $-1.0$ \\
\bottomrule
\end{tabular}
\caption{Fixed parameters of the SHC-2 system.}
\label{tab:shc2-params}
\end{table}

The value matrix $V$ and the connection matrix $H$ vary by scenario.


With $h_{12}$ and $h_{21}$ fixed, we parametrise the diagonal of $H$ by two
scalar degrees of freedom:
\begin{equation}
  H = \begin{pmatrix} h + \delta & h_{12} \\ h_{21} & h - \delta \end{pmatrix},
  \label{eq:shc2-H}
\end{equation}
setting $h_{11} = h + \delta + 1$ and $h_{22} = h - \delta + 1$. Here $h$
controls $\operatorname{tr}(H) = 2h$ while $\delta$ controls
$\det(H) = h^2 - \delta^2 - h_{12}h_{21}$ independently of the trace.


Define the coupling scalar
\begin{equation}
  C_0(H) = \beta_1\alpha_1(h_{22}-1)
           - \beta_2\alpha_1 h_{12}
           - \beta_1\alpha_2 h_{21}
           + \beta_2\alpha_2(h_{11}-1),
  \label{eq:shc2-C0}
\end{equation}
and the static bifurcation threshold
\begin{equation}
  \mathcal{D}(\delta,h) = \max\bigl(0,\,-\lambda\,C_0(H)\bigr),
  \label{eq:shc2-D}
\end{equation}
where $\lambda = \lambda_{\max}(V)$. The origin loses
stability across a static boundary when
\begin{equation}
  \det(H) = \mathcal{D}(\delta,h),\qquad
 \tr H<\min(0,-\lambda\alpha^\top b).
  \label{eq:shc2-static-bif}
\end{equation}

This is a static stability boundary, not by itself a pitchfork theorem. The oscillatory boundary and its linear frequency are
\begin{equation}\label{eq:shc2-hopf-boundary}
 \tr H=\begin{cases}0,&\lambda<0,\\ B:=-\lambda(\beta_1\alpha_1 + \beta_2\alpha_2),&\lambda>0,\end{cases}
 \qquad\det H>\mathcal D(h,\delta),
\end{equation}
\begin{equation}\label{eq:shc2-omega}
 \omega^*=\begin{cases}\sqrt{\det H},&\lambda<0,\\
 \sqrt{\det H+\lambda C_0(H)},&\lambda>0.\end{cases}
\end{equation}
For $\lambda<0$ the frequency comes from the contrast blocks $H$; it does not require $C_0=0$.



We study two scenarios distinguished by the sign of $\lambda$.

\paragraph{Scenario~1 ($\lambda=-1.5$).}
The static experiment fixes $h=-1$ and uses
$\delta=1,\sqrt2,1.8$. The oscillatory experiment fixes $\delta=0.5$
and uses $h=-0.30,0,0.15$. At $h=0$, $C_0=0.37$,
$\mathcal D=0.555<\det H=0.75$, and
$\omega^*=\sqrt{0.75}\simeq0.866$.
Each critical imaginary eigenvalue has multiplicity $(L-1)d=8$. This is a multidimensional contrast crossing, outside the simple periodic-branch theorem.





\paragraph{Scenario~2 ($\lambda=1.2$).}
The static experiment fixes $h=-2$. Here
$\det(H+\lambda b\alpha^\top)=1.184-0.024\delta-\delta^2$,
so the exact positive threshold is $\delta_c=-0.012+\sqrt{1.184144}$.
The figure uses this exact root ($\delta_c\approx1.07618$), with offsets $-0.35,0,+0.35$.
At $\delta_c$ the equilibria form a continuum, so the middle panel marks no isolated equilibria.
Equilibria marked as unstable in Figures~\ref{fig:b2minus} and~\ref{fig:shc2-oscillatory} have a Jacobian eigenvalue with positive real part; their full saddle signatures were not checked.
The oscillatory experiment fixes $\delta=0.4$ and varies
$h=-1.568,-1.068,-0.768$. At $h_c=-1.068$,
$\det H=1.980624$, $C_0=-1.52904$, and
$\omega^*=\sqrt{0.145776}\simeq0.382$.
The critical space is uniform, of real dimension four because $V=1.2I_2$.
Its flow is exactly linear at every amplitude within this space;
there is no isolated nonlinear limit cycle selected there.

\paragraph{Initial conditions and observable.}
The plotted observable is the full Euclidean norm,
\begin{equation}\label{eq:shc2-obs}
 \|X(t)\|_2=\left(\sum_{\ell=1}^L\sum_{i=1}^2\|X_i^{(\ell)}(t)\|^2\right)^{1/2},
\end{equation}
not the mean of stream~1. Each panel uses eight random initial states
uniformly sampled from $[-s,s]^{20}$: $s=0.1$ in the Scenario~1
oscillatory panels and $s=0.2$ in the other panels. The code uses
seed~42 except for Scenario~2 oscillatory panels, which use
$13+\lfloor|10h|\rfloor$. It does not initialize those states on the
critical eigenspace. Integration uses RK45 with relative tolerance
$10^{-8}$ and absolute tolerance $10^{-10}$.
The displayed frequency is the linear state-space frequency; a norm need
not oscillate at that frequency. A numerical root search and finite-time
trajectories do not establish a complete equilibrium classification or
existence of periodic branches.

\section{Training Details}
\label{app:training-details}
All experiments train a 96-layer GPT-style language model on FineWeb-10B \cite{penedo2024the}. Each
run shares a common base configuration and differs only in the choice of
token-wise hyper-connection coefficients and the spectral regime of $W_V$. Our experiments are conducted on a server with 2 H200 GPUs.

\paragraph{Model architecture and optimiser.}
The model uses 6 attention heads, embedding dimension 150, context length
$L = 1024$, no dropout, and no bias terms, giving approximately 30M parameters.
We train with AdamW \cite{loshchilov2017decoupledweightdecayregularizationadamw} ($\beta_1 = 0.9$, $\beta_2 = 0.95$, weight decay $0.1$,
gradient clip $1.0$) at peak learning rate $6 \times 10^{-4}$ with cosine
decay to $6 \times 10^{-5}$ over 20\,000 iterations and a 2\,000-iteration
linear warm-up.

\paragraph{Token budget.}
Two batch configurations are used. Full-sequence fixed variants use batch size
64, context length 1\,024, and gradient accumulation over 1 step, giving
${\approx}1.31$B tokens in total, assuming the accumulation count is the global
count. Partial-constrained configurations set gradient accumulation to two, corresponding to $\approx2.62B$
tokens under the same convention; the distributed launch configuration must be checked against each
reported run.

\subsection{1-stream Hyper-connection Models}
\label{app:training-details-1stream}

\paragraph{Stream architecture.}
The 1-stream hyper-connection path is active with scalars
$\alpha_\ell = \beta_\ell = 1$ fixed across all token positions and layers.
The token-wise hyper-connection coefficients $h = (h_1, \ldots, h_L)$ are
initialized per case; in full-sequence fixed variants they are held
non-learnable, while in partial-constrained variants only the first 10
positions are subject to a learnable stability projection. The
supplied 1-stream configuration ties queries and keys, giving a positive-semidefinite score matrix;
strict positive definiteness is not guaranteed.


\paragraph{Value matrix spectral constraint.}
In Setting~1 all eigenvalues of $W_V$ are negative ($\lambda_{\max} = -1$),
implemented by fixing $W_V = -I$. In Setting~2 exactly one eigenvalue of $W_V$
is positive ($\lambda_{\max} = +1$), implemented by constraining $W_V$ to a
fixed eigenvalue spectrum with one positive eigenvalue while leaving the
eigenvectors free; for partial-constrained variants this projection is enforced
only over the first 10 token positions, matching the window over which $h$ is
projected.

\paragraph{Hyper-connection coefficients.}
With $\alpha_\ell = \beta_\ell = 1$, the stability sum reduces to
$\Sigma = \sum_{\ell=1}^{n} (1 - h_\ell)^{-1}$ and the threshold to
$n / \lambda_{\max}$, where $n$ is the number of constrained positions.
Tables~\ref{tab:h-setting1} and~\ref{tab:h-setting2} list the $h$
initialisation for each case.

\begin{table}[h]
\centering
\caption{Hyper-connection coefficients for Setting~1 ($\lambda_{\max}=-1$).}
\resizebox{\linewidth}{!}{%
\begin{tabular}{llll}
\toprule
\textbf{Case} & \textbf{Regime} & $h$ initialisation & Stability condition \\
\midrule
\texttt{s1\_case1} & Convergence &
  $h_\ell = 0.9\ \forall\,\ell$ &
  All $h_\ell < 1$ \\
\texttt{s1\_case2} & Convergence (one supercritical) &
  $h_1 > 1$ chosen s.t.\ $\Sigma < -n$;\; $h_{\ell \geq 2} = 0.9$ &
  $\Sigma < n/\lambda_{\max}$ \\
\texttt{s1\_case3} & Critical &
  $h_1 > 1$ chosen s.t.\ $\Sigma = -n$;\; $h_{\ell \geq 2} = 0.9$ &
  $\Sigma = n/\lambda_{\max}$ \\
\texttt{s1\_case4} & Divergence &
  $h_1 = 1.1$;\; $h_{\ell \geq 2} = 0.9$ &
  $\Sigma > n/\lambda_{\max}$ \\
\texttt{s1\_case5} & Divergence (two supercritical) &
  $h_1 = 1.1$, $h_2 = 1.05$;\; $h_{\ell \geq 3} = 0.9$ &
  $\#\{h_\ell > 1\} = 2$ \\
\bottomrule
\end{tabular}%
}
\label{tab:h-setting1}
\end{table}

\begin{table}[h]
\centering
\caption{Hyper-connection coefficients for Setting~2 ($\lambda_{\max}=+1$).}
\begin{tabular}{llll}
\toprule
\textbf{Case} & \textbf{Regime} & $h$ initialisation & Stability condition \\
\midrule
\texttt{s2\_case1} & Convergence &
  $h_\ell = -0.01\ \forall\,\ell$ &
  $\Sigma \approx 0.99n < n$ \\
\texttt{s2\_case2} & Critical$^\ast$ &
  $h_1$ chosen s.t.\ $\Sigma = n$;\; $h_{\ell \geq 2} = 0.0$ &
  $\Sigma = n/\lambda_{\max}$ \\
\texttt{s2\_case3} & Divergence &
  $h_\ell = 0.9\ \forall\,\ell$ &
  $\Sigma = 10n > n$ \\
\texttt{s2\_case4} & Divergence (one subcritical) &
  $h_1 = 0.5$;\; $h_{\ell \geq 2} = 1.1$ &
  $\#\{h_\ell < 1\} = 1$ \\
\bottomrule
\end{tabular}

\vspace{2pt}
{\footnotesize $^\ast$With $\alpha_\ell=\beta_\ell=1$, $\lambda_{\max}=1$ and $h_{\ell\ge2}=0$, the condition $\Sigma=n$ forces $h_1=0$, so all constrained coefficients are equal. In the unmasked ODE surrogate this is the uniform critical-profile exception (Corollary~\ref{app:corollary:nondegeneracy-and-its-uniform-exception}): the centre dynamics are exactly linear, not a generic subcritical pitchfork.\par}
\label{tab:h-setting2}
\end{table}

\paragraph{Constraint verification.}
At construction the per-token scalar $c_\ell = \alpha_\ell \beta_\ell /
(1 - h_\ell)$ is computed for each constrained position, and the sum
$\Sigma = \sum_\ell c_\ell$ is checked against the threshold
$n / \lambda_{\max}$. This arithmetic check does not establish a stability theorem for the causal,
multi-head, finite-depth trained network.


\subsection{2-stream Hyper-connection Models}
All experiments train a 96-layer GPT-style language model on FineWeb-10B. Each
run shares a common base configuration and differs only in the choice of $H$
and the spectral regime of $W_V$.

\paragraph{Stream architecture.}
We activate the 2-stream SHC residual path with two residual streams and a
single hyper-connection fraction. The mixing and output scaling scalars are
fixed to $\alpha_1 = \alpha_2 = \beta_1 = \beta_2 = 0.5$. The hyper-connection
matrix $H$ is initialized per case, held non-learnable, and shared identically
across all layers and token positions. The supplied 2-stream base configuration sets \texttt{positive\_symmetric\_qk=False}; it does not impose the positive-definiteness hypothesis used for pitchfork sign conclusions.

\paragraph{Value matrix spectral constraint.}
The stability conditions depend on $\lambda_{\max}(V^\top)$, which is fixed
deterministically at construction. In Setting~1 we pin $W_V = -I$, giving
$\lambda_{\max} = -1$. In Setting~2 we constrain $W_V$ to a fixed eigenvalue
spectrum with exactly one positive eigenvalue, giving $\lambda_{\max} = +1$.

\paragraph{Hyper-connection matrices.}
Tables~\ref{tab:H-setting1} and~\ref{tab:H-setting2} list the matrix $H$
assigned to each case in Settings~1 and~2, together with the resulting
$\mathrm{tr}(H)$ and $\det(H)$.

\begin{table}[t]
\small
\centering
\caption{Hyper-connection matrices for Setting~1 ($\lambda_{\max}=-1$).}
\begin{tabular}{llccc}
\toprule
\textbf{Case} & \textbf{Regime} & $H$ & $\mathrm{tr}(H)$ & $\det(H)$ \\
\midrule
\texttt{s1\_case1} & Asymptotically stable &
  $\begin{pmatrix}-0.6 & 0.1 \\ 0.1 & -0.5\end{pmatrix}$ & $-1.1$ & $0.29$ \\[6pt]
\texttt{s1\_case2} & Static boundary &
  $\begin{pmatrix}-0.5 & 0.0 \\ 0.0 & 0.0\end{pmatrix}$ & $-0.5$ & $0.00$ \\[6pt]
\texttt{s1\_case3} & Oscillatory boundary &
  $\begin{pmatrix}0.0 & 0.5 \\ -0.5 & 0.0\end{pmatrix}$ & $0.0$ & $0.25$ \\[6pt]
\texttt{s1\_case4} & Unstable &
  $\begin{pmatrix}0.2 & 0.0 \\ 0.0 & 0.1\end{pmatrix}$ & $0.3$ & $0.02$ \\
\bottomrule
\end{tabular}
\label{tab:H-setting1}
\end{table}

\begin{table}[h]
\small
\centering
\caption{Hyper-connection matrices for Setting~2 ($\lambda_{\max}=+1$).}
\begin{tabular}{llccc}
\toprule
\textbf{Case} & \textbf{Regime} & $H$ & $\mathrm{tr}(H)$ & $\det(H)$ \\
\midrule
\texttt{s2\_case1} & Asymptotically stable &
  $\begin{pmatrix}-1.1 & 0.0 \\ 0.0 & -1.1\end{pmatrix}$ & $-2.2$ & $1.21$ \\[6pt]
\texttt{s2\_case2} & Stable ODE surrogate$^\dagger$ &
  $\begin{pmatrix}-1.0 & 0.0 \\ 0.0 & -1.0\end{pmatrix}$ & $-2.0$ & $1.00$ \\[6pt]
\texttt{s2\_case3} & Oscillatory boundary &
  $\begin{pmatrix}-0.25 & -0.8 \\ 0.8 & -0.25\end{pmatrix}$ & $-0.5$ & $0.70$ \\[6pt]
\texttt{s2\_case4} & Unstable &
  $\begin{pmatrix}0.1 & 0.8 \\ 0.8 & 0.1\end{pmatrix}$ & $0.2$ & $-0.63$ \\
\bottomrule
\end{tabular}
\label{tab:H-setting2}
\end{table}

\paragraph{Consistency limitations of the training comparison.}
$^\dagger$Under the ODE convention of Section~\ref{sec:vf3}, the listed
Setting~2 Case~2 has $H=-I_2$, $\alpha=b=(1/2,1/2)^\top$ and
$\lambda_{\max}=1$. Thus $C_0=-1/2$, $D_2=1/2$, and
$\det H=1>D_2$: the origin is exponentially stable in this surrogate,
not on a static boundary. Its leading uniform block has eigenvalues
$-1,-1/2$. The historical ``critical'' label in the perplexity table
must therefore be revalidated against the actual run.

There is also a convention mismatch in the supplied implementation:
\texttt{SHC2StreamAttention.forward} multiplies the streams by the configured
matrix directly, whereas $H$ in Section~\ref{sec:vf3} denotes the shifted
continuous-depth generator. If the configured matrix is a discrete skip
matrix, the corresponding near-identity generator is that matrix minus
$I_2$. The configuration validator used for the reported runs computed
$C_0$ incorrectly and did not implement the full endpoint conditions of
Corollary~\ref{cor:binding_vf3}. The released code replaces it with a
validator that uses $C_0=\alpha^\top\operatorname{adj}(G)b$, checks every
block $G$ and $G+\lambda_k b\alpha^\top$ for $\lambda_k\in\{\lambda_{\min},\lambda_{\max}\}$,
distinguishes stable, unstable and non-hyperbolic boundary cases, and makes the
generator/skip-matrix convention an explicit option. Under this validator,
the configurations in Tables~\ref{tab:H-setting1} and~\ref{tab:H-setting2}
have the listed regimes except \texttt{s2\_case2}, which is rejected as
stable. The tables are retained as records of the configurations used for
the reported runs; their regime labels do not certify the trained networks'
dynamics.

The implemented attention is causal, multi-head, and followed by an output
projection; the network also includes normalization and feed-forward
layers. Its local map is not the unmasked attention-only ODE studied here.
Constraining the first ten positions does not make the full-context
system satisfy the theorem with $L=10$. The empirical comparison is
therefore qualitative, and an exact correspondence requires a separate
analysis of the implemented model and verification of each run.

\begin{remark}
The hyper-connection coefficients in Tables~\ref{tab:h-setting1} and
\ref{tab:h-setting2} are chosen to place each run in a precisely controlled
stability regime, not to optimise perplexity. This paper is theory-oriented:
our theoretical claims concern local ODE stability and bifurcations, while the experiments explore associations between the selected configurations and perplexity rather than propose a practical training recipe. A systematic search over
$h$ to minimise perplexity is left for future work.
\end{remark}
\begin{table}[t]
\small
\centering
\begin{minipage}{0.48\textwidth}
\centering
\caption{Perplexity results of 1-stream GPT-2 for different configurations.}
\begin{tabular}{lccc}
\toprule
\textbf{Config} & \textbf{Property} & \textbf{\# Params} & \textbf{PPL} \\
\midrule
\texttt{baseline} & - & 30M & 32.16 \\
\midrule
\texttt{s1-case1} & \textcolor{red!80!black}{Converge}   & 30M & 38.09 \\
\texttt{s1-case2} & \textcolor{red!80!black}{Converge}   & 30M & 38.03 \\
\texttt{s1-case3} & \textcolor{orange!80!black}{Critical} & 30M & 34.46 \\
\texttt{s1-case4} & \textcolor{green!50!black}{Diverge}  & 30M & 33.78 \\
\texttt{s1-case5} & \textcolor{green!50!black}{Diverge}  & 30M & 33.62 \\
\midrule
\texttt{s2-case1} & \textcolor{red!80!black}{Converge}   & 30M & 33.15 \\
\texttt{s2-case2} & \textcolor{orange!80!black}{Critical} & 30M & 33.07 \\
\texttt{s2-case3} & \textcolor{green!50!black}{Diverge}  & 30M & 31.59 \\
\texttt{s2-case4} & \textcolor{green!50!black}{Diverge}  & 30M & \textbf{31.56} \\
\bottomrule
\end{tabular}
\label{tab:ppl_configs_1stream}
\end{minipage}
\hfill
\begin{minipage}{0.48\textwidth}
\centering
\caption{Perplexity results of 2-stream GPT-2 for different configurations.}
\begin{tabular}{lccc}
\toprule
\textbf{Config} & \textbf{Property} & \textbf{\# Params} & \textbf{PPL} \\
\midrule
\texttt{baseline} & - & 30M & 29.27 \\
\midrule
\texttt{s1-case1} & \textcolor{red!80!black}{Converge}   & 30M & 32.79 \\
\texttt{s1-case2} & \textcolor{orange!80!black}{Critical} & 30M & 32.46 \\
\texttt{s1-case3} & \textcolor{green!50!black}{Diverge}$^\ddagger$  & 30M & 32.14 \\
\texttt{s1-case4} & \textcolor{green!50!black}{Diverge}  & 30M & 32.16 \\
\midrule
\texttt{s2-case1} & \textcolor{red!80!black}{Converge}   & 30M & 30.47 \\
\texttt{s2-case2} & \textcolor{orange!80!black}{Critical}$^\dagger$ & 30M & 27.94 \\
\texttt{s2-case3} & \textcolor{green!50!black}{Diverge}$^\ddagger$  & 30M & 27.11 \\
\texttt{s2-case4} & \textcolor{green!50!black}{Diverge}  & 30M & \textbf{26.76} \\
\bottomrule
\end{tabular}

\vspace{2pt}
{\footnotesize\raggedright Labels are the historical run labels. $^\dagger$Under the ODE convention of Section~\ref{sec:vf3} this configuration is exponentially stable, not critical (Appendix~\ref{app:training-details}). $^\ddagger$Tables~\ref{tab:H-setting1} and~\ref{tab:H-setting2} list this configuration as an oscillatory boundary. All labels require run-level revalidation.\par}
\label{tab:ppl_configs_2stream}
\end{minipage}
\vspace{-0.1in}
\end{table}

\begin{figure}[t]
  \centering
  \includegraphics[width=0.9\linewidth]{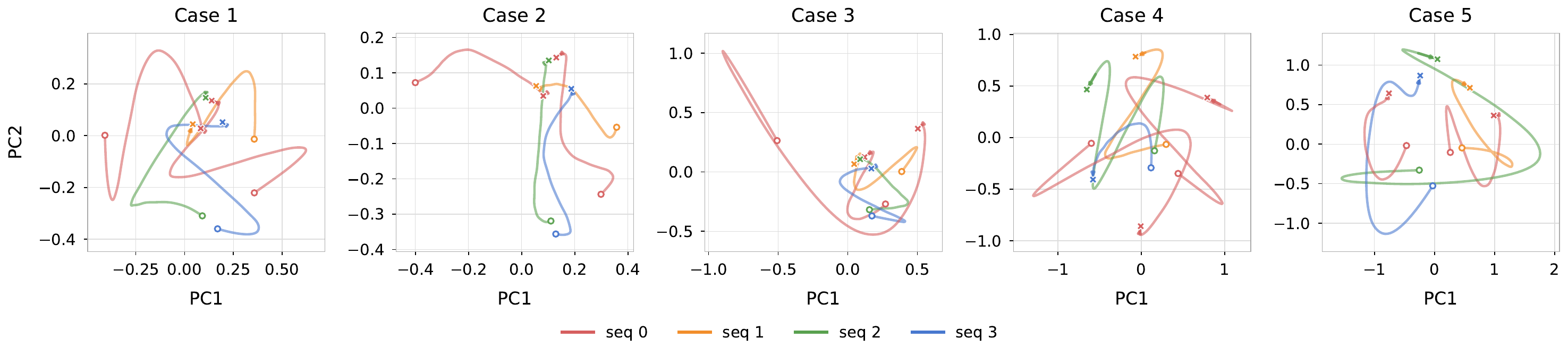}
  \caption{
    \textbf{Pretrained SHC-1 token trajectories, Scenario~1 ($\lambda_{\max}<0$), PCA projection.}
    Open and filled circles denote the initial and final layer positions, respectively.
    Cases~1--2, which are before the threshold, exhibit collapse.
    Case~3, at the threshold, shows slower collapse.
    Cases~4--5, after the threshold, diverge.
  }
  \label{fig:shc1_pretrained_s1_pca}
\end{figure}

\begin{figure}[t]
  \centering
  \includegraphics[width=0.9\linewidth]{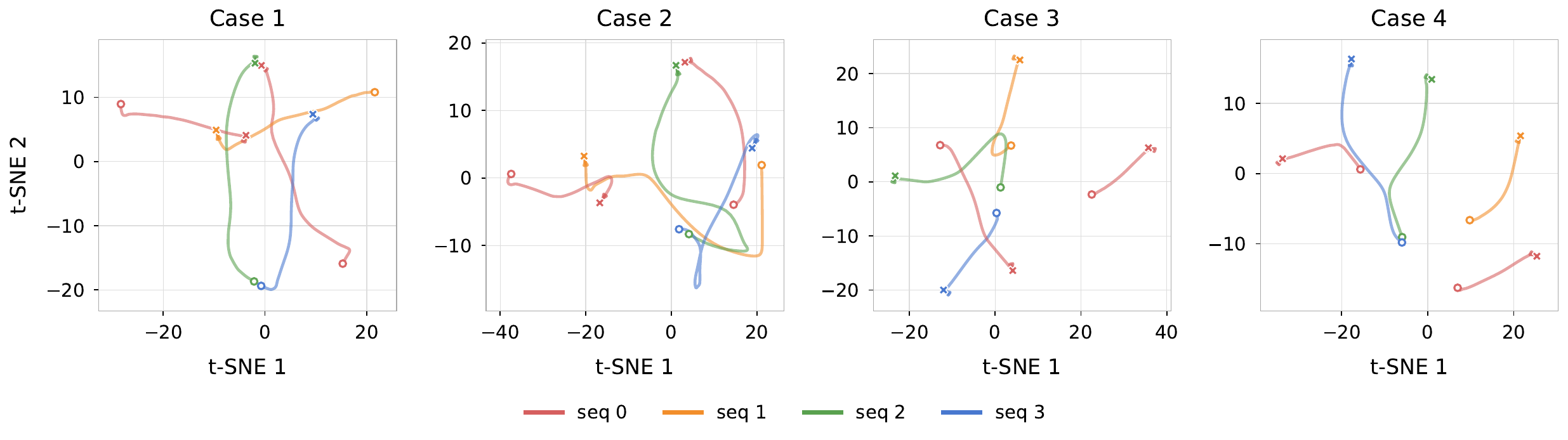}
  \caption{
    \textbf{Pretrained SHC-1 token trajectories, Scenario~2, t-SNE projection.}
    The trajectories show the qualitative transition predicted by the Scenario~2 dynamics.
  }
  \label{fig:shc1_pretrained_s2_tsne}
\end{figure}

\begin{figure}[t]
  \centering
  \includegraphics[width=0.9\linewidth]{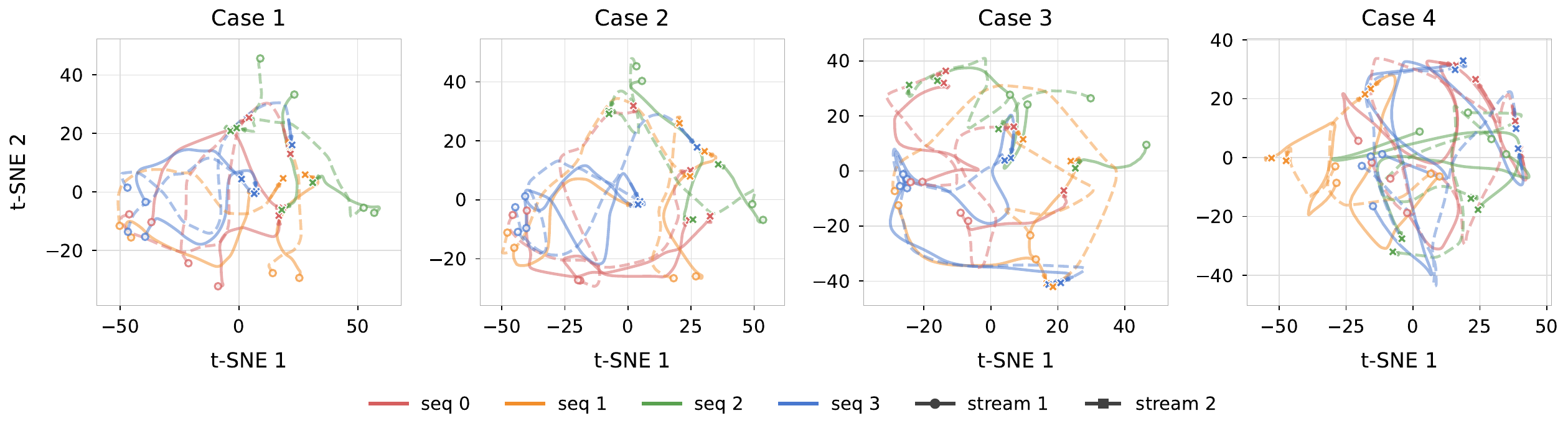}
  \caption{
    \textbf{Pretrained SHC-2 token trajectories, Setting~1, t-SNE projection.}
    The figure visualizes the evolution of token representations across attention layers in a GPT-2 model with 2-stream hyper-connections.
  }
  \label{fig:shc2_pretrained_s1_tsne}
\end{figure}

\begin{figure}[t]
  \centering
  \includegraphics[width=0.9\linewidth]{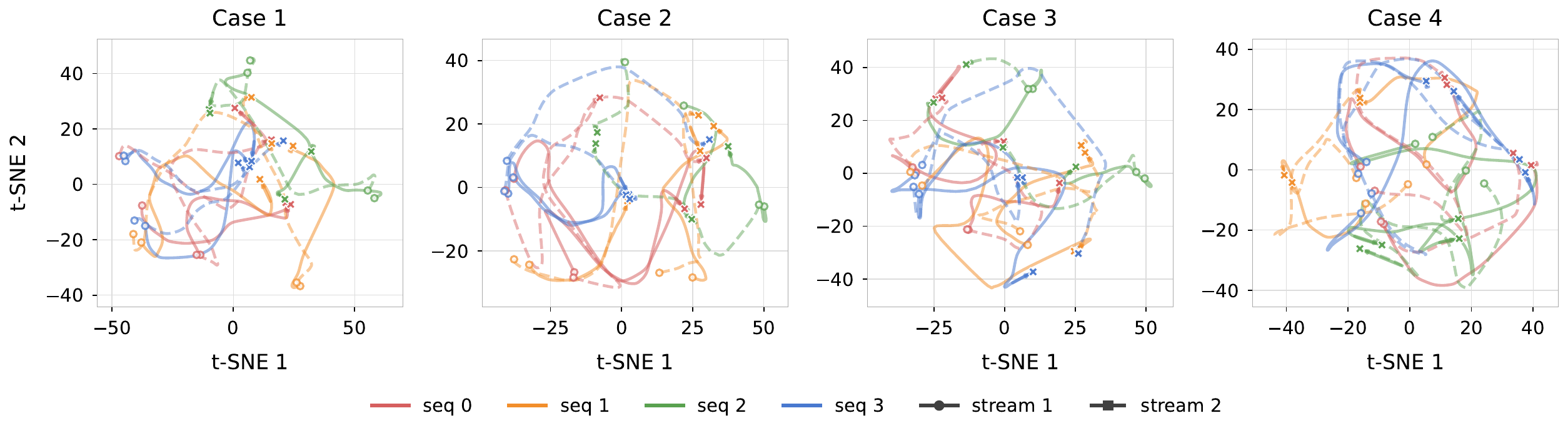}
  \caption{
    \textbf{Pretrained SHC-2 token trajectories, Setting~2, t-SNE projection.}
    The trajectories illustrate the qualitative behavior of token representations under the second 2-stream hyper-connection setting.
  }
  \label{fig:shc2_pretrained_s2_tsne}
\end{figure}

\begin{figure}[t]
  \centering
  \includegraphics[width=0.9\linewidth]{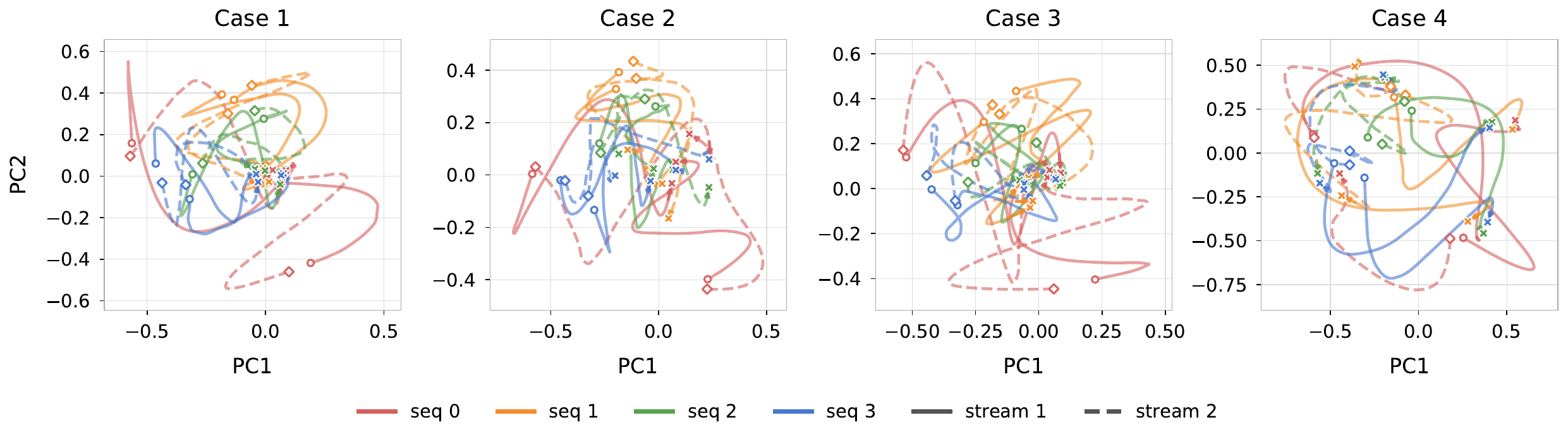}
  \caption{
    \textbf{Shared-weight SHC-2 token trajectories, Setting~1.}
    Cases before the transition collapse toward the origin, while cases after the transition separate into nonzero symmetric clusters.
  }
  \label{fig:shc2_shared_s1}
\end{figure}
\newpage
\begin{figure}[t!]
  \centering
  \includegraphics[width=0.9\linewidth]{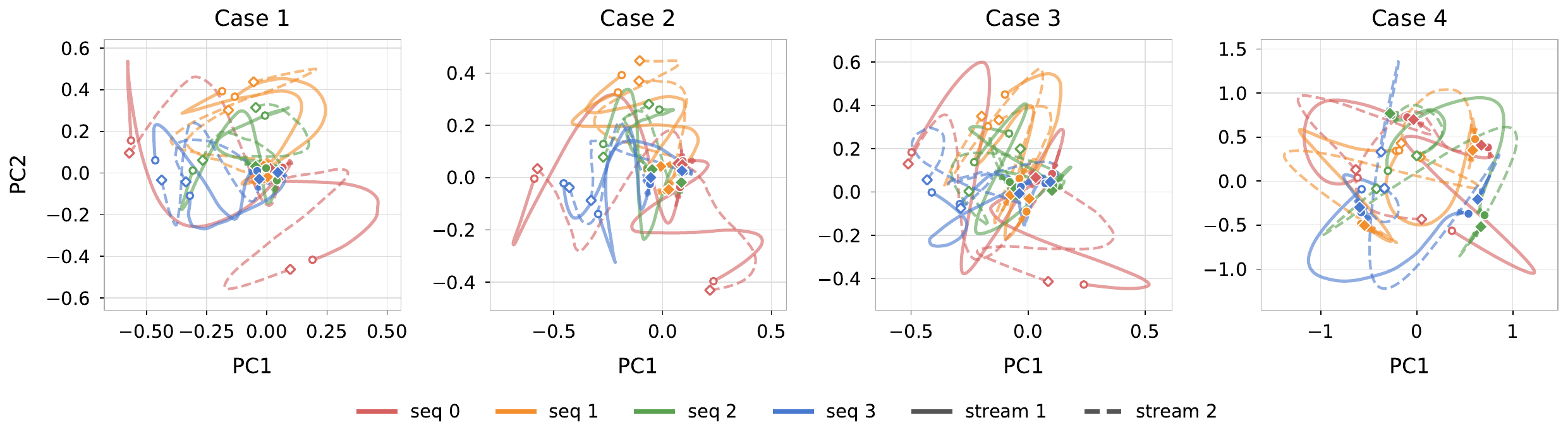}
  \caption{
    \textbf{Shared-weight SHC-2 token trajectories, Setting~2.}
    The first case collapses toward the origin, the second case shows transitional behavior, and later cases diverge.
  }
  \label{fig:shc2_shared_s2}
\end{figure}

\begin{figure}[t!]
  \centering
  \includegraphics[width=\linewidth]{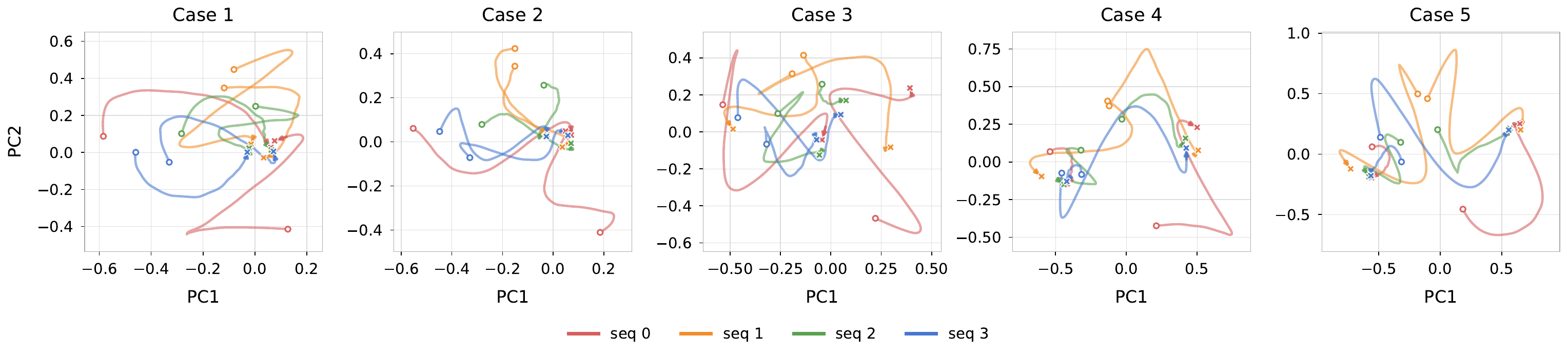}
  \caption{
    \textbf{Shared-weight SHC-1 token trajectories, Scenario~1.}
    Cases before the threshold collapse toward the origin; the threshold case exhibits slower collapse; cases after the threshold diverge.
  }
  \label{fig:shc1_shared_s1}
\end{figure}
\newpage
\begin{figure}[h!]
  \centering
  \includegraphics[width=0.9\linewidth]{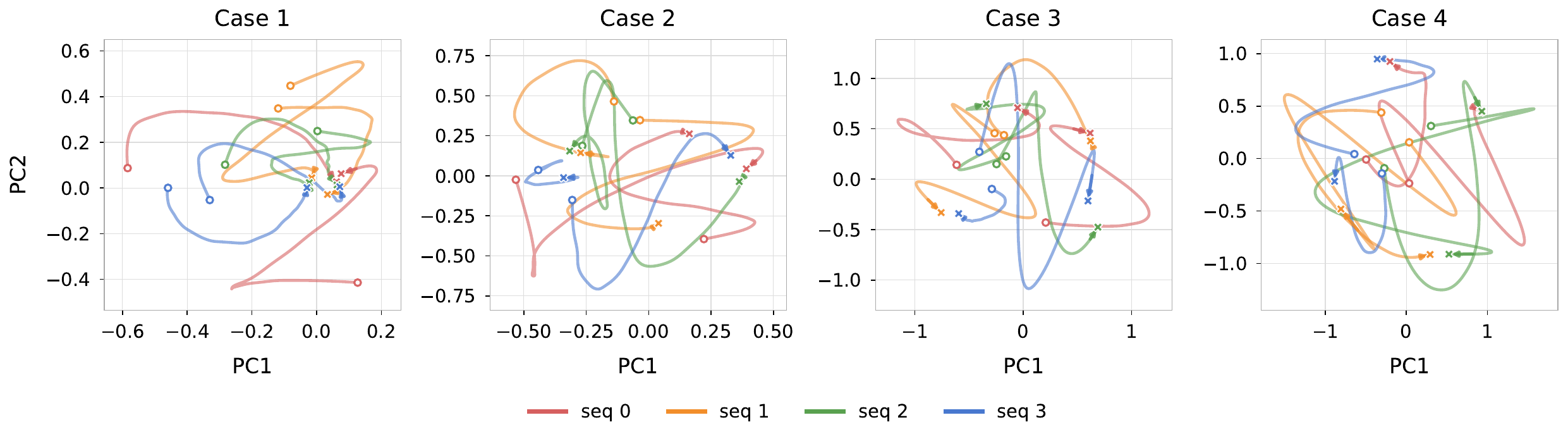}
  \caption{
    \textbf{Shared-weight SHC-1 token trajectories, Scenario~2.}
    The trajectories show the transition from collapse to instability as the control parameter crosses the critical regime.
  }
  \label{fig:shc1_shared_s2}
\end{figure}
\section{Additional Experiments}
\label{app:AddExp}

{\bf Model and Dataset.} To empirically validate our theoretical findings, we follow the experimental paradigm of \cite{pham2026dynamical}. Specifically, we pretrain a variant of nanoGPT-2 with 96 layers on the FineWeb10B dataset \cite{penedo2024the}. Our objectives are two-fold: (1) to demonstrate that convergence behavior can adversely affect the performance of Hyper-Connection Transformers and therefore should be mitigated; and (2) to examine whether configurations labelled as divergent are associated with better perplexity. These comparisons are empirical associations; they do not show that ODE instability causes better performance (Appendix~\ref{app:training-details}). Throughout the experiments, we compare our modified Transformer variants against baseline Hyper-Connection Transformers with the same configuration. Detailed information about the model architecture, hyperparameters, and training procedures has been provided in Appendix \ref{app:training-details}.

{\bf Configurations.} Tables~\ref{tab:ppl_configs_1stream} and~\ref{tab:ppl_configs_2stream} report the perplexity results for the 1-stream and 2-stream GPT-2 variants, respectively. For the 1-stream setting, we evaluate ten configurations in total: one baseline, five cases under Scenario~1, and four cases under Scenario~2. For the 2-stream setting, we evaluate nine configurations in total: one baseline, four cases under Scenario~1, and four cases under Scenario~2. Here, \texttt{s1} and \texttt{s2} denote Scenario~1 and Scenario~2, while \texttt{case1}--\texttt{case5} denote the corresponding cases within each scenario.

\section{Hardware Settings}
\label{app:hardware}
We conducted all experiments on 2 NVIDIA H200 141GB GPUs. 

\section{Broader Societal Impacts}
\label{app:broader-impact}
This work is primarily theoretical: we study token dynamics in self-attention with static hyper-connections and show how architectural coupling governs representation collapse through stability and bifurcation mechanisms. Its societal impact is therefore indirect, through improving our understanding of how Transformer design choices affect stability, representation quality, and downstream performance. A more principled understanding of collapse may help researchers design more reliable and efficient models, reduce trial-and-error experimentation, and better diagnose failure modes such as collapse, divergence, or sensitivity to architectural parameters. At the same time, stronger Transformer architectures may also amplify broader risks associated with capable language models, including misinformation, misuse, and deployment in high-stakes settings. Our work does not directly address alignment, fairness, privacy, robustness, or factual reliability, and it focuses on static, attention-only, continuous-depth dynamics with shared weights; thus, the results should be viewed as a theoretical foundation rather than a safety guarantee for deployed systems.


\newpage


\newpage
\newpage
\section*{NeurIPS Paper Checklist}

\begin{enumerate}

\item {\bf Claims}
    \item[] Question: Do the main claims made in the abstract and introduction accurately reflect the paper's contributions and scope?
    \item[] Answer: \answerYes{} 
    \item[] Justification: The main claims presented in the abstract and introduction accurately reflect the scope and contributions of the paper. In particular, Contributions 1, 2, and 3 in Section~\ref{sec:contribution} are substantiated in Sections~\ref{sec:hc-attn-dynamics},~\ref{sec:vf2}, and~\ref{sec:vf3}, respectively.

\item {\bf Limitations}
    \item[] Question: Does the paper discuss the limitations of the work performed by the authors?
    \item[] Answer: \answerYes{} 
    \item[] Justification: The limitations are discussed in the Concluding Remarks.

\item {\bf Theory assumptions and proofs}
    \item[] Question: For each theoretical result, does the paper provide the full set of assumptions and a complete (and correct) proof?
    \item[] Answer: \answerYes{} 
    \item[] Justification:  We have provided the full set of assumptions and complete proofs of the theoretical results in Section~\ref{sec:setting} and the Appendix.

    \item {\bf Experimental result reproducibility}
    \item[] Question: Does the paper fully disclose all the information needed to reproduce the main experimental results of the paper to the extent that it affects the main claims and/or conclusions of the paper (regardless of whether the code and data are provided or not)?
    \item[] Answer: \answerYes{} 
    \item[] Justification: We have provided all experimental setups in Appendices~\ref{app:ODEsetup},~\ref{app:training-details}, and~\ref{app:AddExp}. Besides, we also provide the code to reproduce the results in the paper, which can be found in the supplemental material. 

\item {\bf Open access to data and code}
    \item[] Question: Does the paper provide open access to the data and code, with sufficient instructions to faithfully reproduce the main experimental results, as described in supplemental material?
    \item[] Answer: \answerYes{} 
    \item[] Justification: We have included the code in the supplemental material, together with detailed instructions for reproducing the experimental results. The datasets used in our experiments consist either of synthetic data generated by our code or publicly available benchmark datasets explicitly specified in the paper.

\item {\bf Experimental setting/details}
    \item[] Question: Does the paper specify all the training and test details (e.g., data splits, hyperparameters, how they were chosen, type of optimizer) necessary to understand the results?
    \item[] Answer: \answerYes{} 
    \item[] Justification: We have specified all the training and test details, which can be found in  Appendix~\ref{app:ODEsetup},~\ref{app:training-details}, and~\ref{app:AddExp}.

\item {\bf Experiment statistical significance}
    \item[] Question: Does the paper report error bars suitably and correctly defined or other appropriate information about the statistical significance of the experiments?
    \item[] Answer: \answerNA{} 
    \item[] Justification: Our work is primarily theoretical, focusing on the dynamics of token representations in deep sequence models. Accordingly, the experiments are designed to visualize token trajectories under different settings and verify their convergence or divergence behavior. Since the objective is qualitative dynamical verification rather than statistical performance evaluation, error bars are neither necessary nor applicable in this context.

\item {\bf Experiments compute resources}
    \item[] Question: For each experiment, does the paper provide sufficient information on the computer resources (type of compute workers, memory, time of execution) needed to reproduce the experiments?
    \item[] Answer: \answerYes{} 
    \item[] Justification: We have provided information about computing resources needed in Appendix~\ref{app:hardware}.
    
\item {\bf Code of ethics}
    \item[] Question: Does the research conducted in the paper conform, in every respect, with the NeurIPS Code of Ethics \url{https://neurips.cc/public/EthicsGuidelines}?
    \item[] Answer: \answerYes{} 
    \item[] Justification: The research conducted in the paper conforms, in every respect, with the NeurIPS Code of Ethics.

\item {\bf Broader impacts}
    \item[] Question: Does the paper discuss both potential positive societal impacts and negative societal impacts of the work performed?
    \item[] Answer: \answerYes{} 
    \item[] Justification: We discuss the societal impacts of the work performed in Appendix~\ref{app:broader-impact}.
    
\item {\bf Safeguards}
    \item[] Question: Does the paper describe safeguards that have been put in place for responsible release of data or models that have a high risk for misuse (e.g., pre-trained language models, image generators, or scraped datasets)?
    \item[] Answer: \answerNA{} 
    \item[] Justification: This paper poses no such risks.

\item {\bf Licenses for existing assets}
    \item[] Question: Are the creators or original owners of assets (e.g., code, data, models), used in the paper, properly credited and are the license and terms of use explicitly mentioned and properly respected?
    \item[] Answer: \answerYes{} 
    \item[] Justification: The paper has credited all code and data that have been used. 

\item {\bf New assets}
    \item[] Question: Are new assets introduced in the paper well documented and is the documentation provided alongside the assets?
    \item[] Answer: \answerYes{} 
    \item[] Justification: The source code of the paper is based on existing source (which has been credited properly). We also provide a README file to run the code. 

\item {\bf Crowdsourcing and research with human subjects}
    \item[] Question: For crowdsourcing experiments and research with human subjects, does the paper include the full text of instructions given to participants and screenshots, if applicable, as well as details about compensation (if any)? 
    \item[] Answer: \answerNA{} 
    \item[] Justification: The paper does not involve crowdsourcing nor research with human subjects.

\item {\bf Institutional review board (IRB) approvals or equivalent for research with human subjects}
    \item[] Question: Does the paper describe potential risks incurred by study participants, whether such risks were disclosed to the subjects, and whether Institutional Review Board (IRB) approvals (or an equivalent approval/review based on the requirements of your country or institution) were obtained?
    \item[] Answer: \answerNA{} 
    \item[] Justification: The paper does not involve crowdsourcing or research with human subjects, so IRB approval is not applicable.

\item {\bf Declaration of LLM usage}
    \item[] Question: Does the paper describe the usage of LLMs if it is an important, original, or non-standard component of the core methods in this research? Note that if the LLM is used only for writing, editing, or formatting purposes and does \emph{not} impact the core methodology, scientific rigor, or originality of the research, declaration is not required.
    \item[] Answer: \answerNA{} 
    \item[] Justification: LLMs were used only as a writing assistant for editing and polishing the manuscript (grammar, clarity, concision). 
    

\end{enumerate}

\end{document}